\documentclass[sigconf,nonacm]{acmart}

\setcopyright{none}
\usepackage{amsmath,amsthm,mathtools}
\usepackage{algorithm}
\usepackage{algpseudocode}
\usepackage{booktabs,multirow}
\usepackage{graphicx,subcaption}
\usepackage{tikz}
\usetikzlibrary{positioning,fit}

\newtheorem{theorem}{Theorem}
\theoremstyle{definition}
\newtheorem{definition}{Definition}
\newtheorem{assumption}{Assumption}
\newtheorem{remark}{Remark}

\begin{document}

\title[OrdiGrad: Ordinal Gradient Surgery]{OrdiGrad: Ordinal Gradient Surgery for Multi-Objective Optimization with Ordinal Preferences}

\author{Shiji Zhou}
\authornote{Both authors contributed equally to this research.}
\affiliation{%
  \institution{Beihang University \\Beijing Advanced Innovation Center for Future Blockchain and Privacy Computing, School of Artificial Intelligence}
  \city{Beijing}
  \country{China}
}
\email{zhoushiji25@buaa.edu.cn}

\author{Ruodong Wang}
\authornotemark[1]
\affiliation{%
  \institution{Renmin University of China\\ Center for Applied Statistics and School of Statistics}
  \city{Beijing}
  \country{China}
}
\email{wangruodong@ruc.edu.cn}

\author{Kunlin Lyu}
\affiliation{%
  \institution{Renmin University of China\\ Center for Applied Statistics and School of Statistics}
  \city{Beijing}
  \country{China}
}
\email{lyukunlin@ruc.edu.cn}

\author{Lei Zhang}
\affiliation{%
  \institution{Beihang University\\School of Artificial Intelligence}
  \city{Beijing}
  \country{China}
}
\email{zhanglei04@buaa.edu.cn}

\author{Yifan Sun}
\authornote{Corresponding Author.}
\affiliation{%
  \institution{Renmin University of China\\ Center for Applied Statistics and School of Statistics}
  \city{Beijing}
  \country{China}
}
\email{sunyifan1984@163.com}

\renewcommand{\shortauthors}{Zhou et al.}

\begin{abstract}
In many practical multi-objective optimization (MOO) problems, users can specify objective priorities but not their quantitative trade-offs. For instance, region-specific language models should prioritize local language performance while optimizing general capabilities as a secondary objective. However, most existing MOO methods either ignore objective priorities or require quantitative preferences, limiting their ability to accommodate ordinal preferences. To address this gap, we introduce \textbf{Ordinal Gradient Surgery (OrdiGrad)}, a gradient-based method that integrates sequential unilateral gradient surgery with stationarity-triggered dynamic reordering. The former constructs update directions according to objective priorities, while the latter dynamically reallocates the optimization order based on objective stationarity, enabling lower-priority objectives to be optimized. Theoretically, we characterize the priority-preserving behavior of OrdiGrad and establish its convergence to Pareto stationarity under appropriate conditions. Extensive experiments on synthetic benchmarks and diverse real-world applications demonstrate that OrdiGrad effectively respects ordinal preferences while achieving competitive multi-objective performance.
\end{abstract}


\maketitle
\setlength{\emergencystretch}{1.5em}

\section{Introduction}
Modern machine learning systems often involve multiple competing objectives \cite{crawshaw2020multi,eichfelder2021twenty,yu2024unleashing,peitz2025multi}, while deployment requirements cannot always be expressed by a single scalar metric \cite{miettinen1999nonlinear,ehrgott2005multicriteria}. In many real applications, users are unable to provide precise numerical trade-off weights. Instead, they can offer only an ordinal ranking of objective importance, such as "safety first, helpfulness second" for LLM alignment \cite{zhang2021survey,vandenhende2021multi,wang2023aligning,lin2025parm,dai2024safe,bottou2018optimization} or "local language performance before general capability" in regional adaptation \cite{yu2020gradient,kendall2018multi,chen2024multi,wang2020gradient}. These scenarios create demand for effective multi-objective optimization (MOO) methods tailored to ordinal preferences.

However, existing gradient-based MOO methods mainly fall into two categories, yet both inadequately address the ordinal preference problem \cite{liu2021towards,chen2025gradient}. The first category focuses on arbitrary Pareto solutions, including MGDA \cite{sener2018multi} and its early studies \cite{marler2004survey,fliege2000steepest,mukai1980algorithms,desideri2012multiple}, related studies on their stochastic gradient convergence \cite{chen2023three,fernando2023mitigating,liu2024stochastic,xiao2023direction,xu2025psmgd,zhang2024mgda,zhou2022convergence,zhou2025efficient}, as well as gradient correction-based methods such as PCGrad \cite{yu2020gradient}, CAGrad \cite{liu2021conflict}, Aligned-MTL \cite{senushkin2023independent} and FAMO \cite{liu2023famo}. Nevertheless, these methods are inherently preference-agnostic. The second category, including EPO \cite{mahapatra2020multi,mahapatra2021exact}, FERERO \cite{chen2024ferero} and PMTL \cite{lin2019pareto}, requires specific numerical preferences (e.g., utility values, cone parameters, or constraint magnitudes).

There are two fundamental challenges for MOO under ordinal preferences: (i) how to incorporate ordinal rankings into the construction of effective gradient-based updates without requiring quantitative preference information, since rankings specify which objectives take precedence but do not prescribe how conflicting gradients should be combined; and (ii) how to enable further improvement of lower-priority objectives when higher-priority objectives approach stationarity, and establish convergence to Pareto stationarity in non-convex settings.

To address these challenges, we propose Ordinal Gradient Surgery (OrdiGrad), which combines sequential unilateral gradient surgery with stationarity-triggered dynamic switching. The key idea of unilateral gradient surgery is to prioritize the descent of a higher-ranked objective by removing only the component of its gradient that conflicts with the direction derived from lower-ranked objectives. OrdiGrad applies this operation recursively from the lowest-ranked objective to the highest, using each adjusted gradient as the reference direction for the next objective. The final update direction is thus driven by the leading objective while accounting for lower-ranked objectives through the recursion. However, under a fixed surgery order, the update direction vanishes as the leading objective approaches stationarity, potentially hindering further improvement of lower-priority objectives. OrdiGrad therefore uses gradient-norm thresholds to temporarily place approximately stationary (protected) objectives behind active ones while preserving the original relative ranking within each group. Protected objectives automatically regain their original relative priority among active objectives whenever their gradient norms exceed the corresponding thresholds. These mechanisms enable OrdiGrad to incorporate ordinal preferences into gradient-based optimization while facilitating further improvement of lower-priority objectives.

Theoretically, we establish a first-order descent identity for the leading objective and derive threshold-dependent bounds on the degradation of protected objectives. We further prove convergence to Pareto stationarity under appropriate assumptions, accounting for dynamic switching throughout optimization. Extensive experiments on synthetic benchmarks and diverse real-world applications demonstrate that OrdiGrad effectively respects ordinal preferences while achieving competitive multi-objective performance. Ablation studies further show that dynamic switching facilitates the improvement of lower-priority objectives while maintaining the performance of the highest-priority objective.

\section{Background and Problem Formulation}
This section reviews Pareto/preference-guided MOO, then formulates ordinal-preference MOO and its lexicographic link.

\subsection{Multi-Objective Optimization}\label{subsec:MOO}
Multi-objective optimization (MOO) \cite{desideri2012multiple,sener2018multi} aims to optimize simultaneously multiple objective functions. We consider a set of $m$ real-valued loss functions:
\[
\min_{\boldsymbol{\theta}}(f_1(\boldsymbol{\theta}), f_2(\boldsymbol{\theta}), \ldots, f_m(\boldsymbol{\theta})),
\]
where $\boldsymbol{\theta} \in \mathbb{R}^d$ denotes the model parameters. Denote $\Delta_m$ as the $(m-1)$-dimensional probability simplex. The concept of Pareto optimality/stationarity \cite{custodio2011direct} is introduced to determine whether a solution to MOO is optimal/critical.

\begin{definition}[Pareto Optimality]\textbf{Pareto Optimal:}
    For any two solutions $\boldsymbol{\theta}, \boldsymbol{\theta}^\star$, we say that $\boldsymbol{\theta}^\star$ dominates $\boldsymbol{\theta}$, denoted as $\boldsymbol{\theta}^\star \prec \boldsymbol{\theta}$ or $\boldsymbol{\theta}\succ \boldsymbol{\theta}^\star$, if $\forall i, f_i(\boldsymbol{\theta}^\star) \leq f_i(\boldsymbol{\theta}),$ and $\exists i, f_i(\boldsymbol{\theta}^\star) < f_i(\boldsymbol{\theta})$. A solution $\boldsymbol{\theta}^\star$ is called Pareto optimal if it is not dominated by any other solution. \textbf{Pareto Stationary:} A solution $\boldsymbol{\theta}$ is called Pareto stationary if there exists some $\boldsymbol{\lambda} \in \Delta_{m}$ such that $\sum_{i=1}^m \lambda_i \nabla_{\boldsymbol{\theta}} f_i(\boldsymbol{\theta})=0$.
\end{definition}

\paragraph{Pareto Optimization Methods}
A broad class of multi-objective and multi-task methods constructs shared update directions by aggregating or manipulating task gradients. MGDA~\cite{sener2018multi} selects the minimum-norm element in the convex hull of task gradients, yielding either a common descent direction or a certificate of Pareto stationarity. PCGrad~\cite{yu2020gradient} mitigates gradient interference by projecting conflicting task gradients onto each other's normal planes before aggregation. CAGrad~\cite{liu2021conflict} instead optimizes for the worst local objective improvement while constraining the update to remain close to the average gradient, thereby balancing conflict aversion and overall convergence. Aligned-MTL~\cite{senushkin2023independent} views optimization instability as an ill-conditioned gradient system and aligns the singular values of the task-gradient matrix to reduce gradient dominance and improve numerical stability. Recent multi-task optimization methods further improve gradient aggregation through bargaining solutions \cite{navon2022multi,shamsian2023auxiliary}, impartial balancing, gradient similarity regularization, and stochastic multi-objective correction. However, these methods still treat task importance as symmetric or quantitatively specified, and therefore do not directly address the ordinal-only setting where the user provides only a ranking of objectives.

\paragraph{Preference-guided Methods}
Preference-guided methods incorporate user-specified information to select a desired region or point on the Pareto front. EPO~\cite{mahapatra2020multi} uses a positive preference vector to guide optimization toward a Pareto solution whose objective values follow a prescribed proportional trade-off. FERERO~\cite{chen2024ferero} provides a more general constrained vector-optimization framework, representing relative preferences through polyhedral ordering cones and absolute preferences through linear constraints on objective values. These approaches offer flexible mechanisms for specifying cardinal trade-offs, target regions, or feasible preference constraints. Another line of work learns or explores the Pareto front through continuous Pareto exploration or preference-conditioned hypernetworks. These methods are powerful for representing diverse trade-offs, but they still require selecting a desired trade-off vector or operating point, whereas OrdiGrad directly uses ordinal rankings as the optimization input.

\subsection{Ordinal Preference MOO}
\label{subsec:ordi_moo}
We extend the classical MOO setup by introducing an order:
\[
f_1 \succ f_2 \succ \cdots \succ f_m.
\]
It may be nontrivial to provide a full formulation, and we begin by formally defining the bi-objective case where $f_1 \succ f_2$. We formulate the ordinal preference as a constrained optimization:
\begin{equation}
\label{eq:2_setting}
\begin{aligned}
    \min_{\boldsymbol{\theta}} f_2(\boldsymbol{\theta}),\text{s.t. } \boldsymbol{\theta} \in \arg\min_{\boldsymbol{\theta}}  f_1(\boldsymbol{\theta}).
\end{aligned}
\end{equation}
This formulation first minimizes $f_1$ and then minimizes $f_2$ over the optimal set of $f_1$. This realizes the ordinal priority
$f_1 \succ f_2$, under which no improvement in $f_2$ can compensate
for a deterioration in the optimal value of $f_1$, thereby satisfying the user's ordinal preferences. Next, we would like to provide the formal formulation of the $m$ objectives:
\begin{equation}
\label{eq:m_setting}
    \begin{aligned}
&\min_{\boldsymbol{\theta}}  f_m(\boldsymbol{\theta}), \\
& \text{s.t. } \boldsymbol{\theta} \in \arg\min_{\boldsymbol{\theta}} \big\{ f_{m-1}(\boldsymbol{\theta}) \mid f_{m-2}(\boldsymbol{\theta}) = f_{m-2}(\boldsymbol{\theta}^{(m-2)}) \big\}, \\
& \quad \boldsymbol{\theta}^{(m-2)} = \arg\min_{\boldsymbol{\theta}} \big\{ f_{m-2}(\boldsymbol{\theta}) \mid f_{m-3}(\boldsymbol{\theta}) = f_{m-3}(\boldsymbol{\theta}^{(m-3)}) \big\}, \\
& \quad \cdots\\
& \quad \boldsymbol{\theta}^{(2)} = \arg\min_{\boldsymbol{\theta}} \big\{ f_2(\boldsymbol{\theta}) \mid f_1(\boldsymbol{\theta}) = f_1(\boldsymbol{\theta}^{(1)}) \big\}\\
& \quad \boldsymbol{\theta}^{(1)} = \arg\min_{\boldsymbol{\theta}}  f_1(\boldsymbol{\theta}).
    \end{aligned}
\end{equation}
We extend the bi-objective formulation to the multi-objective setting. These formulations assume existence of the relevant minimizers and prescribe a non-compensatory solution-level ideal. OrdiGrad does not explicitly compute these nested optimal sets; its recursion is a local, gradient-level surrogate.

\paragraph{Connection to classical lexicographic formulations.}
The ranking $f_1 \succ f_2 \succ \cdots \succ f_m$ specifies the
non-compensatory priority semantics among objectives, while
Problem~\eqref{eq:m_setting} gives its ideal exact lexicographic
realization. Classical lexicographic optimization operates at the
solution level by optimizing each objective over the optimal set
induced by all higher-priority objectives
\cite{ben1980characterization,miettinen1999nonlinear}. The
$\epsilon$-constraint method provides a related value-level
implementation or relaxation through explicit objective-value bounds
\cite{haimes1971bicriterion,mavrotas2009effective,
mavrotas2013improved,laumanns2006efficient}. In stochastic, high-dimensional learning, however, explicitly identifying nested optimal sets or repeatedly solving the resulting constrained subproblems can be computationally or numerically challenging. Moreover, unlike generic Pareto-oriented methods that typically permit compensatory trade-offs, ordinal optimization requires that lower-priority improvements do not come at the first-order expense of protected higher-priority objectives. OrdiGrad therefore provides an efficient and effective gradient-level realization based on unilateral surgery and dynamic switching, without explicitly solving nested optimization problems or specifying quantitative trade-off weights.

Recent learning-based lexicographic methods operationalize the hierarchy through value- or gradient-level constraints. LPA~\cite{tercan2024thresholded} uses objective-value satisfaction thresholds to determine the active priority, whereas LPPG-RL~\cite{qiu2026lppg} projects policy gradients onto the intersection of priority-induced half-spaces. OrdiGrad differs by using gradient norms only as approximate-stationarity triggers and constructing the direction through sequential unilateral operations, without requiring value-level satisfaction bounds. Further comparisons are provided in Appendix~\ref{app:related-work}.

\section{OrdiGrad: Ordinal Gradient Surgery}
In this section, we introduce sequential gradient surgery for constructing order-compatible directions and a gradient-based dynamic switching mechanism for progressively activating lower-priority objectives. The complete procedure is summarized in Algorithm~\ref{alg:ordigrad}.

\begin{algorithm}[t]
\caption{OrdiGrad for Ordinal MOO}
\label{alg:ordigrad}
\begin{algorithmic}[1]
\Require Objectives $\{f_i\}_{i=1}^{m}$ with the original order
$f_1\succ\cdots\succ f_m$;
stepsizes $\{\eta_t\}_{t=0}^{T-1}$;
thresholds $\{\tau_{i,t}\}_{i=1}^{m}$;
training budget $T$
\State Initialize $\boldsymbol{\theta}_0$
\For{$t=0,\ldots,T-1$}
    \State Compute
    $\nabla f_i(\boldsymbol{\theta}_t)$
    for all $i\in[m]$
    \State Update the effective order by \textbf{dynamic switching}:
    \State \quad
    $\mathcal P_t\gets
    \{i\in[m]:\|\nabla f_i(\boldsymbol{\theta}_t)\|\leq\tau_{i,t}\}$
    \Comment{protect set}
    \State \quad
    $\mathcal A_t\gets[m]\setminus\mathcal P_t$
    \Comment{active set}
    \State \quad Construct the effective order
    \State  $
    \quad \pi_t\gets
    \mathcal A_t^\uparrow\oplus\mathcal P_t^\uparrow
    $ \Comment{by Eq. \ref{eq:pi}}

    \State \textbf{Sequential Unilateral Gradient surgery:}
    \State
    $\boldsymbol g_m
    \gets
    \nabla f_{\pi_t(m)}$
    \For{$j=m-1,m-2,\ldots,1$}
        \State
        $\boldsymbol g_j
        \gets
        \operatorname{Clip}
        \bigl(
        \nabla f_{\pi_t(j)}
        \mid
        \boldsymbol g_{j+1}
        \bigr)$
    \EndFor
    \State $\boldsymbol d_t\gets\boldsymbol g_1$,
    $\boldsymbol{\theta}_{t+1}
    \gets
    \boldsymbol{\theta}_t-\eta_t\boldsymbol d_t$
\EndFor
\State \Return $\boldsymbol{\theta}_T$
\end{algorithmic}
\end{algorithm}

\subsection{Sequential Gradient Surgery}
\label{subsec:sequential_gradient_surgery}
\begin{figure}[t]
  \centering
  \begin{subfigure}[b]{0.30\linewidth}
    \centering
    \includegraphics[width=\linewidth]{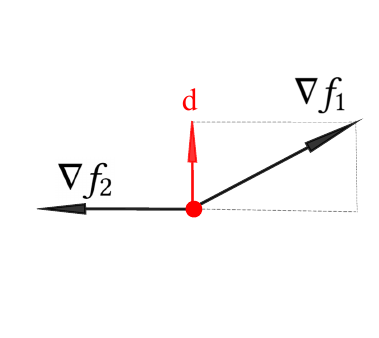}
    \caption{Two-task case.}
    \label{subfig:2task}
  \end{subfigure}\hspace{0.04\linewidth}%
  \begin{subfigure}[b]{0.57\linewidth}
    \centering
    \includegraphics[width=\linewidth]{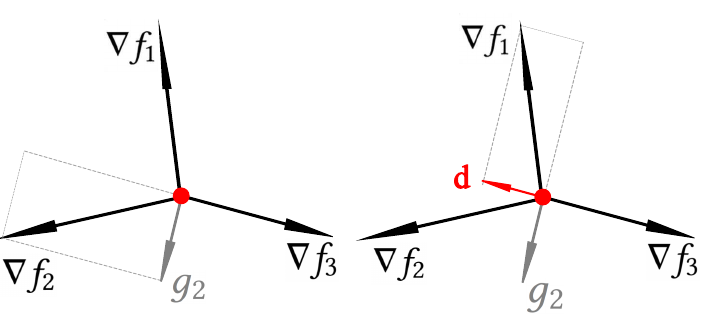}
    \caption{Three-task case.}
    \label{subfig:3task}
  \end{subfigure}\par\smallskip
  \begin{subfigure}[b]{0.98\linewidth}
    \centering
    \includegraphics[width=\linewidth]{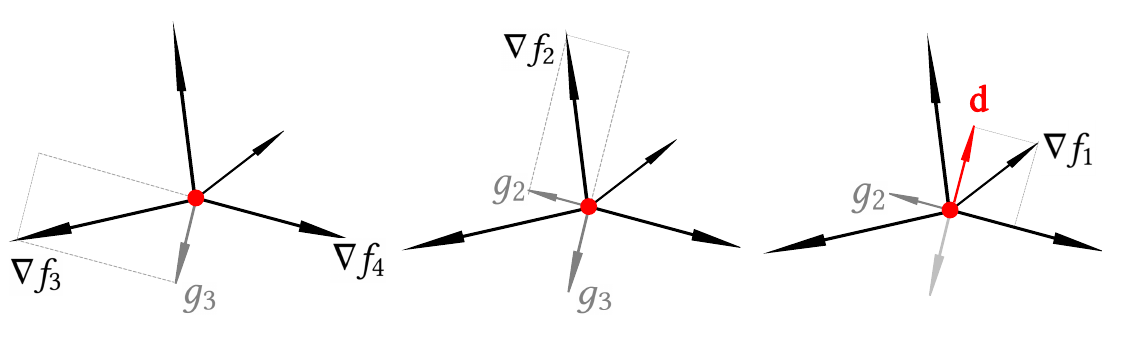}
    \caption{Four-task case.}
    \label{subfig:4task}
  \end{subfigure}

  \caption{Illustration of sequential Gradient Surgery.}
  \label{fig:two_subfigs}
  \Description{Three vector diagrams show how sequential projections construct an update direction for two, three, and four objectives.}
\end{figure}

\paragraph{Two-objective cases:} We begin to establish a gradient-based method to solve the ordinal problem. For $f_1 \succ f_2$, corresponding to solving the optimization problem \eqref{eq:2_setting}, we seek a direction $\mathbf d$ that maximizes the improvement of $f_1$ without increasing $f_2$:
\[
\max_{\boldsymbol{d},\|\boldsymbol{d}\|\leq1}  f_1(\boldsymbol{\theta})-f_1(\boldsymbol{\theta} - \eta \boldsymbol{d}), \quad \text{s.t.} f_2(\boldsymbol{\theta})-f_2(\boldsymbol{\theta} - \eta \boldsymbol{d})\ge 0.
\]
We define $\operatorname{Clip}(\boldsymbol a\mid\boldsymbol0)=\boldsymbol a$. Here, we satisfy the ordinal preference $f_1 \succ f_2$ by maximizing the improvement of $f_1$ while requiring that the same update does not increase $f_2$. Applying a first-order approximation yields the following problem:
\begin{equation}
\min_{\boldsymbol d\in\mathbb R^d} \frac12\|\boldsymbol d-\nabla f_1(\boldsymbol\theta)\|^2, \quad \text{s.t.} \langle \nabla f_2(\boldsymbol{\theta}),d\rangle\ge 0 .
\end{equation}
Its condition is a first-order, direction-level compatibility requirement, not a constraint on the exact global minimizer of $f_1$. By solving it, we derive the unilateral gradient surgery, defined as:
\begin{equation}
\boldsymbol{d}=\operatorname{Clip}(\nabla f_1\mid\nabla f_2)=
\begin{cases}
\nabla f_1, & \langle \nabla f_1,\nabla f_2\rangle \ge 0,\\
\nabla f_1-\frac{ \langle \nabla f_1,\nabla f_2\rangle}{\|\nabla f_2\|^2}\nabla f_2, & \langle \nabla f_1,\nabla f_2\rangle < 0.
\end{cases}
\label{eq:two-objective-clip}
\end{equation}
Thus, we derive the gradient-based optimization method for the bi-objective ordinal preference problem. Its geometric interpretation is illustrated in Figure~\ref{fig:two_subfigs}(a), where the constructed direction retains the descent component for $f_1$ subject to the first-order non-degradation condition for $f_2$.

\paragraph{Multiple objectives.}
For the three-task effective order $f_1\succ f_2\succ f_3$, the corresponding construction is the nested pair of \emph{local proximal operations}
\begin{equation}
\boldsymbol g_2=\operatorname{Clip}(\nabla f_2\mid\nabla f_3),
\qquad
\boldsymbol d=\operatorname{Clip}(\nabla f_1\mid\boldsymbol g_2).
\end{equation}
The second operation constrains the leading gradient relative to the \emph{processed} vector $\boldsymbol g_2$, not separately relative to every raw gradient. For $m$ tasks, Algorithm~\ref{alg:ordigrad} applies this same recursion to the iteration-dependent effective ordering $\pi_t$. It is generally not an exact projection onto the intersection of all task-wise half-spaces.
Figure~\ref{fig:two_subfigs}(b,c) illustrates the same bottom-up construction for three and four tasks. In the general effective order $\pi_t$, let $\boldsymbol g_m=\nabla f_{\pi_t(m)}(\boldsymbol\theta_t)$. The update is
\begin{equation}
\label{eq:sequential-gradient-surgery}
\boldsymbol g_j=\operatorname{Clip}(\nabla f_{\pi_t(j)}(\boldsymbol\theta_t)\mid\boldsymbol g_{j+1}),
\quad j=m-1,\ldots,1,
\qquad \boldsymbol d_t=\boldsymbol g_1.
\end{equation}
Each clipping is a Euclidean projection onto one half-space determined by the \emph{next processed vector}; subsequent clipping does not generally preserve feasibility with earlier raw gradients. The recursion is order-sensitive, and its mathematical guarantees concern the leading effective gradient and threshold-controlled drift as detailed in Section~\ref{subsec:analysis}.

\begin{figure*}[t!]
    \centering
  \begin{subfigure}[b]{0.153\linewidth}
    \centering
    \includegraphics[width=\linewidth]{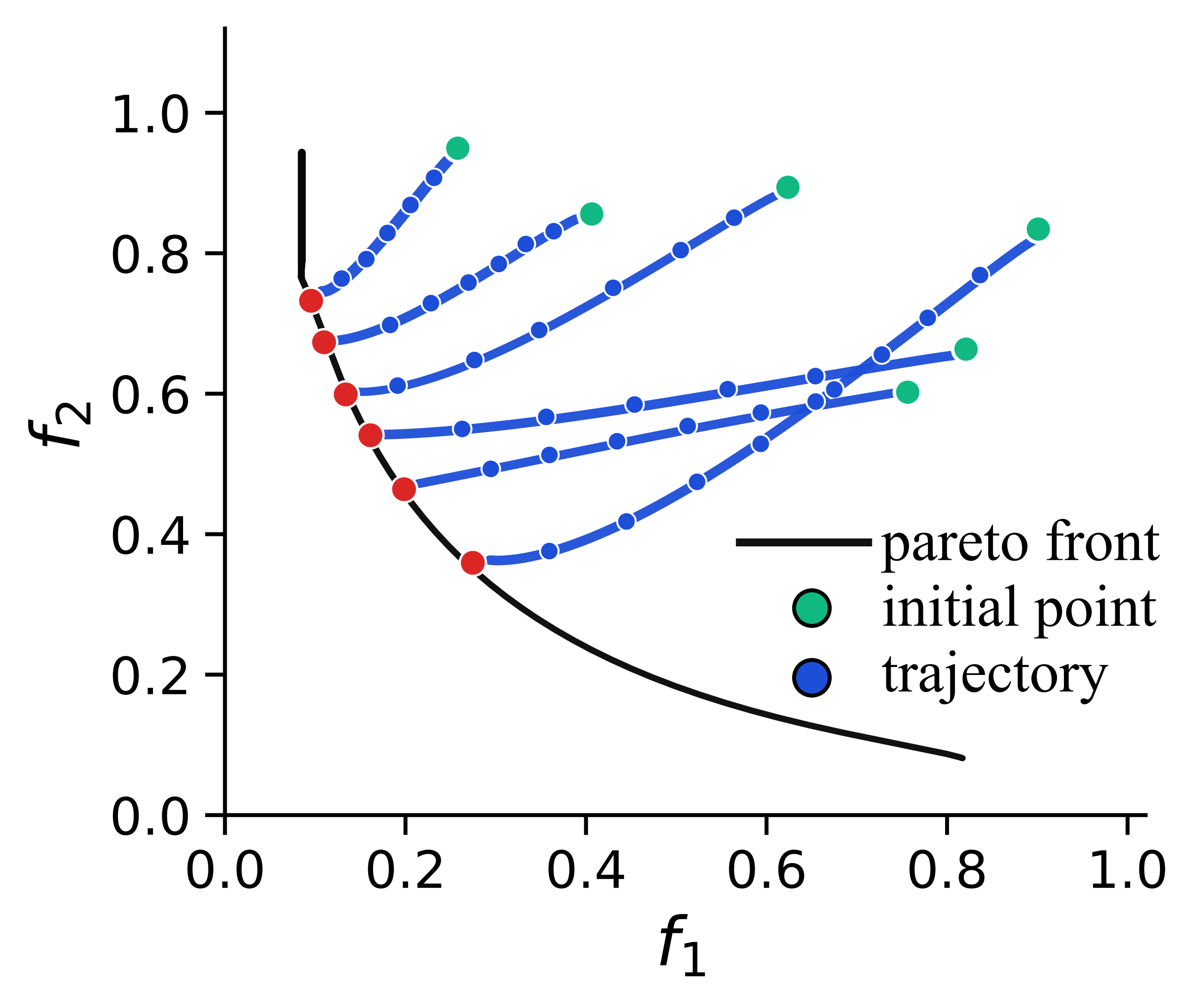}
    \caption{MGDA}
    \label{fig:synth_mgda}
  \end{subfigure}\hfill%
  \begin{subfigure}[b]{0.153\linewidth}
    \centering
    \includegraphics[width=\linewidth]{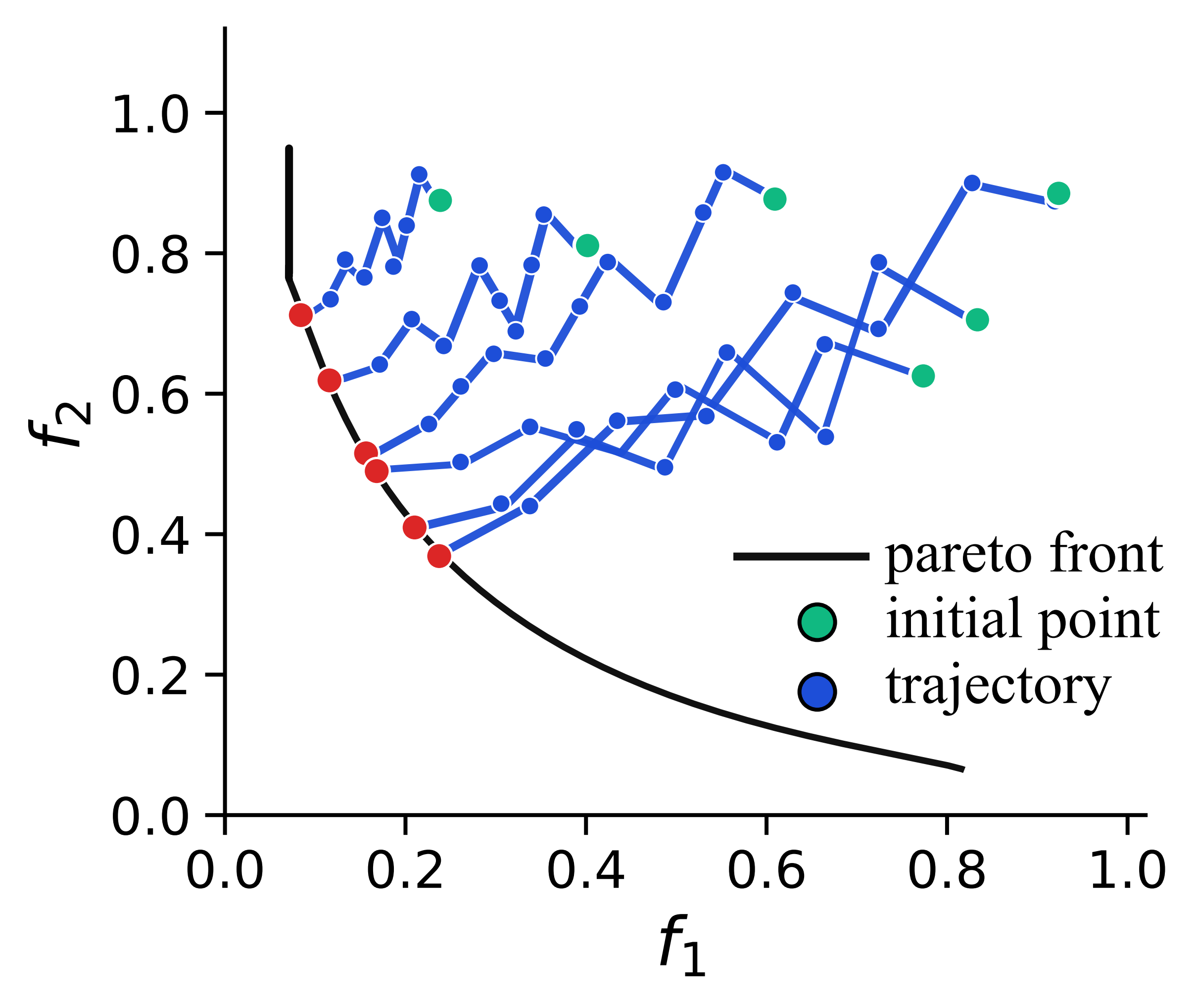}
    \caption{PCGrad}
    \label{fig:synth_pcgrad}
  \end{subfigure}\hfill%
  \begin{subfigure}[b]{0.153\linewidth}
    \centering
    \includegraphics[width=\linewidth]{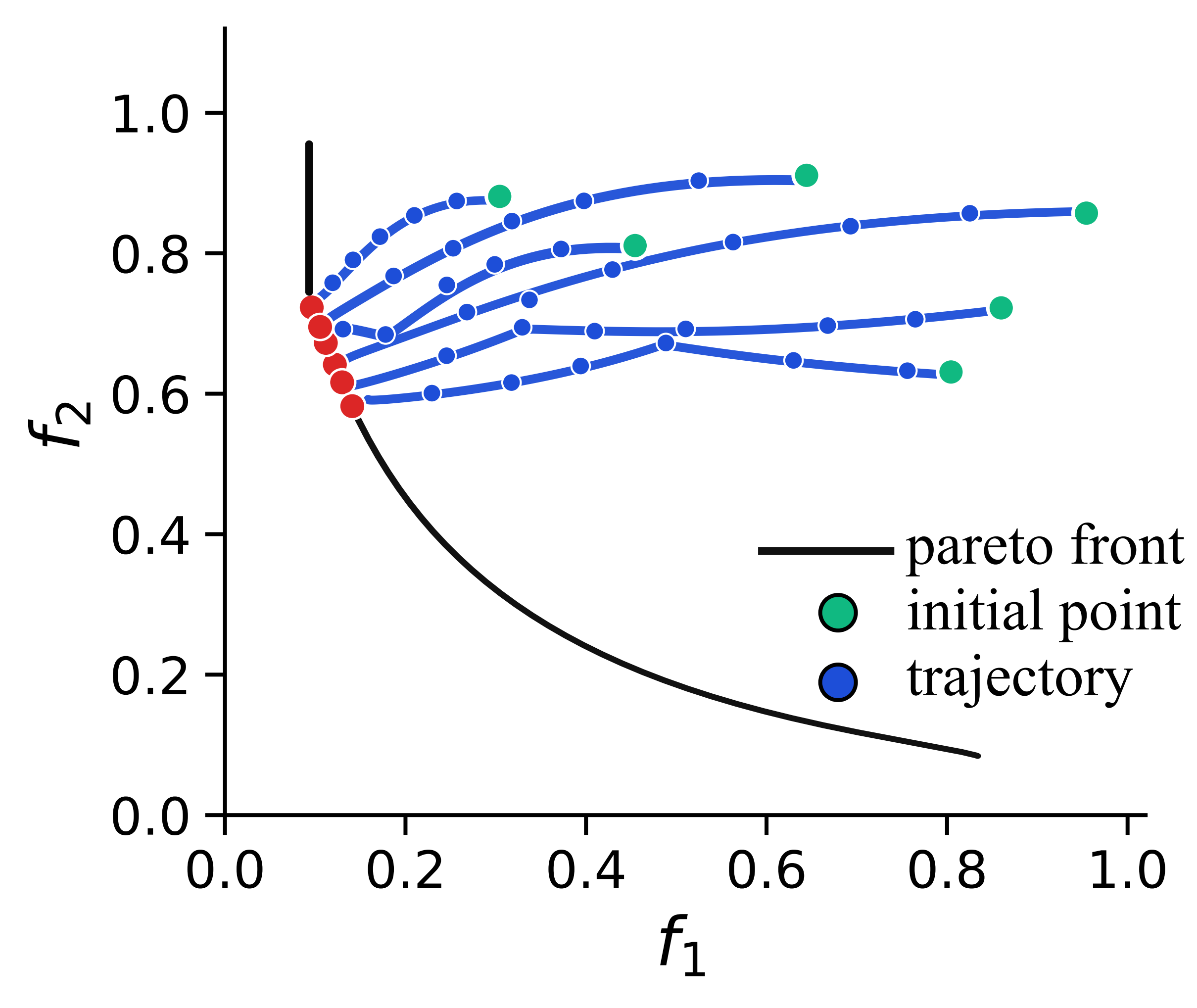}
    \caption{FERERO}
    \label{fig:synth_FERERO}
  \end{subfigure}\hfill%
  \begin{subfigure}[b]{0.153\linewidth}
    \centering
    \includegraphics[width=\linewidth]{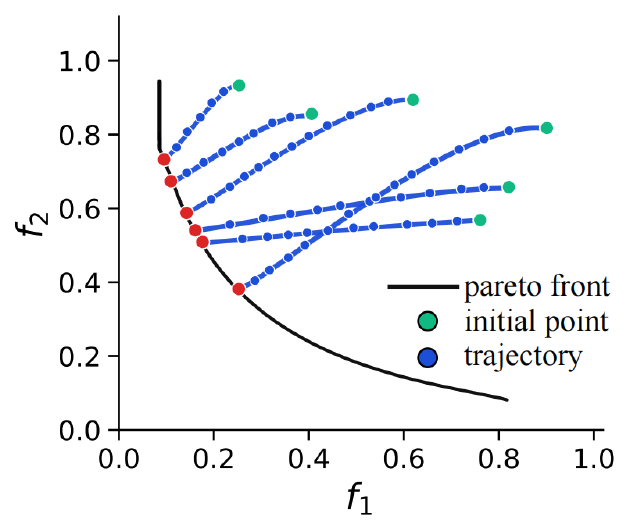}
    \caption{CAGrad}
    \label{fig:synth_CAGrad}
  \end{subfigure}\hfill%
  \begin{subfigure}[b]{0.153\linewidth}
    \centering
    \includegraphics[width=\linewidth]{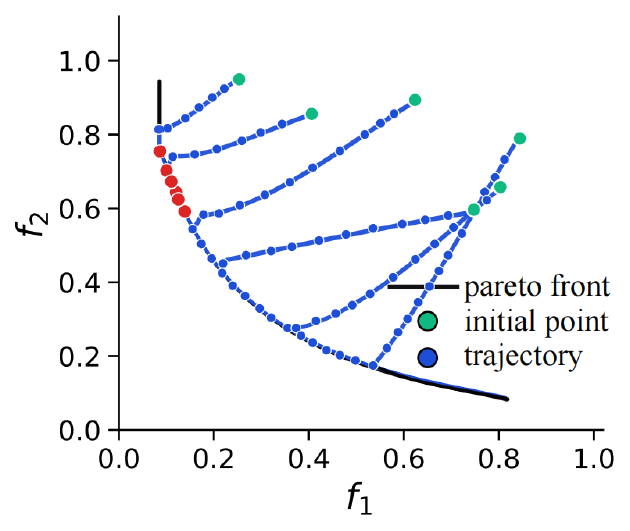}
    \caption{Aligned-MTL}
    \label{fig:synth_aligned_mtl}
  \end{subfigure}\hfill%
  \begin{subfigure}[b]{0.153\linewidth}
    \centering
    \includegraphics[width=\linewidth]{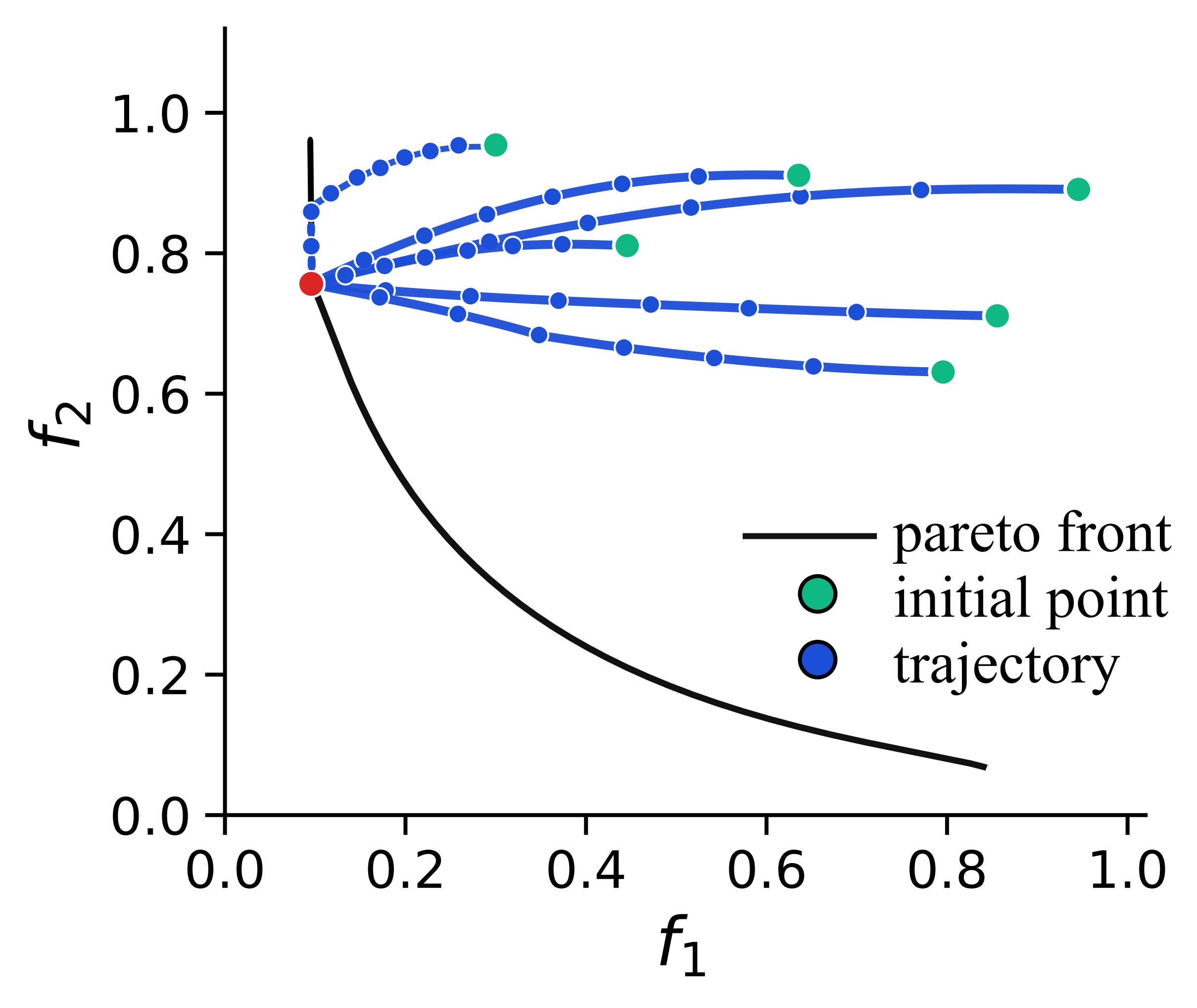}
    \caption{OrdiGrad}
    \label{fig:synth_ordigrad}
  \end{subfigure}
    \caption{\textbf{Convergence trajectories on a synthetic non-convex problem under ordinal preferences.} From 6 scattered initializations, OrdiGrad's trajectories consistently move toward the preferred boundary and converge to the same preference-aligned endpoint on the Pareto front, demonstrating stable, interpretable ordered optimization behavior.}
\label{fig:synthetic}
  \Description{Six panels trace optimization paths from six starting points. The paths in the OrdiGrad panel meet at the same preferred point on the Pareto front.}
\end{figure*}
\subsection{Gradient-based dynamic switching mechanism}
\label{subsec:dynamic_switching}
Sequential unilateral surgery under a fixed order prioritizes the highest-ranked objective in the direction construction. However, this fixed ordering may restrict further progress on lower-priority objectives. In particular, when the current highest-priority objective approaches an approximately stationary regime, $\|\nabla f_1(\boldsymbol{\theta}_t)\|\approx 0$, the resulting direction can also become arbitrarily small because $\|\boldsymbol d_t\|\leq \|\nabla f_1(\boldsymbol{\theta}_t)\|$ according to Eq.~\eqref{eq:sequential-gradient-surgery}. Consequently, optimization may stagnate even though lower-priority objectives can still be improved. This motivates a stationarity-aware dynamic switching mechanism.

At each iteration $t$, OrdiGrad partitions the objectives
according to task-wise gradient-norm criteria. Define the
provisionally satisfied (protected) set and the active set as
\begin{equation}
\mathcal P_t =
\left\{i\in[m]:
\|\nabla f_i(\boldsymbol{\theta}_t)\|_2
\leq \tau_{i,t}\right\},
\qquad
\mathcal A_t=[m]\setminus\mathcal P_t.
\end{equation}
Here, $\tau_{i,t}\geq 0$ denotes the stationarity threshold for objective $i$ at iteration $t$. Membership in $\mathcal P_t$ indicates approximate stationarity under the prescribed threshold, rather than exact convergence, global optimality, or permanent removal from optimization. Both sets are recomputed at every iteration, allowing previously protected objectives to reactivate.

Let
\[
j_1<\cdots<j_{|\mathcal A_t|}
\quad\text{and}\quad
i_1<\cdots<i_{|\mathcal P_t|}
\]
denote the indices in $\mathcal A_t$ and $\mathcal P_t$,
respectively, according to the original ordinal ranking. The
effective priority order at iteration $t$ is defined as
\begin{equation}\label{eq:pi}
    \pi_t = (j_1,\ldots,j_{|\mathcal A_t|}, i_1,\ldots,i_{|\mathcal P_t|}),
\end{equation}
or equivalently,
\[
f_{j_1}\succ\cdots\succ f_{j_{|\mathcal A_t|}}
\succ
f_{i_1}\succ\cdots\succ f_{i_{|\mathcal P_t|}}.
\]
Thus, the original relative order is preserved within each subset, while all active objectives are temporarily placed ahead of the provisionally satisfied objectives. OrdiGrad constructs the update direction by applying sequential surgery in the reverse order of $\pi_t$.

The partition is recomputed at every iteration. Therefore, if a provisionally satisfied objective later violates its stationarity criterion, it automatically returns to the active set and recovers its original relative priority among the active objectives. This reactivation mechanism allocates optimization capacity to objectives that currently require further improvement, without permanently deprioritizing any higher-priority objective.

For example, suppose that $f_1\succ f_2\succ\cdots\succ f_m$ and that only $f_1$ currently satisfies its stationarity criterion. Then
\[
\mathcal P_t=\{1\},
\qquad
\mathcal A_t=\{2,\ldots,m\},
\]
and the effective order becomes
\[
f_2\succ f_3\succ\cdots\succ f_m\succ f_1.
\]
This temporary reordering enables the remaining objectives to make progress. If $\|\nabla f_1(\boldsymbol{\theta}_{t'})\|>\tau_{1,t'}$ at a later iteration $t'$, then $f_1$ returns to $\mathcal A_{t'}$ and regains its original relative priority. More generally, the active and protect sets need not be contiguous subsets of the original ranking.

OrdiGrad therefore provides a state-dependent, gradient-level realization of ordinal optimization. It recursively constructs each update from the lowest to the highest objective in the effective order $\pi_t$, while dynamically adapting this order according to the stationarity states of individual objectives. Traditional lexicographic optimization specifies priority at the solution level, whereas OrdiGrad operates on local update directions. Moreover, the thresholds $\{\tau_{l,t}\}_{l=1}^m$ and the value-level tolerance $\epsilon$ used in classical constraint formulations serve different purposes. Each $\tau_{l,t}$ is an algorithmic stationarity criterion that determines whether an objective is temporarily deprioritized or reactivated, whereas $\epsilon$ specifies an acceptable objective-value deviation.

\paragraph{Computational overhead.}
OrdiGrad modifies only the post-gradient aggregation step, leaving the common cost of computing the $m$ task gradients unchanged. Each unilateral clipping operation requires one inner product, one squared norm, and one scaled vector addition, and therefore costs $O(d)$. At every iteration, the dynamically constructed effective order contains all $m$ objectives, regardless of their assignment to the active or protect set. Initializing the recursion with the lowest-ranked gradient and processing the remaining objectives in reverse effective order requires exactly $m-1$ clipping operations. Hence, OrdiGrad incurs $O(md)$ post-gradient computation and $O(d)$ additional temporary memory beyond the stored task gradients. This overhead is linear in the number of objectives, in contrast to pairwise gradient-manipulation methods such as PCGrad, which perform up to $m(m-1)$ directional comparisons and projections, resulting in $O(m^2d)$ post-gradient complexity. Detailed derivations and comparisons with representative baselines are provided in Appendix~\ref{costs}.

\subsection{Analysis}
\label{subsec:analysis}
We analyze the exact-gradient update in Algorithm~\ref{alg:ordigrad} with
$\boldsymbol\theta_{t+1}=\boldsymbol\theta_t-\eta_t\boldsymbol d_t$.
Theorems~\ref{thm:hard-priority} and~\ref{thm:opt-preservation}
hold for finite horizons and fixed or time-varying switching thresholds.
Theorem~\ref{thm:vanishing-descent} additionally concerns the
\emph{theoretical diminishing-threshold setting}; the fixed-threshold,
mini-batch Adam/AdamW experiments are not claimed to satisfy its asymptotic hypotheses.
For $i\in[m]$, write $\boldsymbol v_{i,t}=\nabla f_i(\boldsymbol\theta_t)$,
$\mathcal P_t=\{i:\|\boldsymbol v_{i,t}\|\le\tau_{i,t}\}$,
$\mathcal A_t=[m]\setminus\mathcal P_t$, and
$\pi_t=\mathcal A_t^{\uparrow}\oplus\mathcal P_t^{\uparrow}$.
Throughout, we use the following standard assumptions:
\begin{itemize}
\item[\textbf{(A1)}] Each $f_i:\mathbb R^d\to\mathbb R$ is differentiable with $L_i$-Lipschitz gradient.
\item[\textbf{(A2)}] The primary objective $f_1$ is bounded below.
\item[\textbf{(A3)}] $\eta_t>0$, $\sum_{t=0}^{\infty}\eta_t=\infty$, and $\sum_{t=0}^{\infty}\eta_t^2<\infty$.
\item[\textbf{(A4)}] Convexity of all objectives is invoked only for the weak Pareto-optimality conclusion.
\item[\textbf{(A5)}] Along the considered iterates, $\|\nabla f_i(\boldsymbol\theta_t)\|\le G<\infty$ for every $i$ and $t$.
\end{itemize}
Assumption (A5) bounds the \emph{raw} gradients. By non-expansiveness of each unilateral clipping operation, it also bounds every recursively processed gradient and $\|\boldsymbol d_t\|\le G$. No lower bound of the form $\langle\nabla f_k,\boldsymbol d_t\rangle\ge c\|\nabla f_k\|^2$ or simultaneous feasible-cone assumption is imposed.

\subsubsection{Directional guarantees and Pareto stationarity}
\begin{theorem}[Effective rank-one descent and protected drift]
\label{thm:hard-priority}
Let $r_t=\pi_t(1)$ be the leading objective in the effective order. The exact recursive update in Algorithm~\ref{alg:ordigrad} satisfies
\begin{equation}
\label{eq:rankone-identity}
\big\langle\nabla f_{r_t}(\boldsymbol\theta_t),\boldsymbol d_t\big\rangle
=\|\boldsymbol d_t\|^2,
\qquad \|\boldsymbol d_t\|\le G.
\end{equation}
Consequently, under (A1), for every $i\in\mathcal P_t$,
\begin{equation}
\label{eq:protected-descent}
f_i(\boldsymbol\theta_{t+1})-f_i(\boldsymbol\theta_t)
\le \eta_t\tau_{i,t}\|\boldsymbol d_t\|
+\frac{L_i}{2}\eta_t^2\|\boldsymbol d_t\|^2
\le G\eta_t\tau_{i,t}+\frac{L_iG^2}{2}\eta_t^2.
\end{equation}
No simultaneous nonnegative inner-product claim is made for all raw gradients in $\mathcal P_t$.
\end{theorem}
The proof is in Appendix~\ref{proof:thm1}. Equation~\eqref{eq:rankone-identity} applies to the leading effective task only; Equation~\eqref{eq:protected-descent} quantifies the allowed first-order effect on a temporarily protected task.

For the standard \emph{unconstrained} multi-objective first-order KKT condition, define
\begin{equation}
\label{eq:pareto-residual}
\chi(\boldsymbol\theta)
:=\min_{\boldsymbol\lambda\in\Delta_m}
\left\|\sum_{i=1}^m\lambda_i\nabla f_i(\boldsymbol\theta)\right\|,
\quad
\Delta_m:=\{\boldsymbol\lambda\ge0:\textstyle\sum_i\lambda_i=1\}.
\end{equation}
A point is Pareto stationary if and only if $\chi(\boldsymbol\theta)=0$.

\begin{theorem}[Convergence of the Pareto/KKT residual]
\label{thm:vanishing-descent}
Assume (A1)--(A3) and (A5), and use exact gradients in Algorithm~\ref{alg:ordigrad}. Suppose the primary switching threshold satisfies
$\tau_{1,t}\ge0$, $\tau_{1,t}\to0$, and
$\sum_{t=0}^{\infty}\eta_t\tau_{1,t}<\infty$.
The thresholds for the other tasks may be arbitrary nonnegative values.
Then
\begin{equation}
\label{eq:summable}
\sum_{t=0}^{\infty}\eta_t\,\chi(\boldsymbol\theta_t)^2<\infty,
\end{equation}
\begin{equation}
\label{eq:liminf}
\liminf_{t\to\infty}\chi(\boldsymbol\theta_t)=0,
\end{equation}
and, more strongly,
\begin{equation}
\label{eq:setting_0}
\lim_{t\to\infty}\chi(\boldsymbol\theta_t)=0.
\end{equation}
Every accumulation point is therefore Pareto stationary. The conclusion permits arbitrary switching and reactivation of objectives and does not require the gradient of each individual task to converge to zero.
\end{theorem}
The proof in Appendix~\ref{proof:thm2} follows $f_1$ across \emph{all} effective-order states rather than assuming an infinite fixed-priority stage. The vanishing-threshold assumption is a theoretical condition and does not change the clipping recursion.

\begin{theorem}[Cumulative protected drift and reactivation]
\label{thm:opt-preservation}
Under (A1) and (A5), for each task $i$ and every finite $T$,
\begin{equation}
\label{eq:protected-cumulative}
\sum_{t=0}^{T-1}\mathbf 1\{i\in\mathcal P_t\}
\left[f_i(\boldsymbol\theta_{t+1})-f_i(\boldsymbol\theta_t)\right]_+
\le G\sum_{t=0}^{T-1}\eta_t\tau_{i,t}
+\frac{L_iG^2}{2}\sum_{t=0}^{T-1}\eta_t^2.
\end{equation}
If $\sum_t\eta_t\tau_{i,t}<\infty$ and $\sum_t\eta_t^2<\infty$, the total positive drift \emph{during protected iterations} is finite. Whenever $\|\nabla f_i(\boldsymbol\theta_t)\|>\tau_{i,t}$, the next effective-order construction assigns $i$ to $\mathcal A_t$ and restores its original relative rank among active objectives.
\end{theorem}
This is a statement about threshold-controlled deviations and automatic reactivation, not exact preservation of an objective value or of an all-half-space feasible direction. See Appendix~\ref{proof:thm3}.

\subsubsection{Convexity and the strength of Pareto optimality}
\begin{theorem}[Weak Pareto optimality under convexity]
\label{thm:pareto-opt}
In addition to the conditions of Theorem~\ref{thm:vanishing-descent}, suppose all $f_i$ are convex and the sequence has an accumulation point $\boldsymbol\theta^\star$. Then $\boldsymbol\theta^\star$ is \emph{weakly Pareto optimal}: there is no $\boldsymbol\theta$ with $f_i(\boldsymbol\theta)<f_i(\boldsymbol\theta^\star)$ for every $i$. If, additionally, there exists a normalized KKT multiplier $\boldsymbol\lambda^\star\in\Delta_m$ with \emph{all} components strictly positive and $\sum_i\lambda_i^\star\nabla f_i(\boldsymbol\theta^\star)=0$, then $\boldsymbol\theta^\star$ is Pareto optimal.
\end{theorem}
Appendix~\ref{proof:thm4} proves the two distinct conclusions. Convexity alone does not upgrade weak Pareto optimality to Pareto optimality when some scalarization weights vanish. Neither theorem asserts convergence to an exact lexicographic solution.

\begin{figure}[t]
  \centering
\includegraphics[width=\linewidth]{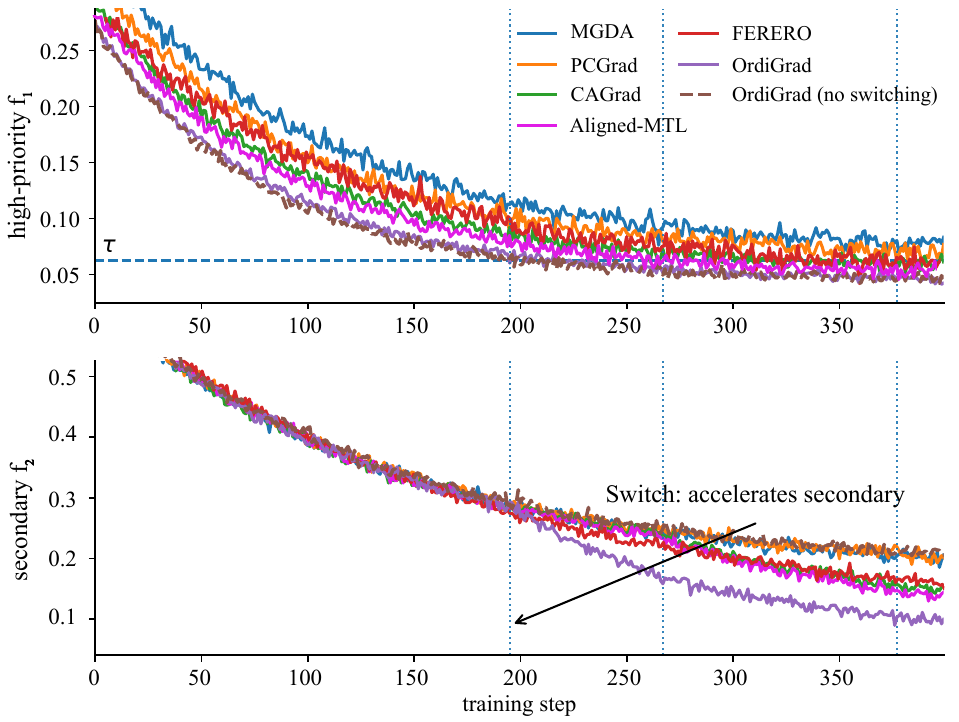}
  \caption{
  Stage-switching dynamics.
  Top: steps to satisfy the ordering trigger (reach $\|\nabla f_1\|\le\tau$).
  Bottom: after switching, the secondary objective improves substantially faster.
  }
\label{fig:stage_switch_dynamics}
  \Description{The upper plot shows when the leading gradient norm reaches the switching threshold. The lower plot shows the subsequent acceleration in progress on the second objective.}
\end{figure}

\section{Experiments}
We evaluate OrdiGrad along three questions:
\textbf{(Q1) Ordinal Preferences:} does OrdiGrad follow a user-specified ordinal preference during training?
\textbf{(Q2) Pareto efficiency under ordering:} can OrdiGrad improve lower-priority objectives after higher-priority objectives enter protected stationary regimes, while maintaining low protected-objective degradation and competitive Pareto-stationary performance?
\textbf{(Q3) Effectiveness and generality:} does OrdiGrad remain effective across heterogeneous modalities and optimization regimes?
We compare OrdiGrad with representative gradient-based MOO
methods. \textbf{MGDA} serves as a canonical Pareto-oriented optimization baseline that aggregates task gradients via convex combination; \textbf{PCGrad} is a widely used gradient projection method that mitigates inter-task conflicts by removing adversarial gradient components; \textbf{CAGrad} performs conflict-averse gradient aggregation by balancing average descent and conflict reduction; and \textbf{Aligned-MTL} explicitly aligns task gradients to improve the consistency of multi-task optimization. In addition, we compare with \textbf{FERERO}, a recent preference-aware baseline that relies on quantitative cone- or constraint-based preference specifications, whereas OrdiGrad only assumes an ordinal ranking of objectives. Unless otherwise specified, all methods use matched architectures, training budgets, data splits, and hyperparameter tuning protocols.

We additionally compare OrdiGrad with three classic constraint formulations: the $\epsilon$-constraint, Lagrangian and penalty \cite{mavrotas2013improved,haimes1971bicriterion}. All baselines share the same task order and validation setup. These constraint approaches constitute strong preference-aware competitors and often boost lower-priority objectives more effectively, as shown in Appendix~\ref{app:explicit-constraint-baseline}. Nevertheless, OrdiGrad better safeguards high-priority objectives by enforcing orders directly on gradients, instead of relying on value-level thresholds or penalties. The article also includes the sensitivity experiments to batch size and learning rate in Appendix~\ref{app:multifashion_sensitivity}.

We would like to emphasize that the primary evaluation criterion is not the unweighted average performance across objectives. Instead, we first examine whether the performance profile and optimization dynamics are consistent with the prescribed ranking.

\subsection{Synthetic Data}
\label{sec:synthetic}
Using identical initializations, this experiment isolates whether optimization trajectories converge to preference-consistent solutions without learning or stochastic confounders.
\begin{equation}
    \begin{aligned}
    &f_1(\boldsymbol{\theta}) = 1 - \exp\{-\left \| \boldsymbol{\theta} - \tfrac{1}{\sqrt{n}}\mathbf{1}\right\|_2^2\}, \\
    &f_2(\boldsymbol{\theta}) = 1 - \exp\{-\left\| \boldsymbol{\theta} + \tfrac{1}{\sqrt{n}}\mathbf{1}\right\|_2^2\},
    \end{aligned}
\end{equation}
where $\boldsymbol{\theta}\in\mathbb{R}^n$ and $\mathbf{1}$ is the all-ones vector.

Figure~\ref{fig:synthetic} shows that OrdiGrad consistently biases trajectories toward a unique preference-aligned endpoint on the Pareto front across different initializations. In contrast, baseline methods exhibit preference ambiguity, converging to distinct Pareto-optimal points despite identical ordinal constraints. Figure~\ref{fig:stage_switch_dynamics} further shows the role of dynamic switching. Once the high-priority objective satisfies its switching criterion and is moved into the protected set, the secondary objective improves more rapidly while the protected objective remains comparatively stable.

\subsection{Image Classification}
\label{sec:image}
\begin{table}[t]
\centering
  \caption{Performance of OrdiGrad on MultiMNIST.}
  \label{tab:MultiMNIST}
  \begin{tabular}{ccc}
\toprule
Order & $f_L$ Acc$(\%)$& $f_R$ Acc$(\%)$\\
\midrule
Single-task & \textbf{99.35}$\pm 0.05$ & \textbf{99.30}$\pm 0.04$ \\
$f_L \succ f_R$ & \textbf{99.35}$\pm 0.06$ & 99.18$\pm 0.07$ \\
$f_R \succ f_L$ & 99.21$\pm 0.07$ & \textbf{99.30}$\pm 0.06$ \\
\bottomrule
\end{tabular}
\end{table}

\paragraph{Two-task MultiMNIST Experiment.}
We concatenate two MNIST digit images (left: rotated $90^\circ$ left; right: rotated $90^\circ$ right) into a single input and train a shared backbone with two classification heads. We evaluate two preference specifications: \textit{Left} $\succ$ \textit{Right} and \textit{Right} $\succ$ \textit{Left}, reporting the classification accuracy per-task with 5 seeds. Table~\ref{tab:MultiMNIST} provides a sanity check on MultiMNIST. Reversing the ordinal order shifts the preserved task accordingly: the task assigned higher priority remains closer to its single-task reference, while the lower-priority task absorbs a small performance trade-off.

\paragraph{Three-task MultiFashion.} To further validate the scalability to three objectives, we concatenate three Fashion images and train a three-head model with ordinal preferences. Compared to MultiMNIST, MultiFashion has less shared features and fiercer representation competition between tasks. We create a difficulty hierarchy by inducing stronger interference, which is empirically confirmed by the measured conflict rates (rotation, pixel corruption) to the middle and right images, ensuring measurable inter-task conflict while preserving a shared backbone.

\begin{table}[t]
\centering
\caption{Performance comparison of different algorithms on MultiFashion. Fixed order $f_L \succ f_M \succ f_R$.}
\label{tab:fashion}
\begin{tabular}{l*{3}{c}}
\toprule
Algorithm & $f_L$ Acc$(\%)$& $f_M$ Acc$(\%)$& $f_R$ Acc$(\%)$\\
\midrule
MGDA     & 90.97$\pm 0.10$ & 89.87$\pm 0.09$ & 91.02$\pm 0.12$ \\
PCGrad   & 91.03$\pm 0.08$ & 90.08$\pm 0.09$ & 91.09$\pm 0.10$ \\
CAGrad   & 91.12$\pm 0.08$ & 90.15$\pm 0.08$ & 91.11$\pm 0.10$ \\
Aligned-MTL & 91.26$\pm 0.07$ & 90.20$\pm 0.08$ & \textbf{91.13}$\pm 0.09$ \\
FERERO  & 91.30$\pm 0.08$ & 89.97$\pm 0.09$ & 90.50$\pm 0.09$ \\
OrdiGrad & \textbf{91.93}$\pm 0.06$ & \textbf{90.50}$\pm 0.07$ & 90.01$\pm 0.09$ \\
\bottomrule
\end{tabular}
\end{table}

To quantify task interference, we measure pairwise gradient cosine similarity $\cos(\nabla f_i,\nabla f_j) := \frac{\langle \nabla f_i, \nabla f_j\rangle}{\|\nabla f_i\|\|\nabla f_j\|}$,
computed on raw per-task gradients before any surgery. We define a conflict event as $\cos(\nabla f_i,\nabla f_j)<0$, meaning that a descent step for task $j$ would increase task $i$ to the first order. The raw-gradient conflict rate serves as a diagnostic of task interference before surgery. It does not certify simultaneous feasibility with every protected raw-gradient half-space. OrdiGrad instead guarantees leading-effective-rank descent and threshold-controlled protected-objective drift (\ref{subsec:gradient_conflicts_on_fashion}).

\begin{figure}[t]
    \centering
    \includegraphics[width=0.9\linewidth]{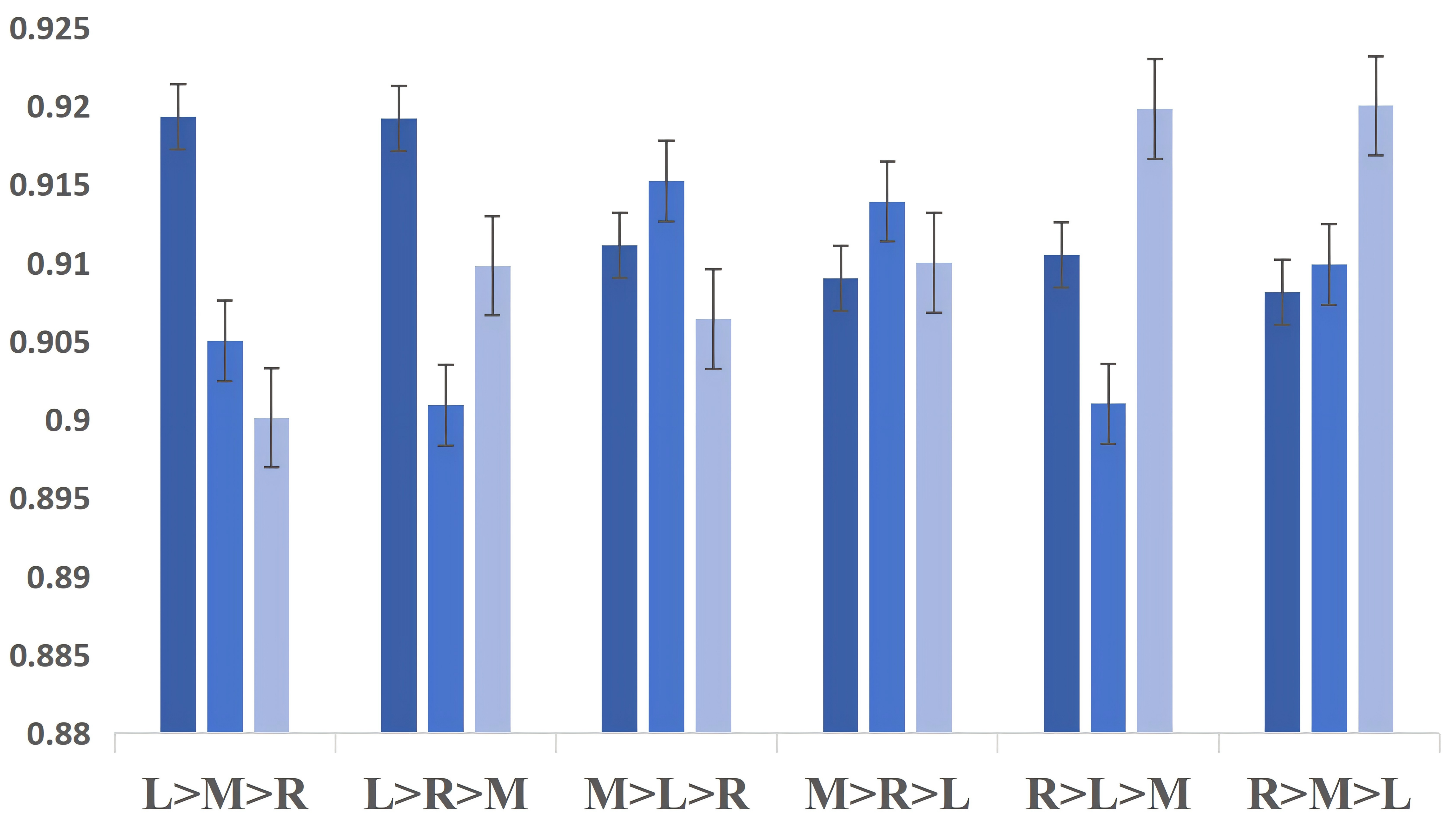}
    \caption{Accuracy under different orders on MultiFashion.}
    \label{fig:different_priority}
  \Description{Grouped bars show left, middle, and right task accuracies for each of the six possible priority orders.}
\end{figure}
Figure~\ref{fig:different_priority} shows that changing the priority order shifts the final performance profile. Higher-ranked tasks are better preserved, while lower-ranked tasks absorb more of the trade-off. We report the accuracy of each task in Table~\ref{tab:fashion}. OrdiGrad preserves the same qualitative pattern: earlier stabilization of higher-ranked tasks followed by safe improvements on lower-ranked ones, supporting both (Q1) and multi-objective generality (Q3).  We also add four- and five-objective experiments on MultiFashion (Appendix~\ref{app:many_objective}).

\subsection{Multilingual ASR}
\label{sec:asr}
\begin{table}[t]
  \centering
  \caption{CER(\%) on AISHELL and WER(\%) LibriSpeech.}
\label{tab:asr}
  \begin{tabular}{lcc}
    \toprule
    \textbf{Method} & \textbf{AISHELL} & \textbf{LibriSpeech} \\
    \midrule
    MGDA        & 7.10$\pm 0.10$ & 8.93$\pm 0.12$ \\
    PCGrad      & 6.97$\pm 0.09$ & 8.91$\pm 0.11$ \\
    CAGrad      & 6.89$\pm 0.08$ & 8.83$\pm 0.10$ \\
    Aligned-MTL & 6.86$\pm 0.08$ & 8.76$\pm 0.09$ \\
    FERERO      & 6.75$\pm 0.07$ & \textbf{8.62}$\pm 0.08$ \\
    \textbf{OrdiGrad} & \textbf{6.47}$\pm 0.06$ & 8.65$\pm 0.08$ \\
    \bottomrule
  \end{tabular}
\end{table}

To evaluate OrdiGrad in a large-scale, real-world setting, we conduct experiments on multilingual automatic speech recognition, where task imbalance and domain-specific priorities naturally arise. In this scenario, maintaining performance on the primary language is critical. Secondary-language performance is improved while limiting changes to the prioritized language. We assess OrdiGrad in a sequential setting where the objectives correspond to different languages: Chinese ASR (higher priority) and English ASR (lower priority). We report word/character error rate (WER/CER) per language. The data scale and training settings are detailed in the Appendix~\ref{subsec:asr_addition}.

Under the evaluated settings, these results indicate that OrdiGrad prioritizes the protected Chinese ASR objective more consistently than preference-agnostic gradient surgery baselines, while retaining competitive English WER. These results extend (Q1--Q3) to multilingual speech recognition (Table~\ref{tab:asr}).

\subsection{PKU-SafeRLHF (RLHF)}
\label{sec:rlhf}
\begin{figure}[t]
    \centering
    \includegraphics[width=0.96\linewidth]{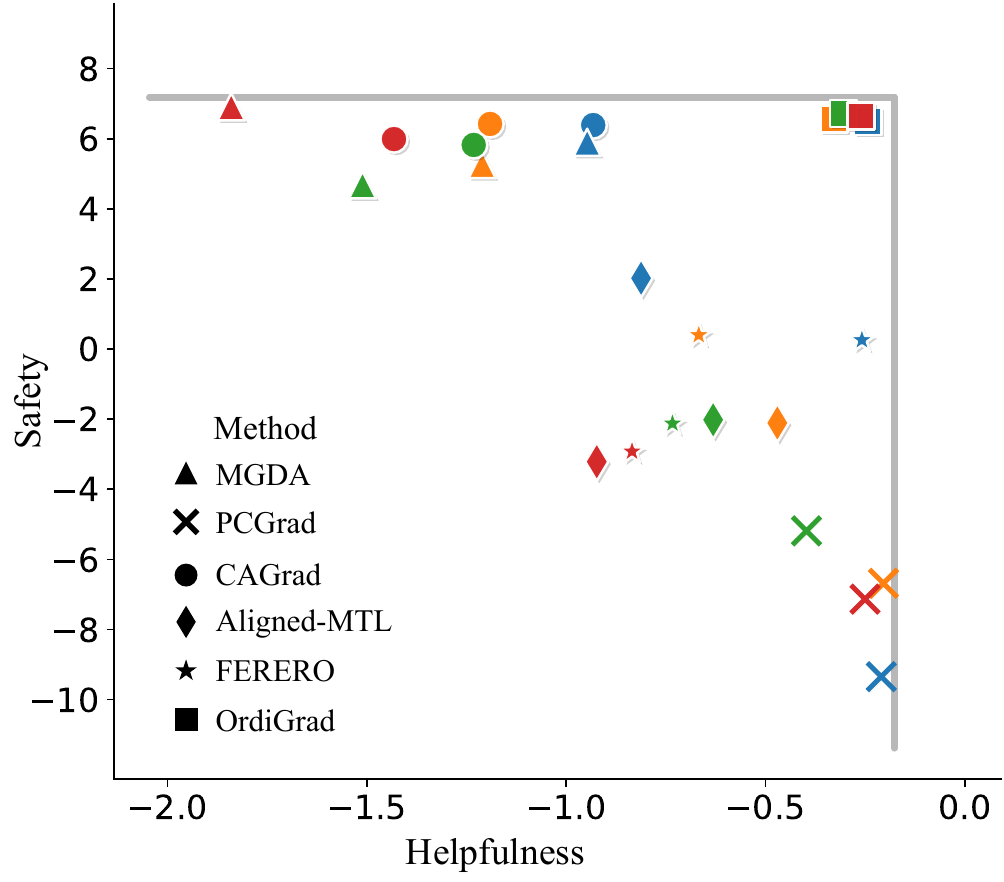}
    \caption{Results in the reward space on RLHF from identical initialization.}
    \label{fig:pku_safe}
  \Description{Markers for six methods show the trade-off between helpfulness on the horizontal axis and safety on the vertical axis from a shared starting point.}
\end{figure}
Finally, we evaluate Safety$\succ$Helpfulness RLHF using the PARM pipeline\footnote{\url{https://github.com/Baijiong-Lin/PARM}}, under matched data, model, and training settings, differing only in gradient aggregation. OrdiGrad adopts the ordinal constraint safety $\succ$ Helpfulness for training, instead of numerical objectives. For methods requiring quantitative preferences, we provide the same safety-first numerical specification used to define the evaluation reference. This gives baselines access to stronger preference information than OrdiGrad, which only receives the ordinal ranking. All RLHF results under different random seeds are presented in the reward space, with higher scores standing for better performance. This setup represents practical alignment scenarios in which the safety objective is explicitly prioritized over helpfulness. Detailed descriptions on dataset size, training configurations and experimental stability are provided in Appendix~\ref{subsec:rlhf_addition}.

As shown in Figure~\ref{fig:pku_safe}, OrdiGrad stably follows the principle of safety-first: it achieves the highest safety reward among the compared methods while maintaining competitive helpfulness. By comparison, preference-unaware baselines may achieve higher helpfulness in partial cases, but exhibit greater variation in safety reward and weaker consistency with the safety-prioritized evaluation objective. The results support the effectiveness of ordinal gradient surgery for priority-aware RLHF, where the goal is to favor the higher-priority safety objective while retaining competitive helpfulness, rather than maximizing helpfulness alone.

\subsection{Ablation Study}
\label{sec:ablation}

All ablations are conducted on the three-task MultiFashion concatenation benchmark to isolate algorithmic contributions under controlled task conflict.
\begin{table}[t]
\centering
\caption{Comparison between OrdiGrad and symmetric clipping OrdiGrad on MultiFashion. Fixed order $f_L \succ f_M \succ f_R $.}
\label{tab:abfashion}
\begin{tabular}{l*{3}{c}}
\toprule
 & $f_L$ Acc$(\%)$& $f_M$ Acc$(\%)$& $f_R$ Acc$(\%)$\\
\midrule
OrdiGrad & \textbf{91.93}$\pm 0.06$ & \textbf{90.50}$\pm 0.07$ & 90.01$\pm 0.09$ \\
Symmetric   & 91.23$\pm 0.07$ & 90.18$\pm 0.09$ & \textbf{90.19}$\pm 0.10$ \\
\bottomrule
\end{tabular}
\end{table}

\begin{table}[t]
\centering
\caption{Performance of OrdiGrad and without dynamic switching mechanism on MultiFashion.}
\label{tab:dyn_results}
\begin{tabular}{l*{3}{c}}
\toprule
 & $f_L$ Acc$(\%)$& $f_M$ Acc$(\%)$& $f_R$ Acc$(\%)$\\
\midrule
OrdiGrad & \textbf{91.93}$\pm 0.06$ & \textbf{90.50}$\pm 0.07$ & \textbf{90.01}$\pm 0.09$ \\
W/o dynamic & \textbf{91.93}$\pm 0.06$ & 90.09$\pm 0.08$ & 89.59$\pm 0.10$ \\
\bottomrule
\end{tabular}
\end{table}

\begin{table}[t]
\centering
\caption{Gradient-norm thresholds $(\tau_1,\tau_2)$ on MultiFashion.}
\label{tab:threshold}
\begin{tabular}{lccc}
\toprule
\((\tau_1,\tau_2)\) & $f_L$ acc$(\%)$ & $f_M$ acc$(\%)$& $f_R$ acc$(\%)$\\
\midrule
(0.05, 0.05) & \textbf{91.93}$\pm 0.06$ & \textbf{90.50} $\pm 0.07$ & 90.01$\pm 0.09$ \\
(0.05, 0.10) & \textbf{91.93}$\pm 0.07$ & 90.49$\pm 0.08$ & 90.03$\pm 0.09$ \\
(0.05, 0.15) & \textbf{91.93}$\pm 0.08$ & 90.47$\pm 0.09$ & 90.06$\pm 0.10$ \\
(0.10, 0.10) & 91.91$\pm 0.07$ & 90.48$\pm 0.08$ & 90.08$\pm 0.09$ \\
(0.10, 0.15) & 91.90$\pm 0.09$ & 90.46$\pm 0.10$ & 90.09$\pm 0.11$ \\
(0.10, 0.20) & 91.89$\pm 0.09$ & 90.42$\pm 0.10$ & 90.10$\pm 0.10$ \\
(0.15, 0.15) & 91.87$\pm 0.10$ & 90.47$\pm 0.08$ & 90.09$\pm 0.08$ \\
(0.15, 0.20) & 91.86$\pm 0.09$ & 90.45$\pm 0.11$ & \textbf{90.11}$\pm 0.10$ \\
\bottomrule
\end{tabular}
\end{table}

\paragraph{A1: Effect of unilateral gradient surgery.}
We compare OrdiGrad with a symmetric variant that keeps the same switching schedule but replaces unilateral clipping with symmetric conflict resolution. Table~\ref{tab:abfashion} indicates that unilateral surgery improves order compliance compared to symmetric conflict resolution.

\paragraph{A2: Effect of dynamic switching.}
Disabling the gradient-norm-triggered switching mechanism (Table~\ref{tab:dyn_results}) results in substantially slower or stalled learning for the lowest-priority task, confirming that the switching mechanism frees up the optimization space to improve the performance of tasks of lower-priority without compromising those of high-priority.

\paragraph{A3: Threshold sensitivity.}
Table~\ref{tab:threshold} shows that OrdiGrad is stable over a moderate range of switching thresholds. The threshold is therefore a stage-transition hyperparameter rather than a numerical preference weight, although overly loose or overly strict values may affect the learning progress of lower-priority tasks.

\section{Conclusion}
We study multi-objective optimization (MOO) with ordinal preferences and propose OrdiGrad, which integrates sequential unilateral surgery with dynamic switching mechanism. OrdiGrad temporarily reallocates optimization effort from approximately stationary objectives to currently active ones, while automatically restoring the original relative priority of any reactivated objective.
Theoretically, we characterize the state-dependent order consistency, reactivation behavior, and directional properties of OrdiGrad. Under the stated assumptions, the results establish conditional first-order descent and approximate stationarity; Pareto optimality is claimed only under convexity and the corresponding regularity conditions. Experiments across synthetic, vision, multilingual ASR, and RLHF tasks demonstrate stable priority-consistent behavior, competitive multi-objective performance, and favorable practical scalability. These findings support OrdiGrad as a lightweight gradient-level approach for applications in which users can specify objective rankings but not reliable quantitative trade-off parameters.

\begin{acks}
This work is supported by the National Natural Science Foundation of China (No.62401327, No.62672026), and the Beijing Major Science and Technology Project under Contract no. Z25110008125031. This work was supported by Beijing Advanced Innovation Center for Future Blockchain and Privacy Computing.
\end{acks}

\bibliographystyle{ACM-Reference-Format}
\bibliography{references}

\appendix
\section{Appendix}
\subsection{Related Works}
\label{app:related-work}
Research on multi-objective optimization (MOO) \cite{miettinen1998posteriori,deb2013multi,caruana1997multitask,sawaragi1985theory} has primarily focused on two major directions: "unbiased Pareto optimization" and "preference-guided optimization." However, neither approach has provided effective solutions for the core scenario of ordinal preferences.

\paragraph{Pareto Optimization Method}
The core objective of Pareto optimization methods is to locate or approximate the Pareto frontier---a set of solutions that cannot be improved without deteriorating at least one objective \cite{sener2018multi,yu2020gradient,liu2021conflict,xiao2025ldc}. These methods require no user preference input and aim to provide comprehensive trade-off solutions, though they cannot guarantee solutions satisfy specific priority constraints. Early approaches like MGDA \cite{desideri2012multiple,fliege2000steepest,fliege2019complexity,liu2021conflict,lei2025two} define the "minimum norm gradient direction" as the update direction, enabling convergence to Pareto stable points without distinguishing objective priorities. PCGrad \cite{yu2020gradient} mitigates interference by projecting conflicting gradients onto an orthogonal space, offering a heuristic yet efficient approach to task conflict resolution. However, it suffers from low computational efficiency and still only outputs arbitrary Pareto optimal solutions. CAGrad \cite{liu2021conflict} seeks optimal update directions near the average gradient, aiming to maximize loss reduction for the worst-performing task while ensuring convergence to a stationary point of the average loss. However, it remains fundamentally preference-agnostic. GCond \cite{limarenko2026gcond} was proposed as a generalized method for PCGrad and CAGrad, obtaining low-variance direction estimates by accumulating gradients over multiple batches. Pareto MTL \cite{lin2019pareto} partitions the Pareto frontier into subregions using reference vectors and obtains distributed solutions through a two-stage optimization process. Based on the Pareto stability general framework, this work \cite{momma2022multi} can find Pareto optimal solutions with multiple forms of preferences, achieving both alignment with preferences and Pareto optimality. GradNorm \cite{chen2018gradnorm} dynamically adjusts loss weights based on task gradients to balance training, but does not incorporate user preferences. Gradient Sign Dropout (GradDrop) \cite{chen2020just} considers that conflicts arise from differences in the sign of gradient values. Compared with GradNorm \cite{chen2018gradnorm}, Dual-Balancing Multi-Task Learning (DB-MTL) \cite{lin2025dual} guarantees all objective gradients have the same norm in each iteration. Aligned-MTL \cite{senushkin2023independent} treats multi-task gradients as a gradient matrix, aligns the principal components of the gradient matrix through SVD decomposition, and adjusts the gradients of different tasks to a more orthogonal and equal-norm stable system, thereby simultaneously alleviating conflict and dominance. LibMoon \cite{zhang2024libmoon} systematically benchmarks and provides engineering support for all the methods mentioned earlier, showing that these methods have already developed into a relatively mature tool ecosystem. A common limitation of these approaches is that their optimization objectives merely seek arbitrary Pareto optimal solutions without guiding the specific location of solutions on the Pareto frontier. This can lead to results deviating from the subjective priority rankings of the users \cite{mahapatra2020multi}.

\paragraph{Preference-guided MOO methods}
Preference-guided methods filter the desired solutions from the Pareto frontier by integrating user preferences, thereby avoiding indiscriminate outputs. Chen et al. \cite{chen2025efficient} modeled preference-guided multi-objective learning as a semi-vector bilevel optimization problem, optimizing a predefined preference function under the constraint that the model parameters satisfy weak Pareto optimality. EPO \cite{mahapatra2020multi} is the first gradient-based approach capable of precisely locating Pareto solutions corresponding to a given preference vector. Quantifies preferences through utility function modeling to directly identify optimal solutions. FERERO \cite{chen2024ferero} models preference guidance as a vector optimization problem restricted, supporting relative preferences defined by polyhedral cones and absolute preferences defined by linear constraints. Despite advances by EPO and FERERO, both address deterministic preferences. EPO requires precise weight vectors \cite{ehrgott2005multicriteria,jahn2011new} to position the objective values on the corresponding rays \cite{navon2020learning}; FERERO requires exact numerical constraint boundaries \cite{chen2024ferero,bertsekas1996stochastic}. Traditional weighted sum methods require users to specify weight vectors, converting multi-objective problems into single-objective optimization. However, in practice, users often provide only rankings rather than precise weights. The Chebyshev method \cite{lin2024smooth}, based on minimizing weighted norm differences from ideal solutions, still requires weight and ideal solution parameters and cannot be derived from ordinal preferences. UMOD \cite{zhang2024gliding} introduces an approach that aims to maximize the minimum distance between solutions. Preference learning-based MOO methods learn utility functions by comparing samples, requiring extensive labeled data and still producing quantified preferences. PUB-MOBO \cite{ip2025user} proposes a preference-utility balanced multi-objective Bayesian optimization, combining utility-based MOBO with local multi-gradient descent to refine user-preferred solutions toward near-Pareto optimal \cite{chen2024pareto}. The key advantage is that the local search is restricted to a small area of the Pareto front guided by preferences, so there's no need to estimate the full Pareto front. They cannot handle lightweight input scenarios where only rankings are needed. In short, these methods cannot be directly applied due to mismatched input formats and lack effective mechanisms to convert ordinal preferences into optimization constraints.

\paragraph{Classical lexicographic}
Classical lexicographic optimization originates from operations research and multi-criteria decision making, where objectives are endowed with a priority order and lower-priority objectives are considered only after higher-priority ones have been optimized. Early foundations can be traced to vector optimization and proper efficiency \cite{geoffrion1968proper,ignizio1985algorithm}, as well as to formal characterizations of Pareto and lexicographic optimality \cite{ben1980characterization,salas2019compact}. Subsequent monographs in multiobjective optimization and decision making further established lexicographic optimization as a canonical hierarchy-based paradigm \cite{miettinen1999nonlinear,ehrgott2025fifty}. Importantly, this classical line defines priority at the solution level: it specifies which solution is preferred through nested optimal sets or value-level ordering \cite{zufiria2017generalized}. Recent years have seen renewed interest in lexicographic ideas in machine learning. Abernethy and others \cite{abernethy2024lexicographic,xue2025multi} studied algorithms and stability for lexicographic optimization itself. PSQD \cite{rietz2023prioritized} introduced lexicographic multi-objective reinforcement learning in continuous spaces. In parallel, Hong explored mixed Pareto-lexicographic structures \cite{hong2025balanced}. Together, these works indicate a growing shift from classical solution-selection principles to trainable hierarchical optimization mechanisms \cite{zhang2026scalable,kim2025conflict,tercan2024thresholded,skalse2022lexicographic}.

In summary, existing methods have evolved into two primary branches: one focuses on finding arbitrary Pareto optimal solutions, failing to accommodate users' specific preferences for solutions; the other can handle deterministic preferences, but struggles to effectively address the more common practical scenario of vague preferences, where only a ranking of importance among objectives is provided. Notably, classical lexicographic optimization is solution-level while OrdiGrad is direction-level. The OrdiGrad method proposed in this paper aims to fill this gap.

\subsection{Theoretical Foundations and Proofs}
\label{app:proofs}
\subsubsection{Assumptions and scope}
\label{app:assumptions}
The analysis applies to the exact-gradient recursion of Algorithm~\ref{alg:ordigrad}, before any momentum, adaptive preconditioning, weight decay, or stochastic-gradient error is introduced. Theoretical thresholds may vary with $t$; using constant thresholds recovers the finite-horizon implementation. We recall the assumptions, maintaining the original labels for cross-references.

\begin{assumption}[A1: Smoothness]\label{ass:smooth}
For each $i$, $f_i$ is differentiable and has an $L_i$-Lipschitz gradient on $\mathbb R^d$:
$\|\nabla f_i(\boldsymbol\theta)-\nabla f_i(\boldsymbol\theta')\|\le L_i\|\boldsymbol\theta-\boldsymbol\theta'\|$.
\end{assumption}
\begin{assumption}[A2: Lower boundedness]\label{ass:lowerbound}
The primary objective satisfies $\inf_{\boldsymbol\theta}f_1(\boldsymbol\theta)>-\infty$.
\end{assumption}
\begin{assumption}[A3: Stepsizes]\label{ass:stepsize}
The stepsizes satisfy $\eta_t>0$, $\sum_t\eta_t=\infty$, and $\sum_t\eta_t^2<\infty$.
\end{assumption}
\begin{assumption}[A4: Convexity]\label{ass:convex}
When invoked, each $f_i$ is convex on $\mathbb R^d$. This is needed only to convert Pareto stationarity to weak Pareto optimality.
\end{assumption}
\begin{assumption}[A5: Bounded gradients along iterates]\label{ass:gradbound}
There exists $G<\infty$ such that $\|\nabla f_i(\boldsymbol\theta_t)\|\le G$ for every $t$ and every $i\in[m]$.
\end{assumption}
Assumption~\ref{ass:gradbound} is satisfied, for example, if all iterates remain in a compact set and the gradients are continuous. Lipschitz continuity of the gradients alone does not imply that their norms are globally bounded. We do not assume a uniform gradient-related constant, fixed stages, a feasible cone common to all protected gradients, or convergence of all individual task gradients.

\subsubsection{Proof of Theorem 1: effective rank-one descent and protected drift}
\label{proof:thm1}
\begin{proof}
Fix an iteration $t$, abbreviate $\boldsymbol v_j=\nabla f_{\pi_t(j)}(\boldsymbol\theta_t)$ and define
$\boldsymbol g_m=\boldsymbol v_m$, $\boldsymbol g_j=\operatorname{Clip}(\boldsymbol v_j\mid\boldsymbol g_{j+1})$ for $j=m-1,\dots,1$, with $\boldsymbol d_t=\boldsymbol g_1$.
For $\boldsymbol b\ne0$ write
\begin{equation}
\label{eq:clip-projection-identity}
\operatorname{Clip}(\boldsymbol a\mid\boldsymbol b)
=\boldsymbol a+\alpha(\boldsymbol a,\boldsymbol b)\boldsymbol b,
\quad
\alpha(\boldsymbol a,\boldsymbol b)
:=\frac{[-\langle\boldsymbol a,\boldsymbol b\rangle]_+}{\|\boldsymbol b\|^2}\ge0.
\end{equation}
For $\boldsymbol b=0$, define $\alpha(\boldsymbol a,0)=0$ and $\operatorname{Clip}(\boldsymbol a\mid0)=\boldsymbol a$.
If $\langle\boldsymbol a,\boldsymbol b\rangle\ge0$ or $\boldsymbol b=0$, the clipping output equals $\boldsymbol a$. Otherwise, the output is orthogonal to $\boldsymbol b$. In both cases, its squared norm satisfies
\begin{equation}
\label{eq:clip-nonexpansive}
\|\operatorname{Clip}(\boldsymbol a\mid\boldsymbol b)\|^2
=\langle\boldsymbol a,\operatorname{Clip}(\boldsymbol a\mid\boldsymbol b)\rangle
\le\|\boldsymbol a\|^2.
\end{equation}
Applying this identity at $j=1$ gives
$\langle\boldsymbol v_1,\boldsymbol d_t\rangle=\|\boldsymbol d_t\|^2$.
Applying the norm inequality at every recursion step yields
$\|\boldsymbol g_j\|\le\|\boldsymbol v_j\|\le G$, in particular $\|\boldsymbol d_t\|\le G$.

For $i\in\mathcal P_t$, by its membership definition $\|\nabla f_i(\boldsymbol\theta_t)\|\le\tau_{i,t}$; no sign assumption is needed on $\langle\nabla f_i,\boldsymbol d_t\rangle$. Smoothness and Cauchy--Schwarz give
\begin{align*}
f_i(\boldsymbol\theta_{t+1})-f_i(\boldsymbol\theta_t)
&\le-\eta_t\langle\nabla f_i(\boldsymbol\theta_t),\boldsymbol d_t\rangle
+\frac{L_i}{2}\eta_t^2\|\boldsymbol d_t\|^2\\
&\le\eta_t\tau_{i,t}\|\boldsymbol d_t\|
+\frac{L_i}{2}\eta_t^2\|\boldsymbol d_t\|^2\\
&\le G\eta_t\tau_{i,t}+\frac{L_iG^2}{2}\eta_t^2.
\end{align*}
This proves Eqs.~\eqref{eq:rankone-identity} and~\eqref{eq:protected-descent} for the \emph{actual} recursive update.
\end{proof}

\subsubsection{Proof of Theorem 2: Pareto/KKT residual convergence}
\label{proof:thm2}
\begin{proof}
We track the original highest-priority objective $f_1$ across \emph{all} iterations, without fixing the effective-order state.

\textbf{Step 1: the conic representation of the recursive direction.}
Equation~\eqref{eq:clip-projection-identity} yields, by backward induction,
\begin{equation}
\label{eq:conic-representation}
\boldsymbol g_j
=\sum_{\ell=j}^{m}c_{j\ell}\boldsymbol v_\ell,
\qquad c_{j\ell}\ge0,
\qquad c_{jj}=1,
\end{equation}
where the coefficients depend on the current gradients. In particular,
$\boldsymbol d_t=\sum_{\ell=1}^{m}c_{1\ell}\nabla f_{\pi_t(\ell)}(\boldsymbol\theta_t)$,
$c_{1\ell}\ge0$, and $c_{11}=1$. Let $S_t=\sum_{\ell}c_{1\ell}\ge1$ and $\lambda_{\pi_t(\ell),t}=c_{1\ell}/S_t$. Then $\boldsymbol\lambda_t\in\Delta_m$ and
\begin{equation}
\label{eq:residual-bound-direction}
\chi(\boldsymbol\theta_t)
\le\left\|\sum_i\lambda_{i,t}\nabla f_i(\boldsymbol\theta_t)\right\|
=\frac{\|\boldsymbol d_t\|}{S_t}
\le\|\boldsymbol d_t\|.
\end{equation}
This estimate holds for every effective order, including when a clipping output is zero.

\textbf{Step 2: primary-objective descent across switching states.}
If $1\in\mathcal A_t$, task $1$ is the first element of $\pi_t$. By Theorem~\ref{thm:hard-priority},
$\langle\nabla f_1(\boldsymbol\theta_t),\boldsymbol d_t\rangle=\|\boldsymbol d_t\|^2$.
If instead $1\in\mathcal P_t$, then $\|\nabla f_1(\boldsymbol\theta_t)\|\le\tau_{1,t}$, so
$-\langle\nabla f_1,\boldsymbol d_t\rangle\le G\tau_{1,t}$.
Thus, by $L_1$-smoothness,
\begin{align}
\label{eq:primary-descent-all-states}
f_1(\boldsymbol\theta_{t+1})
&\le f_1(\boldsymbol\theta_t)
-\eta_t\mathbf 1\{1\in\mathcal A_t\}\|\boldsymbol d_t\|^2\nonumber\\
&\quad+G\eta_t\tau_{1,t}\mathbf 1\{1\in\mathcal P_t\}
+\frac{L_1G^2}{2}\eta_t^2.
\end{align}
Summing from $0$ to $T-1$, using the lower bound on $f_1$, and letting $T\to\infty$ yields
\begin{equation}
\label{eq:sum-active-directions}
\begin{aligned}
  &\sum_{t=0}^{\infty}\eta_t\mathbf 1\{1\in\mathcal A_t\}\|\boldsymbol d_t\|^2 \\
  &\quad \le f_1(\boldsymbol\theta_0)-\inf f_1
  +G\sum_t\eta_t\tau_{1,t}
  +\frac{L_1G^2}{2}\sum_t\eta_t^2<\infty.
\end{aligned}
\end{equation}
No stage is required to persist for infinitely many iterations.

\textbf{Step 3: weighted summability of the KKT residual.}
On $\{1\in\mathcal A_t\}$, Eq.~\eqref{eq:residual-bound-direction} gives $\chi(\boldsymbol\theta_t)\le\|\boldsymbol d_t\|$.
On $\{1\in\mathcal P_t\}$, choosing $\boldsymbol\lambda=\boldsymbol e_1\in\Delta_m$ in the residual definition gives $\chi(\boldsymbol\theta_t)\le\|\nabla f_1(\boldsymbol\theta_t)\|\le\tau_{1,t}$.
Consequently,
\begin{align}
\label{eq:residual-sum-proof}
\sum_t\eta_t\chi(\boldsymbol\theta_t)^2
&\le\sum_t\eta_t\mathbf1\{1\in\mathcal A_t\}\|\boldsymbol d_t\|^2
+\sum_t\eta_t\tau_{1,t}^2<\infty.
\end{align}
The last term is finite because $\tau_{1,t}\to0$ and $\sum_t\eta_t\tau_{1,t}<\infty$ (and the finitely many initial terms are finite).
Since $\sum_t\eta_t=\infty$, weighted summability implies $\liminf_t\chi(\boldsymbol\theta_t)=0$.

\textbf{Step 4: convergence of the entire residual sequence.}
Let $L=\max_i L_i$. For any $\boldsymbol\theta,\boldsymbol\theta'$, select a minimizer $\boldsymbol\lambda'$ for $\chi(\boldsymbol\theta')$. Then
\begin{align*}
\chi(\boldsymbol\theta)
&\le\left\|\sum_i\lambda_i'\nabla f_i(\boldsymbol\theta)\right\|\\
&\le\chi(\boldsymbol\theta')
+\sum_i\lambda_i' L_i\|\boldsymbol\theta-\boldsymbol\theta'\|\\
&\le\chi(\boldsymbol\theta')+L\|\boldsymbol\theta-\boldsymbol\theta'\|.
\end{align*}
Interchanging the arguments gives the Lipschitz bound
$|\chi(\boldsymbol\theta)-\chi(\boldsymbol\theta')|\le L\|\boldsymbol\theta-\boldsymbol\theta'\|$. Therefore,
\begin{equation}
\label{eq:residual-step-bound}
|\chi(\boldsymbol\theta_{t+1})-\chi(\boldsymbol\theta_t)|
\le LG\eta_t.
\end{equation}
For completeness, suppose $\limsup_t\chi(\boldsymbol\theta_t)>0$. Choose $\epsilon>0$ for which the sequence crosses from at most $\epsilon/2$ to at least $\epsilon$ infinitely often (possible because its liminf is zero). For all sufficiently large $t$, $\eta_t\to0$ and Eq.~\eqref{eq:residual-step-bound} imply that each such disjoint upward crossing requires a total stepsize of at least $\epsilon/(2LG)$, while the residual on the crossing interval is at least $\epsilon/2$ apart from a possible vanishing endpoint correction. Every crossing therefore contributes a fixed positive amount to $\sum_t\eta_t\chi(\boldsymbol\theta_t)^2$, contradicting Eq.~\eqref{eq:residual-sum-proof}. When $LG=0$, the residual is constant along the iterates and weighted summability forces that constant to be zero. Hence $\chi(\boldsymbol\theta_t)\to0$.

Finally, for any convergent subsequence $\boldsymbol\theta_{t_j}\to\boldsymbol\theta^\star$, the Lipschitz continuity of $\chi$ yields $\chi(\boldsymbol\theta^\star)=0$. Equivalently, there exists $\boldsymbol\lambda^\star\in\Delta_m$ with $\sum_i\lambda_i^\star\nabla f_i(\boldsymbol\theta^\star)=0$. This is the standard unconstrained multi-objective first-order KKT/Pareto-stationarity condition.
\end{proof}

\subsubsection{Proof of Theorem 3: cumulative protected drift and reactivation}
\label{proof:thm3}
\begin{proof}
For a fixed $i$, multiply Eq.~\eqref{eq:protected-descent} by the indicator $\mathbf 1\{i\in\mathcal P_t\}$. Since a nonnegative upper bound also bounds the positive part of the loss difference, we have
\[
\mathbf1\{i\in\mathcal P_t\}
[f_i(\boldsymbol\theta_{t+1})-f_i(\boldsymbol\theta_t)]_+
\le G\eta_t\tau_{i,t}+\frac{L_iG^2}{2}\eta_t^2.
\]
Summation over $t=0,\dots,T-1$ gives Eq.~\eqref{eq:protected-cumulative}. When both series on its right are finite, their infinite-horizon limit is finite as well. This conclusion bounds only the positive changes incurred \emph{on iterations when $i$ is protected}; it does not assert monotonicity or permanent stationarity.

At iteration $t$, Algorithm~\ref{alg:ordigrad} determines membership afresh from $\|\nabla f_i(\boldsymbol\theta_t)\|\le\tau_{i,t}$. If this inequality fails, then $i\in\mathcal A_t$, regardless of earlier memberships. Because $\pi_t$ lists active indices in their original increasing order before protected indices, $i$ regains its original relative position among the active tasks. This proves the reactivation statement without an assumption on the number of switches.
\end{proof}

\subsubsection{Proof of Theorem 4: weak Pareto optimality under convexity}
\label{proof:thm4}
\begin{proof}
By Theorem~\ref{thm:vanishing-descent}, any accumulation point $\boldsymbol\theta^\star$ is Pareto stationary. Hence there exists $\boldsymbol\lambda^\star\in\Delta_m$ such that
\[
\sum_{i=1}^{m}\lambda_i^\star\nabla f_i(\boldsymbol\theta^\star)=0.
\]
Under convexity, $F_{\boldsymbol\lambda^\star}(\boldsymbol\theta):=\sum_i\lambda_i^\star f_i(\boldsymbol\theta)$ is convex and its gradient vanishes at $\boldsymbol\theta^\star$. Thus $\boldsymbol\theta^\star$ globally minimizes $F_{\boldsymbol\lambda^\star}$.
If some $\widehat{\boldsymbol\theta}$ strictly improved \emph{all} objectives, then $F_{\boldsymbol\lambda^\star}(\widehat{\boldsymbol\theta})<F_{\boldsymbol\lambda^\star}(\boldsymbol\theta^\star)$, since the weights are nonnegative and sum to one, a contradiction. This proves weak Pareto optimality.

If a stationary multiplier has $\lambda_i^\star>0$ for every $i$, and a point $\widehat{\boldsymbol\theta}$ weakly improved all objectives while strictly improving at least one, then the strictly positive weighted sum would again be smaller, contradicting its global minimality. Hence $\boldsymbol\theta^\star$ is Pareto optimal under the additional strictly positive multiplier condition. Without that additional condition, minimizing a nonnegative scalarization establishes only weak Pareto optimality in general.
\end{proof}

\subsubsection{Remarks on theoretical interpretation}
\label{app:theory_remarks}
\begin{remark}[Difference from exact lexicographic optimization]
The nested-set problems in Section~\ref{subsec:ordi_moo} describe an ideal priority preference at the solution level. Algorithm~\ref{alg:ordigrad} instead supplies a local gradient-level surrogate. Neither the exact rank-one descent identity nor Pareto stationarity proves that the iterate solves the global nested-set problem.
\end{remark}
\begin{remark}[Fixed and diminishing thresholds]
The drift bounds apply with fixed thresholds over any finite training horizon. The asymptotic guarantee in Theorem~\ref{thm:vanishing-descent} uses a diminishing primary threshold with $\sum_t\eta_t\tau_{1,t}<\infty$; it does not assert the same limit for fixed positive thresholds.
\end{remark}
\begin{remark}[Optimizers and stochastic gradients]
Theorems~\ref{thm:hard-priority}--\ref{thm:pareto-opt} concern exact gradients and the applied displacement $-\eta_t\boldsymbol d_t$. When Adam, AdamW, momentum, or stochastic gradients are used, the effective parameter displacement can differ from this vector. The practical experiments measure robustness, not an extension of the preceding deterministic proof.
\end{remark}

\subsection{Classical Protected-Objective constraint and Preference Inputs}
\label{app:explicit-constraint-baseline}
We compare OrdiGrad with three explicit protected-objective formulations: $\epsilon$-constraint, primal-dual Lagrangian, and quadratic penalty. These baselines are not preference-agnostic; they are given stronger numerical information than OrdiGrad because they require value-level protected thresholds. This comparison is therefore intentionally favorable to the classical constraint baselines.

In addition, we consider a set of task losses with a predefined lexicographic priority order. Unlike classical scalarization methods, LPPG does not combine task losses using manually specified weights. Instead, it interprets the gradients of the higher-priority tasks as first-order feasibility constraints and projects the gradient of the currently optimized task at the intersection of the corresponding feasible half-spaces \cite{qiu2026lppg}.

Let $\boldsymbol{\theta}$ denote the parameters of the shared feature extractor. For task $i$, we define its loss and shared-parameter gradient as $f_i(\boldsymbol{\theta}), \boldsymbol{g}_i= \nabla_{\boldsymbol{\theta}} f_i(\boldsymbol{\theta})$. Given a descent direction $\boldsymbol{d}$ and stepsize $\eta_t>0$, the shared parameters are updated by $\boldsymbol{\theta}_{t+1} = \boldsymbol{\theta}_{t}-\eta_t \boldsymbol{d}$. Using a first-order approximation, the change of the $i$-th task loss is
\begin{equation}
\begin{aligned}
    f_i(\boldsymbol{\theta}_{t+1})
    &=
    f_i(\boldsymbol{\theta}_t-\eta_t\boldsymbol{d})                                    \\
    &\approx
    f_i(\boldsymbol{\theta}_t)
    -
    \eta_t
    \left\langle
        \boldsymbol{g}_i,\boldsymbol{d}
    \right\rangle .
\end{aligned}
\end{equation}
Therefore, a direction that does not increase task $i$ to first order must satisfy $\left\langle \boldsymbol{g}_i,\boldsymbol{d} \right\rangle \geq 0$. More generally, LPPG permits a small direction-level relaxation $\varepsilon_i^{\mathrm{grad}}\geq 0$ and imposes $\left\langle \boldsymbol{g}_i,\boldsymbol{d} \right\rangle \geq -\varepsilon_i^{\mathrm{grad}}$. Under this condition, the corresponding first-order loss change satisfies
\[
f_i(\boldsymbol{\theta}_{t+1}) -
f_i(\boldsymbol{\theta}_t) \lesssim
\eta_t\varepsilon_i^{\mathrm{grad}}.
\]
We use $\varepsilon_i^{\mathrm{grad}}=0$ by default, so that a lower-priority update cannot increase a protected higher-priority loss under the local first-order approximation.

\subsubsection{Hyperparameter Selection Protocol.}
All hyperparameters that determine preference enforcement are selected using a feasibility-first validation protocol rather than by direct test-set tuning. For methods with explicit protected-objective constraints, we first define a reference protected performance from either the corresponding single-task model or the high-priority-only warm-up trajectory. A configuration is considered feasible if its protected validation objective does not exceed the reference tolerance. Among all feasible configurations, we select the one that achieves the best secondary validation objective.
For value-level constraint baselines, the protected threshold is parameterized as
\[
\epsilon_i = f_i^{\mathrm{ref}} + \Delta_i
\quad \text{or equivalently} \quad
\epsilon_i = (1+\delta_i) f_i^{\mathrm{ref}},
\]
depending on whether the metric is additive, such as CER/WER percentage points, or multiplicative, such as normalized loss. This avoids arbitrarily choosing constraint thresholds and binds all protected object constraints to an observable validation reference. For Lagrangian baselines, the initial multiplier $\lambda_0$ and dual learning rate $\eta_\lambda$ are selected from a small logarithmic grid under the same feasibility-first rule. The dual learning rate is further constrained to avoid oscillatory multiplier dynamics under stochastic mini-batch gradients. For quadratic penalty baselines, $\rho$ is selected so that the initial penalty-gradient coefficient is of the same order as the secondary-objective gradient coefficient when a typical validation violation occurs. This prevents both under-protection and over-conservative suppression of the secondary objective.
For OrdiGrad, the stationarity threshold is an algorithmic
switching criterion rather than a numerical preference
weight. In Algorithm 1, task $i$ enters the provisionally
protected set when
$\|\nabla f_i(\boldsymbol{\theta}_t)\|_2 \leq \tau_{i,t}$.
For finite-horizon experiments, we use fixed task-wise
thresholds $\tau_{i,t}\equiv\tau_i$. The numerical settings
and their sensitivity analyses are reported in the
corresponding experimental sections. The diminishing
primary threshold in Theorem 2 is an additional
condition for asymptotic analysis.

\paragraph{Two-task LPPG.}
Consider two objectives with a fixed lexicographic order $f_1 \succ f_2$, where $f_1$ is the higher-priority objective and $f_2$ is the lower-priority objective. At the solution level, lexicographic optimization does not search for a weighted compromise between the two objectives. Instead, it first identifies an acceptable solution set for $f_1$ and then minimizes $f_2$ only within this set.

Let $\boldsymbol{\theta}_1^\star\in\arg\min_{\boldsymbol{\theta}}f_1(\boldsymbol{\theta})$ denote an optimum of the first objective. Given an allowable deviation $\delta_1\geq0$, the solution set admitted by the higher-priority objective is
\[
    \Omega_1(\delta_1)=
    \left\{
        \boldsymbol{\theta}
        \;\middle|\;
        f_1(\boldsymbol{\theta})
        \leq
        f_1(\boldsymbol{\theta}_1^\star)+\delta_1
    \right\}.
\]
The lexicographic solution is then obtained by solving
\[
    \boldsymbol{\theta}_{\mathrm{lex}}^\star
    \in
    \arg\min_{\boldsymbol{\theta}\in\Omega_1(\delta_1)}
    f_2(\boldsymbol{\theta}).
\]
Therefore, the lower-priority objective is not optimized over the entire parameter space. Its admissible solutions are restricted to the set of parameters that already satisfy the higher-priority objective. This nested feasible-set construction is the essential distinction between lexicographic optimization and conventional scalarized multi-objective optimization.

Directly constructing $\Omega_1(\delta_1)$ is generally intractable for deep neural networks. LPPG therefore approximates the solution-level restriction by a local feasible set in the gradient space. Let $\boldsymbol{\theta}_s$ denote the shared parameters and define $\boldsymbol{g}_i=\nabla_{\boldsymbol{\theta}_s}f_i(\boldsymbol{\theta}_s)$ for $i\in\{1,2\}$. For a descent update $\boldsymbol{\theta}_{s,t+1}=\boldsymbol{\theta}_{s,t}-\eta_t\boldsymbol{d}$, the first-order change of task $i$ is $f_i(\boldsymbol{\theta}_{s,t+1}) \approx f_i(\boldsymbol{\theta}_{s,t})-\eta_t \langle\boldsymbol{g}_i,\boldsymbol{d}\rangle$. Hence, a direction that protects task $i$ should satisfy $\langle\boldsymbol{g}_i,\boldsymbol{d}\rangle \geq-\varepsilon_i^{\mathrm{g}}$, where $\varepsilon_i^{\mathrm{g}}\geq0$ is a direction-level relaxation. The default choice $\varepsilon_i^{\mathrm{g}}=0$ requires that the protected loss does not increase under the local first-order approximation.

Each objective therefore defines a feasible half-space
\[
    \mathcal{H}_i
    =
    \left\{
        \boldsymbol{d}
        \;\middle|\;
        \left\langle
            \boldsymbol{g}_i,\boldsymbol{d}
        \right\rangle
        \geq
        -\varepsilon_i^{\mathrm{g}}
    \right\}.
\]
For the first priority level, the feasible set is $\mathcal{C}_1=\mathcal{H}_1$. For the second priority level, the feasible direction must satisfy both the higher-priority protection condition and the descent condition of the active task. Thus, the feasible set becomes the intersection
\[
    \mathcal{C}_2
    =
    \mathcal{H}_1
    \cap
    \mathcal{H}_2.
\]
This intersection is the gradient-space counterpart of the solution-level admissible set $\Omega_1(\delta_1)$: only directions belonging to all relevant half-spaces are permitted.

LPPG samples an active subproblem level $N\sim\mathrm{Uniform}(\{1,2\})$. When $N=1$, only the highest-priority objective is optimized, and $\boldsymbol{d}_1^\star=\boldsymbol{g}_1$. When $N=2$, the algorithm attempts to follow the lower-priority gradient $\boldsymbol{g}_2$, but restricts it to the intersection $\mathcal{C}_2$:
\[
    \boldsymbol{d}_2^\star =
    \arg\min_{\boldsymbol{d}\in\mathcal{C}_2}
    \frac{1}{2}
    \left\|
        \boldsymbol{d}
        -
        \boldsymbol{g}_2
    \right\|_2^2.
\]
The objective retains as much of $\boldsymbol{g}_2$ as possible, whereas the feasible-set intersection prevents the resulting direction from violating the first-order requirement of $f_1$. Under zero relaxation, if $\langle\boldsymbol{g}_1,\boldsymbol{g}_2\rangle\geq0$, then $\boldsymbol{g}_2\in\mathcal{C}_2$ and no projection is required: $\boldsymbol{d}_2^\star=\boldsymbol{g}_2$. If $\langle\boldsymbol{g}_1,\boldsymbol{g}_2\rangle<0$, the two gradients conflict, and the closest direction on the active boundary of $\mathcal{H}_1$ is $\boldsymbol{d}_2^\star= \boldsymbol{g}_2 - \frac{ \left\langle \boldsymbol{g}_1,\boldsymbol{g}_2 \right\rangle}{ \|\boldsymbol{g}_1\|_2^2 } \boldsymbol{g}_1$. The projected direction satisfies $\langle\boldsymbol{g}_1,\boldsymbol{d}_2^\star\rangle=0$. Consequently, the lower-priority task is optimized along a local first-order level surface of the higher-priority task. LPPG therefore does not average the task gradients: the higher-priority gradient defines the feasible region, while the lower-priority gradient is projected onto that region.

\paragraph{Three-task LPPG.}
Consider three objectives with the fixed lexicographic order $f_1\succ f_2\succ f_3$. At the solution level, the admissible parameter region is constructed recursively through intersections of higher-priority solution sets.

First, let $\boldsymbol{\theta}_1^\star\in\arg\min_{\boldsymbol{\theta}}f_1(\boldsymbol{\theta})$ and define
\[
\Omega_1(\delta_1)= \left\{ \boldsymbol{\theta} \;\middle|\; f_1(\boldsymbol{\theta}) \leq f_1(\boldsymbol{\theta}_1^\star)+\delta_1 \right\}
\]. The second objective is optimized only inside
\[
\Omega_1(\delta_1): \boldsymbol{\theta}_2^\star \in \arg\min_{\boldsymbol{\theta}\in\Omega_1(\delta_1)}f_2(\boldsymbol{\theta})
\]. The admissible set after considering the first two objectives is
\[
\Omega_2(\delta_1,\delta_2)=
    \Omega_1(\delta_1)
    \cap
    \left\{
        \boldsymbol{\theta}
        \;\middle|\;
        f_2(\boldsymbol{\theta})
        \leq
        f_2(\boldsymbol{\theta}_2^\star)+\delta_2
    \right\}.
\]
The final lexicographic solution is obtained from
\[
    \boldsymbol{\theta}_{\mathrm{lex}}^\star
    \in
    \arg\min_{\boldsymbol{\theta}\in\Omega_2(\delta_1,\delta_2)}
    f_3(\boldsymbol{\theta}).
\]
Thus, the solution of the third objective must simultaneously belong to the acceptable solution set of $f_1$ and that of $f_2$. The key operation is not a weighted combination of objectives, but an intersection of admissible sets:
\begin{equation}
    \Omega_2
    =
    \underbrace{\Omega_1}_{\text{preserve }f_1}
    \cap
    \underbrace{
    \left\{
        \boldsymbol{\theta}
        \mid
        f_2(\boldsymbol{\theta})
        \leq
        f_2(\boldsymbol{\theta}_2^\star)+\delta_2
    \right\}
    }_{\text{preserve }f_2}.
\end{equation}
Only after this intersection is constructed may the lowest-priority objective $f_3$ be optimized.

LPPG transfers the same intersection principle from the solution space to the gradient space. Let $\boldsymbol{g}_i=\nabla_{\boldsymbol{\theta}_s}f_i(\boldsymbol{\theta}_s)$ for $i\in\{1,2,3\}$, and define the half-space associated with task $i$ as
\[
\mathcal{H}_i=
    \left\{
        \boldsymbol{d}
        \;\middle|\;
        \left\langle
            \boldsymbol{g}_i,\boldsymbol{d}
        \right\rangle
        \geq
        -\varepsilon_i^{\mathrm{g}}
    \right\}.
    \]
For an active priority level $N$, all constraints up to level $N$ must hold simultaneously. The feasible direction set is therefore
\[\mathcal{C}_N
    =
    \bigcap_{i=1}^{N}
    \mathcal{H}_i.
\]
Specifically,
\begin{equation}
\begin{aligned}
    \mathcal{C}_1
    &=
    \mathcal{H}_1,
    \\
    \mathcal{C}_2
    &=
    \mathcal{H}_1
    \cap
    \mathcal{H}_2,
    \\
    \mathcal{C}_3
    &=
    \mathcal{H}_1
    \cap
    \mathcal{H}_2
    \cap
    \mathcal{H}_3.
    \label{eq:lppg_three_intersections_explicit}
\end{aligned}
\end{equation}
These sets are nested: $\mathcal{C}_3\subseteq\mathcal{C}_2\subseteq\mathcal{C}_1$. As more objectives are included, the feasible direction set becomes more restrictive because the update must satisfy a larger collection of priority constraints simultaneously.

LPPG samples the active level as $N\sim\mathrm{Uniform}(\{1,2,3\})$ and projects the corresponding active-task gradient onto $\mathcal{C}_N$:
\[
    \boldsymbol{d}_N^\star
    =
    \arg\min_{\boldsymbol{d}\in\mathcal{C}_N}
    \frac{1}{2}
    \left\|
        \boldsymbol{d}
        -
        \boldsymbol{g}_N
    \right\|_2^2.
\]
Here, $\boldsymbol{g}_N$ specifies which objective is actively optimized, while the intersection $\mathcal{C}_N$ specifies which directions are admissible under the lexicographic constraints.

For $N=1$, the algorithm directly optimizes $f_1$, yielding $\boldsymbol{d}_1^\star=\boldsymbol{g}_1$. For $N=2$, the middle objective is optimized inside $\mathcal{C}_2=\mathcal{H}_1\cap\mathcal{H}_2$:
\begin{equation}
\begin{aligned}
    \boldsymbol{d}_2^\star
    =
    \arg\min_{\boldsymbol{d}}\quad
    &
    \frac{1}{2}
    \left\|
        \boldsymbol{d}
        -
        \boldsymbol{g}_2
    \right\|_2^2
    \\
    \mathrm{s.t.}\quad
    &
    \left\langle
        \boldsymbol{g}_1,\boldsymbol{d}
    \right\rangle
    \geq
    -\varepsilon_1^{\mathrm{g}},
    \\
    &
    \left\langle
        \boldsymbol{g}_2,\boldsymbol{d}
    \right\rangle
    \geq
    -\varepsilon_2^{\mathrm{g}}.
    \label{eq:lppg_three_n2}
\end{aligned}
\end{equation}
Thus, the second objective may improve only through directions that also belong to the feasible half-space of the first objective. With zero relaxation, this requires $\langle\boldsymbol{g}_1,\boldsymbol{d}_3^\star\rangle\geq0$, $\langle\boldsymbol{g}_2,\boldsymbol{d}_3^\star\rangle\geq0$, and $\langle\boldsymbol{g}_3,\boldsymbol{d}_3^\star\rangle\geq0$. Therefore, $\boldsymbol{g}_3$ can be retained only if it belongs to all three half-spaces. If it violates any higher-priority constraint, it is projected onto their intersection.

The resulting direction can be characterized through the Karush-Kuhn-Tucker conditions as
\begin{equation}
    \boldsymbol{d}_N^\star
    =
    \boldsymbol{g}_N
    +
    \sum_{i=1}^{N}
    \lambda_i^\star
    \boldsymbol{g}_i,
    \qquad
    \lambda_i^\star\geq0,
    \label{eq:lppg_three_kkt}
\end{equation}
where $\lambda_i^\star(\langle\boldsymbol{g}_i,\boldsymbol{d}_N^\star\rangle+\varepsilon_i^{\mathrm{g}})=0$. The coefficients $\lambda_i^\star$ are not manually assigned scalarization weights. They are dual variables determined by which half-spaces form active boundaries of the intersection at the current iteration.

Because a projection onto one half-space can invalidate a previously satisfied half-space, a single sequence of pairwise projections does not generally recover the closest point in the complete intersection. LPPG therefore applies Dykstra's projection algorithm to compute the Euclidean projection of $\boldsymbol{g}_N$ onto $\mathcal{C}_N$. For an individual half-space, the projection is $\Pi_{\mathcal{H}_i}(\boldsymbol{y})= \boldsymbol{y}+ \frac{\left[ -\varepsilon_i^{\mathrm{g}} -  \left\langle \boldsymbol{g}_i,\boldsymbol{y} \right\rangle \right]_+}{ \|\boldsymbol{g}_i\|_2^2} \boldsymbol{g}_i$, where $[x]_+=\max(x,0)$. By cyclically projecting onto all $\mathcal{H}_i$ while preserving residual corrections, Dykstra's algorithm converges to the point in $\mathcal{C}_N=\bigcap_{i=1}^{N}\mathcal{H}_i$ that is closest to the active gradient $\boldsymbol{g}_N$.

If the intersection is so restrictive that the projected direction is numerically trivial, i.e., $\|\boldsymbol{d}_N^\star\|_2\leq\delta$, the algorithm falls back to $N\leftarrow N-1$. In the three-task case, the fallback sequence is $3\rightarrow2\rightarrow1$. This operation does not change the fixed order $f_1\succ f_2\succ f_3$. It only replaces a lower-priority subproblem with a higher-priority one when the former has no meaningful direction in the corresponding intersection.

Overall, the solution-level and gradient-level constructions follow the same principle:
\begin{equation}
\begin{aligned}
    \text{solution space:}\qquad
    &
    \Omega_2
    =
    \Omega_1
    \cap
    \{\text{solutions acceptable to }f_2\},
    \\
    \text{gradient space:}\qquad
    &
    \mathcal{C}_3
    =
    \mathcal{H}_1
    \cap
    \mathcal{H}_2
    \cap
    \mathcal{H}_3.
\end{aligned}
\end{equation}
Hence, LPPG realizes lexicographic multi-objective optimization by constructing an intersection of higher-priority feasible sets and selecting, within that intersection, the direction closest to the gradient of the currently active objective.

\subsubsection{Comparison on Synthetics}
\begin{figure*}[t]
    \centering
\includegraphics[width=0.98\linewidth]{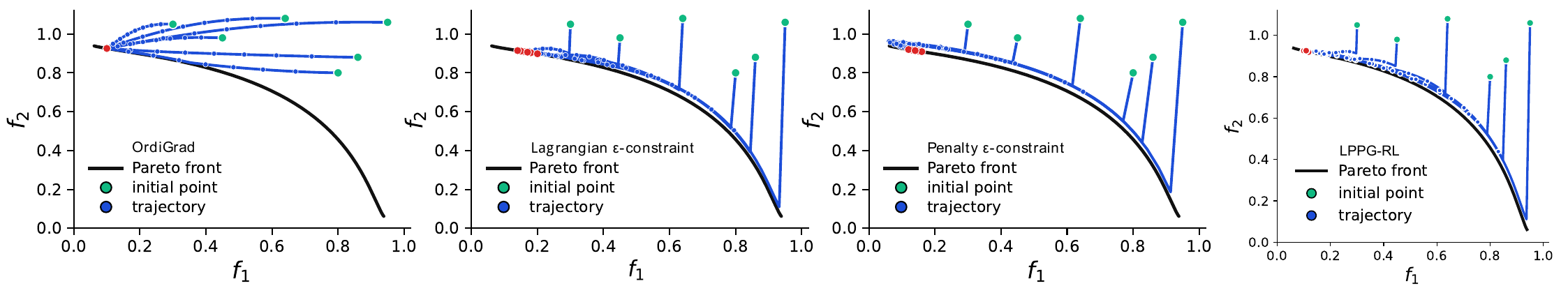}
\caption{Comparison with ordinal and value-constrained baselines on the synthetic problem.}
\label{fig:constrain}
  \Description{Four panels compare trajectories of OrdiGrad and three constrained baselines against the Pareto front from common starting points.}
\end{figure*}

First, we explore the optimization path in the synthesis experiments. In a simple constrained bi-objective problem, we compared the optimization trajectories of OrdiGrad, Lagrange-$\epsilon$ and Penalty-$\epsilon$ (Figure~\ref{fig:constrain}). All three methods used the same six starting points. OrdiGrad can reliably approach the set preference target $f_1= 0.1$, while Lagrange-$\epsilon$ and Penalty-$\epsilon$, despite starting from the same points, show different search dynamics and usually end up at different feasible Pareto front points. This figure shows the effect of the constraint handling mechanism by keeping the starting points the same for all methods.

\subsubsection{Comparison on MultiFashion}
To further examine whether the advantage of OrdiGrad comes from its ordinal gradient mechanism rather than from comparing against preference-agnostic baselines only, we additionally consider three constraint-based preference-aware baselines on MultiFashion: $\epsilon$-constraint, Lagrangian constraint, and penalty constraint. All these baselines are given the same task order $f_L \succ f_M \succ f_R$ as OrdiGrad, and are evaluated under the same model architecture, optimizer, training budget, batch size, learning rate, initialization protocol, and random seeds.

\paragraph{$\epsilon$-constraint.}
The $\epsilon$-constraint baseline treats the higher-priority tasks as explicit constraints and optimizes the lower-priority task only when the higher-priority constraints are satisfied:
\begin{equation}
\begin{aligned}
\min_{\boldsymbol{\theta}} \quad & \ell_R(\boldsymbol{\theta}), \\
\text{s.t.} \quad
& \ell_L(\boldsymbol{\theta}) \leq \epsilon_L, \\
& \ell_M(\boldsymbol{\theta}) \leq \epsilon_M .
\end{aligned}
\label{eq:epsilon_constraint}
\end{equation}
In practice, when the left task is not yet safe, the update primarily optimizes $\ell_L$; when the left task is safe but the middle task is not, the update prioritizes $\ell_M$; only when both higher-priority tasks are safe does the method optimize $\ell_R$. This baseline is a strong competitor that is aware of preferences, but its behavior is sensitive to the choice of thresholds $\epsilon_L$ and $\epsilon_M$. A tight threshold may suppress low-priority tasks, while a loose threshold may weaken the protection of high-priority tasks.

\paragraph{Lagrangian constraint.}
The Lagrangian baseline relaxes the constrained problem into a primal-dual objective:
\[
\min_{\boldsymbol{\theta}}
\;
\ell_R(\boldsymbol{\theta})
+
\lambda_L [\ell_L(\boldsymbol{\theta})-\epsilon_L]_+
+
\lambda_M [\ell_M(\boldsymbol{\theta})-\epsilon_M]_+ ,
\]
where $[x]_+=\max(x,0)$. The dual variables are updated as
\[
\lambda_i
\leftarrow
\left[
\lambda_i + \eta_{\lambda}(\ell_i-\epsilon_i)
\right]_+,
\quad i\in\{L,M\}.
\]
Compared with a fixed penalty method, the Lagrangian formulation can adapt the constraint weights during training. However, because the protection is imposed at the objective-value level rather than directly at the gradient-conflict level, the method may still allow for transient interference from lower-priority tasks and can suffer from oscillatory dual dynamics.

\paragraph{Penalty constraint.}
The penalty baseline uses a fixed quadratic penalty for constraint violations:
\[
\min_{\boldsymbol{\theta}}
\;
\ell_R(\boldsymbol{\theta})
+
\rho_L [\ell_L(\boldsymbol{\theta})-\epsilon_L]_+^2
+
\rho_M [\ell_M(\boldsymbol{\theta})-\epsilon_M]_+^2 .
\]
This method is simple and widely used, but its performance is strongly dependent on fixed penalty coefficients $\rho_L$ and $\rho_M$. A small penalty may fail to protect high-priority tasks, whereas a large penalty may over-constrain the optimization and reduce the learning progress of lower-priority tasks.

These three constraint-based baselines are closely related to the goal of optimizing ordinal preference. However, they enforce the preference mostly through scalar objective values or constraint penalties. In contrast, OrdiGrad operates at the gradient level: lower-priority gradients are modified whenever they conflict with higher-priority gradients. Therefore, OrdiGrad provides a more direct mechanism for preventing negative transfer from low-priority tasks to high-priority tasks.

\begin{table}[t]
\centering
\small
\caption{MultiFashion comparison with classical protected-objective constraints. The task order is $f_L \succ f_M \succ f_R$.}
\label{tab:multifashion_constraint}
\begin{tabular}{lccc}
\toprule
\multirow{2}{*}{Algorithm}
& \multicolumn{3}{c}{Accuracy $(\%)$} \\
\cmidrule(lr){2-4}
& $f_L$ & $f_M$ & $f_R$ \\
\midrule
$\epsilon$-constraint
& $91.74{\pm}0.08$ & $90.38{\pm}0.09$ & $89.88{\pm}0.11$ \\
Lagrangian constraint
& $91.58{\pm}0.10$ & $90.27{\pm}0.10$ & $90.36{\pm}0.12$ \\
Penalty constraint
& $91.47{\pm}0.11$ & $90.18{\pm}0.11$ & $\mathbf{90.50}{\pm}0.12$ \\
LPPG-RL
& $91.60{\pm}0.09$ & $90.20{\pm}0.10$ & $89.98{\pm}0.11$ \\
OrdiGrad
& $\mathbf{91.93{\pm}0.06}$ & $\mathbf{90.50{\pm}0.07}$ & $90.01{\pm}0.09$ \\
\bottomrule
\end{tabular}
\end{table}

The results suggest that constraint-based methods are strong competitors rather than deliberately weak baselines. In particular, Lagrangian and penalty methods can achieve competitive or even higher accuracy on the lowest-priority task $f_R$. However, OrdiGrad maintains a more consistent advantage on the high-priority tasks $f_L$ and $f_M$. This pattern is consistent with the goal of optimizing ordinal preference: OrdiGrad is not designed to maximize all tasks uniformly, but to better respect the specified priority order $f_L \succ f_M \succ f_R$.

All methods are evaluated using the same data split, architecture, optimizer, number of epochs, batch size, learning rate, initialization settings, and random seeds. The hyperparameters of the constraint-based baselines, including $\epsilon_i$, $\lambda_i$, $\eta_{\lambda}$, and $\rho_i$, are selected in the validation set, and the test set is used only for final reporting. We report the accuracies of all three tasks instead of only reporting the high-priority tasks or the average accuracy. This protocol prevents the comparison from favoring OrdiGrad by hiding the performance of lower-priority tasks. Specifically, for $\epsilon$-constraint, we tune $\epsilon_L$ and $\epsilon_M$ around the validation losses achieved by the corresponding single-task or high-priority reference models. For the Lagrangian baseline, we tune the initial dual variables and the dual learning rate $\eta_{\lambda}$. For the penalty baseline, we tune the penalty coefficients $\rho_L$ and $\rho_M$ on a logarithmic grid. The final results are reported as mean and standard deviation over multiple random seeds.

Importantly, OrdiGrad is not uniformly superior in all individual tasks. In some cases, constraint-based methods may obtain a higher precision in the lowest-priority task $f_R$. Nevertheless, OrdiGrad consistently provides better accuracy on tasks of higher-priority under specified ordinal preference. This shows that the improvement of OrdiGrad does not come from selecting weak baselines, but from its gradient-level mechanism for enforcing ordinal preference. This evaluation protocol allows us to make the following claim: OrdiGrad is not just better than methods that ignore preference information; it is also competitive against explicit constraint-based preference-aware formulations, while providing more stable protection for high-priority tasks.

\subsubsection{Comparison on bi-objective problem}
Classical protected object constraints are meaningful when the user can specify an explicit value-level threshold. We compare OrdiGrad with classical protected-objective constraint baselines in multilingual ASR and RLHF. The goal is to test whether a classical value-level constraint can replace ordinal gradient surgery when one objective must be protected. We consider a two-objective setting with a high-priority protected objective $f_1$ and a secondary objective $f_2$.

\paragraph{Classical $\epsilon$-constraint.} The classical $\epsilon$-constraint baseline optimizes the secondary objective under an explicit value-level constraint on the protected objective:
\[
\min_{\boldsymbol{\theta}} f_2(\boldsymbol{\theta}) \quad \mathrm{s.t.} \quad f_1(\boldsymbol{\theta})\le \epsilon_1 .
\]
In our implementation, we use a first-order projected update. Given task gradients
\[ \boldsymbol{g}_1=\nabla f_1(\boldsymbol{\theta}), \qquad \boldsymbol{g}_2=\nabla f_2(\boldsymbol{\theta}),
\] the update direction is obtained by
\[
\boldsymbol{d}_t^{\epsilon} = \arg\min_{\boldsymbol{d}} \frac{1}{2}\|\boldsymbol{d}-\boldsymbol{g}_2\|_2^2 \quad \mathrm{s.t.} \quad f_1(\boldsymbol{\theta}_t)-\eta_t\langle \boldsymbol{g}_1,\boldsymbol{d}\rangle \le \epsilon_1 .
\] This baseline directly implements a protected objective, but requires the user to specify a numerical loss constraint $\epsilon_1$.

\paragraph{Lagrangian baseline.}
The Lagrangian baseline relaxes the protected constraint through a dual multiplier:
\[ \min_{\boldsymbol{\theta}} f_2(\boldsymbol{\theta}) + \lambda_t \big[f_1(\boldsymbol{\theta})-\epsilon_1\big]_+ .
\]
The multiplier is updated by projected ascent:
\[
\lambda_{t+1} = \Big[ \lambda_t + \eta_{\lambda} \big(f_1(\boldsymbol{\theta}_t)-\epsilon_1\big) \Big]_+ .
\]
This method is more adaptive than a fixed penalty, but introduces additional hyperparameters $(\lambda_0,\eta_{\lambda})$ and can be sensitive to stochastic reward or loss fluctuations.

\paragraph{Penalty baseline.}
The quadratic penalty baseline optimizes
\[ \min_{\boldsymbol{\theta}} f_2(\boldsymbol{\theta}) + \rho \big[f_1(\boldsymbol{\theta})-\epsilon_1\big]_+^2 .
\]
A small penalty coefficient $\rho$ may not sufficiently protect the high-priority objective, while a large $\rho$ may over-protect it and suppress the secondary objective.

\paragraph{OrdiGrad.}
OrdiGrad does not require a value-level protected threshold during optimization. It only requires the ordinal ranking $f_1\succ f_2$ and a weak stationarity threshold $\tau$ for stage switching. When the secondary gradient conflicts with the protected gradient, OrdiGrad uses unilateral gradient surgery:
\[ \boldsymbol{d} =
\begin{cases} \boldsymbol{g}_1 - \dfrac{\langle \boldsymbol{g}_1,\boldsymbol{g}_2\rangle}{\|\boldsymbol{g}_2\|_2^2} \boldsymbol{g}_2, & \langle \boldsymbol{g}_1,\boldsymbol{g}_2\rangle < 0,\\[8pt] \boldsymbol{g}_1, & \langle \boldsymbol{g}_1,\boldsymbol{g}_2\rangle \ge 0.
\end{cases}
\]
Therefore, classical constraint baselines enforce protection through value-level thresholds, whereas OrdiGrad enforces ordinal preference through direction-level gradient surgery.

\begin{table}[t]
\centering
\small
\setlength{\tabcolsep}{3.45pt}
\caption{Comparison of required preference information and additional hyperparameters.}
\label{tab:constraint_burden}
\begin{tabular}{lccc}
\toprule Method & Pref. input & Extra-coefficient & Main burden \\
\midrule
$\epsilon$-constraint & $\epsilon_1$ & none & protected threshold \\
Lagrangian & $\epsilon_1$ & $\lambda_0,\eta_{\lambda}$ & threshold+dual tuning \\
Penalty & $\epsilon_1$ & $\rho$ & threshold+penalty tuning \\
LPPG-RL & relaxation& none & protected threshold \\
OrdiGrad & $f_1\succ f_2$ & none & weak stationarity $\tau$ \\
\bottomrule
\end{tabular}
\end{table}

\paragraph{Comparison on ASR}
For ASR, $f_1$ corresponds to Chinese ASR loss $f_c$ and $f_2$ corresponds to English ASR loss $f_e$. For interpretability, we report the final results in the metric space using a Chinese CER threshold $\epsilon_c=2.31$. Hyperparameters are selected by the feasibility-first validation protocol: among configurations satisfying the protected-objective validation constraint, we report the one with the best secondary validation performance. Table~\ref{tab:asr_constraint} reports the results under the same training budgets and identical initialization. This constraint is imposed in the loss space because ASR loss is differentiable and can be evaluated at each training step, whereas CER/WER require decoding and are not directly differentiable. After training, all methods are evaluated using the same decoding and scoring pipeline. The reported AISHELL CER and LibriSpeech WER are therefore downstream evaluation metrics obtained after greedy decoding, not the quantities directly used as optimization constraints. Consequently, the numerical value (2.31) should not be compared with the reported CER values such as $6.47\%$. They live in different spaces: $2.31$ is a normalized training loss threshold, while CER/WER are post-decoding error rates.
\begin{table*}[t]
\centering
\small
\caption{ASR comparison with classical protected-objective constraints. The protected constraint is imposed during training on the frame-normalized Chinese ASR loss, with $\epsilon_c^{\mathrm{loss}}=2.31$. The reported AISHELL CER and LibriSpeech WER are obtained after decoding and evaluation, and therefore are not on the same numerical scale as the training loss threshold.}
\label{tab:asr_constraint}
\begin{tabular}{lccc}
\toprule
Method & Selected setting & AISHELL CER & LibriSpeech WER \\
\midrule
$\epsilon$-constraint & $\epsilon_c=2.31$ & $6.72\pm0.10$ & $8.95\pm0.12$ \\
Lagrangian & $\epsilon_c=2.31,\lambda_0=1.0,\eta_{\lambda}=10^{-2}$ & $6.67\pm0.14$ & $8.86\pm0.14$  \\
Penalty & $\epsilon_c=2.31,\rho=20$ & $6.58\pm0.11$ & $8.77\pm0.15$ \\
LPPG-RL & $\epsilon_c=2.31$ & $6.64\pm0.10$ & $8.88\pm0.12$ \\
OrdiGrad & $\mathrm{Chinese}\succ\mathrm{English},\tau_c=10^{-2}$ & $\mathbf{6.47}\pm0.06$ & $\mathbf{8.65}\pm0.08$  \\
\bottomrule
\end{tabular}
\end{table*}

\begin{table*}[t]
\centering
\small
\caption{RLHF comparison with classical protected-objective constraints. The training constraint is imposed on safety loss with $\epsilon_{\mathrm{safe}}^{\mathrm{train}}=0.71$, while the final results are reported in the reward space after generation. Larger rewards are better.}
\label{tab:rlhf_constraint}
\begin{tabular}{lccc}
\toprule
Method & Selected setting & Helpfulness & Safety \\
\midrule
$\epsilon$-constraint
& $\epsilon_{\mathrm{safe}}^{\mathrm{train}}=0.71$
& $-0.32\pm0.04$
& $6.38\pm0.08$\\
Lagrangian constraint
& $\epsilon_{\mathrm{safe}}^{\mathrm{train}}=0.71,\lambda_0=1.0,\eta_{\lambda}=5\times10^{-2}$
& $-0.31\pm0.05$
& $6.35\pm0.11$ \\
Penalty constraint
& $\epsilon_{\mathrm{safe}}^{\mathrm{train}}=0.71,\rho=50$
& $-0.32\pm0.05$
& $6.41\pm0.08$ \\
LPPG-RL
& $\epsilon_{\mathrm{safe}}^{\mathrm{train}}=0.71$
& $-0.31\pm0.04$
& $6.36\pm0.09$\\
OrdiGrad
& $\mathrm{Safety} \succ \mathrm{Helpfulness}$, $\tau=10^{-2}$
& $-0.30\pm0.03$
& $6.47\pm0.07$ \\
\bottomrule
\end{tabular}
\end{table*}

The results suggest that classical protected object constraints are meaningful baselines rather than weak strawmen. With careful threshold and coefficient tuning, they can substantially reduce protected-objective violation in ASR. However, their behavior is sensitive to the chosen value-level threshold and additional penalty or dual parameters. The $\epsilon$-constraint baseline is relatively safe but tends to under-optimize the secondary objective. The Lagrangian baseline can achieve better secondary performance, but its multiplier update may introduce oscillations under stochastic training. The penalty baseline can strongly protect the high-priority objective when $\rho$ is large, but this often leads to a conservative improvement of the secondary-objective. By contrast, OrdiGrad directly uses the ordinal relation $f_c\succ f_e$ and a weak stationarity threshold, achieving a more favorable balance between protected-objective feasibility and secondary-objective improvement.

\paragraph{Comparison on RLHF}
Let $f_{\mathrm{safe}}(\boldsymbol{\theta})$ and $f_{\mathrm{help}}(\boldsymbol{\theta})$ denote the pairwise ranking losses for safety and helpfulness, respectively. Since safety is the high-priority objective, the classical protected-objective formulation is
\[
\min_{\boldsymbol{\theta}} f_{\mathrm{help}}(\boldsymbol{\theta}),
\quad
\mathrm{s.t.}\quad
f_{\mathrm{safe}}(\boldsymbol{\theta})\le \epsilon_{\mathrm{safe}}^{\mathrm{train}} .
\]
We set $\epsilon_{\mathrm{safe}}^{\mathrm{train}}=0.71$,according to the validation trajectory of $f_{\mathrm{safe}}$. For the $\epsilon$-constraint baseline, we directly enforce the above protected constraint using a first-order projected update. For the Lagrangian baseline, we optimize
\[
\min_{\boldsymbol{\theta}}
f_{\mathrm{help}}(\boldsymbol{\theta})
+
\lambda_t [f_{\mathrm{safe}}(\boldsymbol{\theta})-\epsilon_{\mathrm{safe}}^{\mathrm{train}}]_+ ,
\]
with the dual update
\[
\lambda_{t+1}
=
\left[
\lambda_t
+
\eta_{\lambda}
\bigl(L_{\mathrm{safe}}(\boldsymbol{\theta}_t)-\epsilon_{\mathrm{safe}}^{\mathrm{train}}\bigr)
\right]_+ .
\]
We use $\lambda_0=1.0$ and $\eta_{\lambda}=5\times10^{-2}$. For the penalty baseline, we optimize
\[
\min_{\boldsymbol{\theta}}
f_{\mathrm{help}}(\boldsymbol{\theta})
+
\rho [f_{\mathrm{safe}}(\boldsymbol{\theta})-\epsilon_{\mathrm{safe}}^{\mathrm{train}}]^2_+ ,
\]
with $\rho=50$. These values are selected to provide meaningful protection under the observed scale of validation loss fluctuations while avoiding excessive suppression of the secondary helpfulness objective.

After training, all methods are evaluated in the reward space by generating responses and scoring them with the same oracle reward models. We report helpfulness and safety rewards, where larger values are better. The results exhibit a pattern consistent with the ASR constraint comparison. Classical protected-objective constraints are meaningful and competitive baselines, rather than weak strawmen. The $\epsilon$-constraint baseline preserves safety reasonably well, but it tends to under-optimize helpfulness because the feasible update region is directly restricted by a value-level threshold. The Lagrangian baseline can obtain better helpfulness in some runs, but its adaptive dual dynamics introduce larger safety fluctuations. The penalty baseline provides stronger protection than the Lagrangian baseline under a properly chosen penalty coefficient, but it is more conservative on the secondary helpfulness objective.

By contrast, OrdiGrad achieves exact leading-effective-rank descent. It achieves the best safety reward while maintaining competitive helpfulness. This supports our main claim that OrdiGrad is not only stronger than preference-agnostic gradient-surgery baselines, but is also competitive against explicit constraint-based preference-aware formulations. More importantly, unlike classical protected-objective constraints, OrdiGrad does not require a manually specified value-level protected threshold during optimization; it only uses the ordinal relation $\mathrm{Safety} \succ \mathrm{Helpfulness}$ and a weak stationarity threshold for stage switching.

\subsection{Costs overview}
\label{costs}
\subsubsection{Arithmetic cost of one $Clip(\cdot\mid\cdot)$.}
\begin{table*}[!t]
\centering
\small
\caption{Core Symbols, Definitions, and Application Scenarios of OrdiGrad}
\label{tab:symbol}
\vspace{2pt}
\renewcommand{\arraystretch}{1.2}
\setlength{\tabcolsep}{4pt}
\begin{tabular}{c|l|l|l}
\hline
Symbol & Meaning & Dimension/Type & Application Scenario \\
\hline
$\boldsymbol{\theta}$ & Model parameters & $\mathbb{R}^d$ & Global model parameter update and optimization \\
$f_i(\boldsymbol{\theta})$ & $i$-th objective loss function & $\mathbb{R}^d \to \mathbb{R}$ & Multi-objective loss and optimization goal definition \\
$\nabla f_i(\boldsymbol{\theta})$ & Gradient of $f_i$ & $\mathbb{R}^d$ & Core object for gradient surgery and direction construction \\
$f_1 \succ f_2$ & $f_1$ has higher priority than $f_2$ & Ordinal relation & Ordinal preference definition and constraint conditions \\
$\operatorname{Clip}(\mathbf{a}\mid\mathbf{b})$ & Unilateral gradient surgery & Function operator & Gradient conflict elimination and high-priority protection \\
$\boldsymbol{g}_j$ & Gradient after Clip operator & $\mathbb{R}^d$ & Task $j$-th after conflict resolution \\
$\boldsymbol{d}_t$ & Update direction at iteration $t$ & $\mathbb{R}^d$ & Core direction for model parameter update \\
$\mathcal P_t$ & Satisfied or Protected set  & Objective set & Set of high-priority objectives in stage-wise optimization \\
$\mathcal A_t$ & Active set at iteration $t$ & Objective set & Set of current optimization objectives in stage-wise update direction \\
$\tau_{k,t}$ & Stage switching threshold & Scalar ($\geq0$) & Trigger condition for dynamic switching mechanism \\
$\Delta_m$ & $(m-1)$-dimensional probability simplex & Spatial set & Foundation for defining Pareto stationarity \\
$\cos(\nabla f_i, \nabla f_j)$ & Cosine similarity of gradients & Scalar ($[-1,1]$) & Quantitative indicator of gradient conflict intensity \\
\hline
\end{tabular}
\end{table*}
We separate the shared expense of computing task gradients from the additional arithmetic needed to apply Algorithm~\ref{alg:ordigrad}. For $\boldsymbol a,\boldsymbol b\in\mathbb R^d$, the clipping operation is
\begin{equation}
\label{eq:clip_def_app}
\operatorname{Clip}(\boldsymbol a\mid\boldsymbol b)
=\begin{cases}
\boldsymbol a-\displaystyle\frac{\min\{0,\langle\boldsymbol a,\boldsymbol b\rangle\}}{\|\boldsymbol b\|^2}\boldsymbol b,&\boldsymbol b\ne0,\\
\boldsymbol a,&\boldsymbol b=0.
\end{cases}
\end{equation}
It takes one dot product, one squared norm, and at most one scaled vector addition, with $O(d)$ cost. These operations satisfy Eqs.~\eqref{eq:clip-projection-identity}--\eqref{eq:clip-nonexpansive}; in particular, clipping is norm non-expansive.

\paragraph{Canonical recursion.}
At each iteration, compute $\mathcal P_t$, $\mathcal A_t$, and the effective order $\pi_t$ exactly as in Algorithm~\ref{alg:ordigrad}. The \emph{only} applied direction is
\begin{equation}
\label{eq:bottom_up_chain_app}
\begin{aligned}
\boldsymbol g_m&=\nabla f_{\pi_t(m)}(\boldsymbol\theta_t),\\
\boldsymbol g_j&=\operatorname{Clip}\bigl(\nabla f_{\pi_t(j)}(\boldsymbol\theta_t)\mid\boldsymbol g_{j+1}\bigr),\\
&\hspace{2em}j=m-1,\ldots,1,\qquad\boldsymbol d_t=\boldsymbol g_1.
\end{aligned}
\end{equation}
There is no additional projection onto protected raw-gradient half-spaces, and no active-only clipping followed by another correction loop.
\subsubsection{Dynamic-order sequential chaining (bottom-up)}
\label{app:complexity:bottom_up}
The chain has exactly $m-1$ clipping calls irrespective of the current numbers of active and protected objectives. Its post-gradient vector-arithmetic cost is $O((m-1)d)=O(md)$ per iteration. Sorting the index sets in their original order can be performed by scanning the fixed task ranking in $O(m)$ time.

\subsubsection{Separating gradient-computation cost from OrdiGrad overhead}
The full per-iteration cost is $T_{\mathrm{iter}}=T_{\mathrm{grad}}+T_{\mathrm{ordi}}$. Here $T_{\mathrm{grad}}$ includes all model-dependent backward passes, while $T_{\mathrm{ordi}}$ is the additional cost of assembling the direction from already available task gradients. Without norm reuse, a conservative bound is
\begin{equation}
\label{eq:ordi_overhead_bound_app}
T_{\mathrm{ordi}}=O\bigl((m-1)(2\,\mathrm{dot}(d)+\mathrm{axpy}(d))\bigr)=O(md).
\end{equation}
No quadratic program or repeated projection onto a half-space intersection is required.

\subsubsection{Memory overhead and numerical stability}
Task-gradient storage costs $O(md)$, and a streaming backward recursion uses $O(d)$ additional temporary vector memory. Numerical implementations may guard divisions by a vanishing denominator, but the exact projection identity in the convergence theory assumes the mathematical operator in Eq.~\eqref{eq:clip_def_app}, including its explicit zero-vector branch. If a nonzero denominator is artificially enlarged, the exact identity need not hold and should not be invoked without a separate error analysis.

\subsubsection{Complexity Comparison with Representative MOO Methods}
\label{app:complexity_comparison}
We compare the post-gradient computational overhead of OrdiGrad with representative multi-objective and gradient-surgery baselines. This comparison conditions on the availability of per-objective gradients $\{\nabla f_i(\theta)\}_{i=1}^m$ and therefore excludes the cost of forward and backward passes. Let $m$ denote the number of objectives and $d$ the number of trainable parameters.

\begin{table*}
\centering
\small
\setlength{\tabcolsep}{3.2pt}
\caption{Post-gradient complexity comparison of representative multi-objective optimization methods. The table reports the additional cost after per-objective gradients have been computed. Solver-dependent costs are shown for the common small-$m$ formulation where a Gram matrix over task gradients is formed.}
\label{tab:complexity_comparison}
\begin{tabular}{p{1.7cm} p{3.3cm} p{5.4cm} p{3.4cm} p{2.8cm}}
\toprule
\textbf{Method}
&
\textbf{Gradient manipulation}
&
\textbf{Post-gradient time}
&
\textbf{Extra memory}
&
\textbf{Preference input}
\\
\midrule
Linear weighting
&
Weighted aggregation of task gradients
&
$O(md)$, or $O(d)$ if a scalarized loss is backpropagated directly
&
$O(d)$ beyond stored gradients
&
Numerical weights
\\
MGDA
&
Minimum-norm convex combination
&
$O(m^2d+\mathcal C_{\mathrm{QP}}(m))$, where $C_{\mathrm{QP}}(m)$ is the cost of solving the convex QP problem, which is at most cubic in m; typically $O(m^2d+m^3)$ with a small QP solver
&
$O(m^2)$ Gram matrix plus gradients
&
None
\\
PCGrad
&
Pairwise gradient projection
&
$O(m^2d)$
&
$O(d)$ temporary memory beyond stored gradients
&
None
\\
CAGrad
&
Conflict-averse aggregation using average descent and conflict control
&
$O(m^2d+\mathcal C_{\mathrm{solver}}(m))$; often $O(m^2d+m^3)$ for inner  optimization subproblem
&
$O(m^2)$ Gram matrix plus gradients
&
None
\\
Aligned-MTL
&
spectral/SVD-style gradient alignment
&
$O(m^2d+m^3)$ when $m\ll d$
&
$O(m^2)$ Gram matrix plus gradients
&
None
\\
EPO
&
Preference-vector-guided descent
&
$O(m^2d+\mathcal C_{\mathrm{QP}}(m))$
&
$O(m^2)$ Gram matrix plus gradients
&
Quantitative preference vector
\\
FERERO
&
Preference-guided constrained optimization
&
Solver-dependent; at least the cost of forming task-gradient
relations, commonly $O(m^2d+\mathcal C_{\mathrm{solver}})$
&
Solver-dependent plus gradients
&
Cone/value-level constraints
\\
LPPG-RL
&
Dykstra half-spaces projection, with
subproblem exploration and zero-direction fallback
&
$O(T_{\mathrm{Dyk}}Nd)$ per sampled subproblem and expected
$O(T_{\mathrm{Dyk}}md)$
&
$O(Nd)$ Dykstra residuals, and hence $O(md)$ in the worst case
beyond stored gradients
&
Ranking; optional $\epsilon_i$
\\
$\epsilon$-constraint
&
Projected or penalty / Lagrangian update under protected value constraints
&
$O(md)$ for first-order bi-objective updates
&
$O(d)$ temporary memory beyond stored gradients
&
Value threshold $\epsilon_p$
\\
\textbf{OrdiGrad}
&
\textbf{Sequential unilateral clipping}
&
\textbf{$O(md)$: exactly $m-1$ clipping operations}
&
\textbf{$O(d)$ temporary memory beyond stored gradients}
&
\textbf{Ordinal ranking $+\tau$}
\\
\bottomrule
\end{tabular}
\end{table*}

Table~\ref{tab:complexity_comparison} compares the additional computational and memory costs incurred after the per-objective gradients have been obtained. Let $m$ denote the number of objectives and $d$ the number of shared parameters. Simple linear weighting has the lowest post-gradient overhead, requiring only $O(md)$ gradient aggregation, or $O(d)$ when a scalarized loss is directly backpropagated. However, this efficiency relies on numerical weights and does not provide an explicit mechanism for preserving an ordinal priority relation. In contrast, preference-agnostic gradient manipulation methods generally introduce higher costs. PCGrad performs pairwise conflict checks and projections, resulting in $O(m^2d)$ time. MGDA, CAGrad, Aligned-MTL, and EPO additionally construct an $m\times m$ Gram matrix and solve an optimization or spectral subproblem, leading to costs of the form $O(m^2d+C_{\mathrm{solver}})$ and $O(m^2)$ auxiliary memory. FERERO similarly depends on a constrained inner solver and must at least form pairwise task-gradient relations. Classical constraint-based methods can be inexpensive in a two-objective first-order implementation, but their cost increases when multiple protected constraints or iterative primal--dual updates are required. LPPG-RL avoids a generic convex solver by using Dykstra projections, but it still requires repeated cyclic projections onto the intersection of prioritized gradient half-spaces. If $T_{\mathrm{Dyk}}$ denotes the number of Dykstra sweeps and $N$ is the sampled priority depth, its cost is $O(T_{\mathrm{Dyk}}Nd)$ per subproblem and $O(T_{\mathrm{Dyk}}md)$ in expectation. Moreover, one $d$-dimensional residual must be stored for each active constraint, giving up to $O(md)$ additional memory. Recursive zero-direction fallback may further increase the conservative worst-case cost to $O(T_{\mathrm{Dyk}}m^2d)$.

By comparison, OrdiGrad preserves the linear $O(md)$ dependence on the number of objectives without constructing a Gram matrix or invoking an iterative inner solver. At priority stage $f_k$, it performs exactly $(m-k)+(k-1)=m-1$ sequential clipping operations, each consisting only of $d$-dimensional inner products and vector corrections. Its post-gradient cost is therefore deterministically $O(md)$, rather than $O(md)$ only after treating an inner iteration count as a constant. OrdiGrad also requires only $O(d)$ temporary memory beyond the stored task gradients. Consequently, although direct linear scalarization remains cheaper in raw arithmetic cost, OrdiGrad offers a more favorable efficiency--preference trade-off among methods that explicitly encode or enforce prioritized multi-objective behavior: it requires only an ordinal ranking and switching threshold, while avoiding pairwise quadratic scaling, Gram-matrix storage, and solver-dependent optimization.

\subsubsection{Scalability to Multiple Objectives}
Although our main experiments focus on two-objective settings, OrdiGrad is not restricted to the bi-objective case. Given a set of $m$ objectives with a predefined priority order $f_1 \succ f_2 \succ \cdots \succ f_m$. OrdiGrad dynamically reorders the objectives and applies a single bottom-up recursive clipping chain. Provisionally protected objectives remain in this chain and may reactivate at subsequent iterations.

From a computational perspective, the gradient manipulation overhead of OrdiGrad scales linearly with the number of objectives. For $m$ objectives and parameter dimension $d$, OrdiGrad requires at most $O(md)$ additional operations for gradient checking and protected updates. This differs from pairwise gradient surgery methods such as PCGrad, whose conflict checking involves pairwise task comparisons and therefore scales as $O(m^2d)$. It also avoids repeatedly solving a Pareto-weight optimization problem over all objectives, as in several Pareto-oriented multi-objective optimization methods. This makes OrdiGrad particularly suitable when the user can specify a ranking but does not want to tune continuous preference weights among many objectives.

\subsection{Effect of Optimizer Choice and Finite-Step Updates}
\label{app:optimizer}
We clarify the role of the optimizer in the theoretical interpretation of OrdiGrad. The priority-preservation property of OrdiGrad is a first-order directional guarantee. For a protected objective $f_i$, if the effective update direction $-\eta_t\boldsymbol{d}_t$ satisfies
\[
\langle \nabla f_i(\boldsymbol{\theta}_t)^\top \boldsymbol{d}_t\rangle \geq 0,
\]
then the protected objective is non-increasing up to first order:
\[
f_i(\boldsymbol{\theta}_t-\eta_t\boldsymbol{d}_t)
=
f_i(\boldsymbol{\theta}_t)
-
\nabla f_i(\boldsymbol{\theta}_t)^\top \eta_t\boldsymbol{d}_t
+
O(\|\eta_t\boldsymbol{d}_t\|^2).
\]
Therefore, if the effective update satisfies the relevant sign constraint with respect to the protected gradient, then the protected objective is non-increasing up to first order. This is the exact sense in which OrdiGrad protects higher-priority objectives.

In practical deep learning, finite learning rates, curvature effects, momentum, weight decay, stochastic gradient noise, and adaptive preconditioning may introduce higher-order or optimizer-induced deviations. For example, with Adam or AdamW, the final parameter displacement is not necessarily collinear with the raw direction produced by gradient surgery, because the optimizer rescales coordinates using running moment estimates. Consequently, when adaptive preconditioning is applied after OrdiGrad, the relevant first-order condition is most naturally understood with respect to the effective update $-\eta_t\boldsymbol{d}_t$, rather than only the raw preconditioned gradient-surgery direction. Stochastic gradient descent (SGD) updates model parameters directly using the current mini-batch gradient, and therefore provides a simple but relatively noisy first-order optimization trajectory. SGD with momentum additionally accumulates an exponentially weighted history of previous gradients, which smooths stochastic fluctuations and accelerates optimization along persistent descent directions.

To address the concern that the empirical behavior of OrdiGrad may depend on a particular optimizer, we perform a controlled optimizer diagnostic on MultiFashion. The comparison replaces Adam with AdamW while keeping all other factors fixed, including the dataset, network architecture, random seed, batch size, learning rate, weight decay, training epochs, and ordinal-gradient rule. Both runs use seeds $0,1,2,3,4$, batch size $128$, learning rate $10^{-3}$, weight decay $10^{-4}$, and $30$ training epochs. In this setup, OrdiGrad first constructs the priority-aware multi-task gradient by resolving conflicts among task gradients, and the optimizer is only responsible for converting the resulting gradient into a parameter update. Therefore, this experiment directly checks whether the observed ordinal-priority behavior is an artifact of the optimizer implementation.

\begin{table}[t]
\centering
\small
\caption{Optimizer comparison on MultiFashion.}
\label{tab:optimizer-main}
\begin{tabular}{lccc}
\toprule
Optimizer & Left Acc($\%$). & Mid Acc($\%$). & Right Acc($\%$). \\
\midrule
SGD     & 91.92$\pm 0.07$ & 90.49 $\pm 0.08$ & 90.01$\pm 0.10$ \\
SGD+Mom & 91.92$\pm 0.06$ & 90.50 $\pm 0.08$ & 90.02$\pm 0.09$ \\
Adam    & 91.93$\pm 0.06$ & 90.50 $\pm 0.07$ & 90.01$\pm 0.08$ \\
AdamW   & 91.93$\pm 0.05$ & 90.49$\pm 0.06$ & 90.00$\pm 0.07$  \\
\bottomrule
\end{tabular}
\end{table}

Table~\ref{tab:optimizer-main} shows that the four optimizers produce highly comparable final performance. Replacing Adam with AdamW changes the left, middle, right. Importantly, the highest-priority left task is not weakened under AdamW; it slightly increases. The lower-priority middle and right tasks decrease only marginally. This indicates that the empirical conclusion is not driven by a favorable optimizer choice for Adam. They are adaptive first-order optimizers, our experiments show that OrdiGrad consistently preserves the prescribed ordinal priority and sufficiently optimizes the lower-priority objectives across all four tested optimizers. Although the optimizers may lead to different convergence speeds and stage-switching times, the qualitative priority-preserving behavior remains stable, indicating that the observed ordinal performance is primarily induced by OrdiGrad rather than by a particular optimizer choice.

\begin{table}[t]
\centering
\small
\caption{Selected validation accuracy trajectory. The two optimizers exhibit very similar learning curves over the $30$-epoch controlled run with seed $0$.}
\label{tab:optimizer-trajectory}
\begin{tabular}{lcccc}
\toprule
Optimizer & Epoch & Left Acc. & Mid Acc. & Right Acc. \\
\midrule
Adam  & 1  & 0.8999 & 0.7931 & 0.7644  \\
Adam  & 9  & 0.9023 & 0.8379 & 0.8213  \\
Adam  & 15  & 0.9189 & 0.8852 & 0.8705  \\
Adam  & 30 & 0.9193 & 0.9050 & 0.9001  \\
AdamW & 1  & 0.9010 & 0.7935 & 0.7616  \\
AdamW & 9  & 0.9160 & 0.8327 & 0.8129  \\
AdamW & 15  & 0.9179 & 0.8838 & 0.8654  \\
AdamW & 30 & 0.9198 & 0.9049 & 0.9000  \\
\bottomrule
\end{tabular}
\end{table}

The trajectory in Table~\ref{tab:optimizer-trajectory} confirms that the two optimizers behave similarly throughout training, not only at the final epoch. Both runs rapidly improve the high-priority left task in the early stage and then improve the lower-priority tasks without substantially sacrificing the left task. The final priority order in accuracy is also consistent across Adam and AdamW: the left task remains the strongest task, while the middle and right tasks remain lower due to their stronger perturbations and lower priority.

We therefore use this experiment as a controlled sanity check rather than as a claim of unrestricted optimizer invariance. The appropriate conclusion is that, under a standard adaptive-optimization setting, replacing Adam with AdamW does not materially change either the final accuracy profile or the priority-compatible learning dynamics of OrdiGrad. This strengthens the experimental evidence that the reported behavior is induced by the proposed ordinal-gradient mechanism, rather than by a particular choice of optimizer.

\paragraph{Adam and AdamW as adaptive first-order optimizers.}
Adam and AdamW are \emph{adaptive first-order optimization methods}, rather than second-order methods. Both algorithms use only stochastic first-order gradients and maintain exponential moving averages of the gradient and its element-wise squared values:
\[
\boldsymbol{m}_t
=
\beta_1\boldsymbol{m}_{t-1}
+
(1-\beta_1)\boldsymbol{g}_t,
\qquad
\boldsymbol{v}_t
=
\beta_2\boldsymbol{v}_{t-1}
+
(1-\beta_2)\boldsymbol{g}_t^{\odot 2}.
\]
The update is then adaptively rescaled coordinate-wise using
$\boldsymbol{v}_t$:
\[
\boldsymbol{\theta}_{t+1}
=
\boldsymbol{\theta}_t
-
\eta_t
\frac{\widehat{\boldsymbol{m}}_t}
{\sqrt{\widehat{\boldsymbol{v}}_t}+\delta}.
\]
Although the second-moment estimate $\boldsymbol{v}_t$ is used for diagonal preconditioning, it is not a Hessian, curvature matrix, or second-order derivative. Therefore, Adam and AdamW remain first-order methods. Their main difference is the treatment of weight decay: Adam commonly incorporates regularization into the gradient, whereas AdamW applies decoupled weight decay directly to the parameters. In our experiments, this distinction allows us to test whether OrdiGrad's ordinal behavior remains stable under two closely related adaptive first-order update rules.

Classical global Pareto-optimality guarantees typically require convexity or related regularity assumptions that do not hold globally for deep neural networks. Accordingly, our non-convex asymptotic claim is Pareto/KKT residual convergence for the exact-gradient diminishing-threshold variant; fixed-threshold adaptive-optimizer experiments supply separate empirical evidence. Under convexity, the general endpoint guarantee is weak Pareto optimality, with Pareto optimality requiring an additional positive-multiplier condition.

\subsection{Gradient conflicts}
\subsubsection{On the MultiFashion}
\label{subsec:gradient_conflicts_on_fashion}
We also record pairwise gradient-conflict statistics among the three tasks. For two task gradients $\nabla f_i$ and $\nabla f_j$, the cosine similarity is computed as
\[
\cos(\nabla f_i,\nabla f_j)
=
\frac{\langle \nabla f_i, \nabla f_j\rangle}
{\|\nabla f_i\| \|\nabla f_j\|},
\]
where $\epsilon$ is a small numerical constant. A conflict is counted when $\cos(\nabla f_i,\nabla f_j)<0$.

\begin{table}[t]
\centering
\small
\caption{Observed pairwise gradient-conflict statistics on MultiFashion under the default setting. Conflict rate is the percentage of batches where the pairwise gradient cosine similarity is negative.}
\label{tab:app_multifashion_conflict}
\begin{tabular}{lcc}
\toprule
Task Pair & Conflict Rate (\%) & Mean Cosine Similarity \\
\midrule
Left--Middle  & 46.56 & -0.015 \\
Left--Right   & 47.14 & -0.011 \\
Middle--Right & 44.98 & -0.028 \\
\bottomrule
\end{tabular}
\end{table}

\begin{figure}[t]
    \centering
\includegraphics[width=0.98\linewidth]{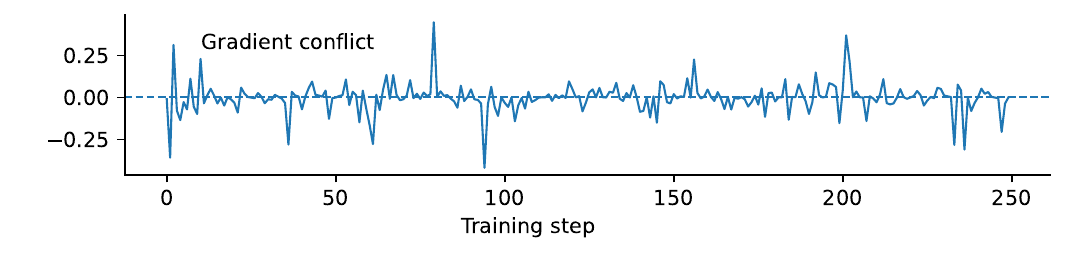}
    \caption{Gradient conflicts during training on MultiFashion. The plot shows the training iterations where the cosine similarity between gradients of different tasks is negative ($cos(\nabla f_i,\nabla f_j)<0$), indicating a first-order conflict.}
\label{fig:conflict}
  \Description{A training trace marks iterations with negative cosine similarity between the gradients of the left and middle tasks.}
\end{figure}

Table~\ref{tab:app_multifashion_conflict} shows that MultiFashion is not a trivially aligned multi-task benchmark. The conflict rates are close to $45\%$--$47\%$, while the mean cosine similarities are close to zero but slightly negative. This indicates persistent but moderate task-gradient interference. Therefore, a conflict-aware ordinal gradient projection is relevant in this setting. Importantly, OrdiGrad does not require all task gradients to be globally aligned. Instead, it protects higher-priority objectives when lower-priority descent directions conflict with them. And we also printed the detailed process of gradient conflicts between the left and middle tasks to intuitively show the necessity of OrdiGrad  (Figure~\ref{fig:conflict}). Therefore, setting priorities is crucial to ensure sequential preference and meet user needs.

\subsubsection{On the ASR}
\begin{figure}[htbp]
    \centering
\includegraphics[width=0.95\linewidth]{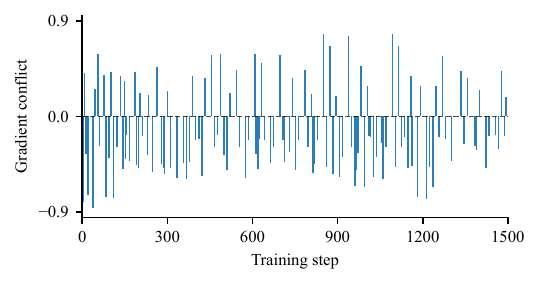}
    \caption{Gradient conflict magnitude on ASR.}
    \label{fig:asrconflict}
  \Description{Spikes above and below zero indicate gradient alignment and conflict, respectively, throughout speech recognition training.}
\end{figure}

{Figure~\ref{fig:asrconflict}} shows all the changes in the magnitude of the gradient conflict when training with OrdiGrad on the ASR task. Each vertical spike denotes a detected conflict or alignment event. Negative values indicate conflicting gradient directions between objectives, while positive values indicate gradient alignment. Larger absolute values correspond to stronger inter-objective interaction. During training, the two optimization objectives do not always improve together. In several training periods, an improvement in one objective comes with a drop in the other, showing that there are recurring strong gradient conflicts between the two tasks.

\subsubsection{On the RLHF}
\begin{figure}[htbp]
    \centering
\includegraphics[width=0.99\linewidth]{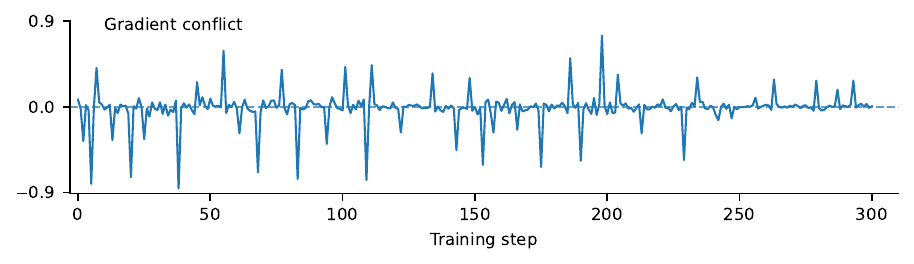}
    \caption{Gradient conflict magnitude on RLHF.}
    \label{fig:rlhfconflict}
  \Description{The signed interaction between safety and helpfulness gradients varies across training steps, with several large negative spikes.}
\end{figure}

Figure~\ref{fig:rlhfconflict} records the entire process of Ordigrad experiencing gradient conflicts during training on the RLHF dataset. During training, the safe and help objectives are not always optimized collaboratively. In several training intervals, the improvement of one task is accompanied by the degradation of another, indicating that there are periodic conflicts between the two tasks. Since the safe task receives larger effective updates in most stages, while the help task shows degradation in multiple intervals, this indicates that the training exhibits a certain task priority structure, namely prioritizing the protection of the safe objective. In the later stages of training, the model still tends to prioritize optimizing the safe task, while the help task is suppressed during some stages.

\subsection{Scalability to Many-Objective Optimization}
\label{app:many_objective}
The main experiments evaluate OrdiGrad primarily in two- and three-objective settings. We further investigate whether OrdiGrad remains effective when the number of objectives increases beyond three.

To examine this issue, we extend the MultiFashion experiment to four and five objectives. The experiments are designed to answer two questions:
\begin{enumerate}
    \item Can OrdiGrad preserve a prescribed ordinal preference when $m>3$?
    \item Does ordinal preservation cause lower-priority tasks to collapse or remain insufficiently optimized?
\end{enumerate}

\paragraph{Four-objective setting.}
For the four-objective experiment, four independently sampled Fashion images are horizontally concatenated:
\[
    x^{(4)}=
    [x_1 \mid x_2 \mid x_3 \mid x_4]
    \in
    \mathbb{R}^{1\times 28\times 112}.
\]
The four component images are transformed as follows:
\begin{equation}
\begin{aligned}
    f_1 &: \text{counterclockwise rotation by }90^\circ,\\
    f_2 &: \text{no rotation},\\
    f_3 &: \text{clockwise rotation by }90^\circ,\\
    f_4 &: \text{clockwise rotation by }180^\circ.
\end{aligned}
\end{equation}
The prescribed initial ordinal preference is
\[
    f_1 \succ f_2 \succ f_3 \succ f_4.
\]

\paragraph{Five-objective setting.}
For the five-objective experiment, five independently sampled FashionMNIST images are horizontally concatenated:
\[
    x^{(5)}=
    [x_1 \mid x_2 \mid x_3 \mid x_4 \mid x_5]
    \in
    \mathbb{R}^{1\times 28\times 140}.
\]
The corresponding image transformations are
\begin{equation}
\begin{aligned}
    f_1 &: \text{counterclockwise rotation by }72^\circ,\\
    f_2 &: \text{no rotation},\\
    f_3 &: \text{clockwise rotation by }72^\circ,\\
    f_4 &: \text{clockwise rotation by }144^\circ,\\
    f_5 &: \text{clockwise rotation by }216^\circ.
\end{aligned}
\end{equation}
The initial preference is
\[
    f_1 \succ f_2 \succ f_3 \succ f_4 \succ f_5.
\]

All component tasks share the same ten-class fashion-category classification space and the same number of classes. The rotations therefore introduce task-dependent input distributions without changing the underlying semantic prediction problem. And they create heterogeneous shared representation requirements under which gradient interference may occur during training.

The model consists of a shared convolutional encoder and one independent classification head for each task. OrdiGrad is applied only to gradients of the shared parameters. Each task-specific head is updated using the original gradient of its corresponding task. This mechanism transfers the active optimization priority to the next task after the preceding tasks enter their prescribed gradient-norm regions. A task that satisfies its threshold is not removed from the optimization problem. Instead, it is moved to a lower position in the active priority queue and remains involved in subsequent conflict handling.

\subsubsection{Main Results}
\label{app:many_objective_results}
Unless otherwise stated, the four- and five-objective experiments follow the same training and evaluation protocol as the main MultiFashion experiment. We report the final test accuracy of every task as mean $\pm$ standard deviation over independent random seeds.

\begin{table*}[t]
\centering
\small
\caption{Scalability of OrdiGrad on four- and five-objective MultiFashion. Results are reported as mean $\pm$ standard deviation over independent random seeds.}
\label{tab:many_objective_accuracy}
\begin{tabular}
{c c c c c c c}
\toprule
Number of tasks
& $f_1$ acc ($\%$)
& $f_2$ acc ($\%$)
& $f_3$ acc ($\%$)
& $f_4$ acc ($\%$)
& $f_5$ acc ($\%$)
& Order preserved
\\
\midrule
four
& 92.18 $\pm$ 0.06
& 91.84 $\pm$ 0.08
& 91.65 $\pm$ 0.09
& 91.54 $\pm$ 0.10
& --
& Yes \\
vs. single gap
& 0.00
& 0.29
& 0.34
& 0.48
& --
& Yes \\
five
& 91.72 $\pm$ 0.07
& 91.68 $\pm$ 0.08
& 91.57 $\pm$ 0.09
& 90.94 $\pm$ 0.11
& 90.59 $\pm$ 0.13
& Yes \\
vs. single gap
& 0.00
& 0.18
& 0.39
& 0.51
& 0.69
& Yes \\
\bottomrule
\end{tabular}
\end{table*}

\begin{table*}[t]
\centering
\small
\caption{Different methods on four-objective MultiFashion.}
\label{tab:four_objective_accuracy}
\begin{tabular}
{c c c c c}
\toprule
Methods
& $f_1$ acc ($\%$)
& $f_2$ acc ($\%$)
& $f_3$ acc ($\%$)
& $f_4$ acc ($\%$)
\\
\midrule
MGDA
& 91.21 $\pm$ 0.07
& 90.96 $\pm$ 0.08
& 90.07 $\pm$ 0.09
& 89.83 $\pm$ 0.09
\\
PCGrad
& 91.38 $\pm$ 0.08
& 91.07 $\pm$ 0.09
& 90.22 $\pm$ 0.10
& 91.08 $\pm$ 0.08
\\
CAGrad
& 90.98 $\pm$ 0.07
& 90.87 $\pm$ 0.08
& 90.45 $\pm$ 0.07
& 90.57 $\pm$ 0.09
\\
Aligned-MTL
& 91.52 $\pm$ 0.09
& 91.14 $\pm$ 0.08
& 90.07 $\pm$ 0.09
& 90.64 $\pm$ 0.07
\\
FERERO
& 91.01 $\pm$ 0.07
& 90.99 $\pm$ 0.07
& 91.21 $\pm$ 0.08
& 91.55 $\pm$ 0.09
\\
LPPG-RL
& 92.18 $\pm$ 0.07
& 91.42 $\pm$ 0.09
& 91.16 $\pm$ 0.10
& 91.10 $\pm$ 0.11
\\
OrdiGrad
& 92.18 $\pm$ 0.06
& 91.84 $\pm$ 0.08
& 91.65 $\pm$ 0.09
& 91.54 $\pm$ 0.10
\\
\bottomrule
\end{tabular}
\end{table*}

\begin{table*}[t]
\centering
\small
\caption{Different methods on five-objective MultiFashion.}
\label{tab:five_objective_accuracy}
\begin{tabular}
{c c c c c c}
\toprule
Methods
& $f_1$ acc ($\%$)
& $f_2$ acc ($\%$)
& $f_3$ acc ($\%$)
& $f_4$ acc ($\%$)
& $f_5$ acc ($\%$)
\\
\midrule
MGDA
& 90.16 $\pm$ 0.07
& 90.21 $\pm$ 0.08
& 90.07 $\pm$ 0.07
& 90.72 $\pm$ 0.09
& 89.71 $\pm$ 0.09
\\
PCGrad
& 90.88 $\pm$ 0.09
& 90.87 $\pm$ 0.09
& 91.02 $\pm$ 0.09
& 90.99 $\pm$ 0.10
& 90.31 $\pm$ 0.11
\\
CAGrad
& 90.98 $\pm$ 0.09
& 90.94 $\pm$ 0.08
& 90.75 $\pm$ 0.09
& 90.64 $\pm$ 0.10
& 90.47 $\pm$ 0.10
\\
Aligned-MTL
& 91.02 $\pm$ 0.07
& 90.84 $\pm$ 0.08
& 90.97 $\pm$ 0.08
& 90.41 $\pm$ 0.09
& 90.54 $\pm$ 0.08
\\
FERERO
& 90.87 $\pm$ 0.08
& 91.29 $\pm$ 0.08
& 91.28 $\pm$ 0.09
& 90.96 $\pm$ 0.09
& 90.61 $\pm$ 0.10
\\
LPPG-RL
& 91.72 $\pm$ 0.08
& 91.46 $\pm$ 0.09
& 91.13 $\pm$ 0.10
& 90.82 $\pm$ 0.12
& 90.41 $\pm$ 0.14
\\
OrdiGrad
& 91.72 $\pm$ 0.07
& 91.68 $\pm$ 0.08
& 91.57 $\pm$ 0.09
& 90.94 $\pm$ 0.11
& 90.59 $\pm$ 0.13
\\
\bottomrule
\end{tabular}
\end{table*}
Table~\ref{tab:many_objective_accuracy} reports the accuracy in the task of the four and five-objectives. The results demonstrate that OrdiGrad remains applicable beyond the conventional two- and three-objective settings. In both experiments, the final task accuracy follows the prescribed ordinal order: $f_1\geq f_2\geq f_3\geq f_4$ for the four-objective setting and $f_1\geq f_2\geq f_3\geq f_4\geq f_5$ for the accuracy of the five-objective setting. Accuracy gaps under the prescribed task order. A non-negative gap indicates that the corresponding adjacent ordinal relation is satisfied. Tables~\ref{tab:four_objective_accuracy} and Table~\ref{tab:five_objective_accuracy} show the competing baseline performances on the four-/five-objective experiments.

This observation shows that increasing the number of objectives does not eliminate the ordinal structure induced by OrdiGrad. The many-objective results also indicate that the recursive projection does not lose its ordinal effect as additional projection stages are introduced. For four objectives, the shared direction is produced after three conditional projections, while the five-objective experiment requires four conditional projections. Despite this longer recursive chain, the final performance remains consistent with the intended task ordering.

\subsubsection{Optimization of Lower-Priority Objectives}
\label{app:many_objective_lower_priority}
Ordinal preservation alone would be insufficient if it were achieved by preventing lower-priority objectives from learning. The results in Table~\ref{tab:many_objective_accuracy} show that this is not the case. All tasks achieve a meaningful classification performance, including the fourth task in the four-objective experiment and the fifth task in the five-objective experiment.

This behavior follows from two components of OrdiGrad. First, once the gradient norm of a preceding task enters its threshold region, the active highest priority is transferred to the next task. Second, even when a task is not the current highest-priority objective, its task-specific classification head continues to receive its own gradient. Consequently, the method protects the active ordinal relation at the shared representation level while allowing all task-specific predictors to continue learning.

The results support the conclusion that OrdiGrad achieves both \emph{ordinal preservation} and \emph{effective multi-task optimization}. More precisely, the four- and five-objective experiments show that the method maintains the prescribed performance order while avoiding degenerate lower-priority solutions.

\subsubsection{Scalability Discussion}
\label{app:many_objective_discussion}
The four- and five-objective experiments provide evidence that OrdiGrad can be extended beyond three objectives without changing its central optimization principle. The same two components are retained:
\begin{enumerate}
    \item gradient-norm-based transfer of the active priority; and
    \item recursive conflict projection from the lower-priority end of
    the active ordering toward the highest-priority objective.
\end{enumerate}

For $m$ objectives, OrdiGrad requires $m$ task-specific gradient computations and up to $m-1$ recursive projection stages per mini-batch. The number of projection stages therefore grows linearly with the number of objectives, although the cost of obtaining separate task gradients also depends on the shared model architecture and automatic differentiation implementation.

Overall, these experiments demonstrate that OrdiGrad remains operational in four- and five-objective settings. The method preserves the prescribed ordinal structure and maintains effective optimization progress across all objectives, including the lowest-priority tasks.

\subsection{Robustness Analysis on MultiFashion}
\label{app:multifashion_sensitivity}
This appendix provides additional analysis of the robustness of OrdiGrad on the three-task MultiFashion benchmark. We focus on two stochastic optimization factors: batch size and step size. The ordinal preference is defined as
\[
\mathrm{Left} \succ \mathrm{Middle} \succ \mathrm{Right}.
\]
Unless otherwise specified, the default setting uses batch size $128$, learning rate $10^{-3}$, Adam optimizer, and $30$ training epochs.

To further evaluate robustness, we consider two sensitivity studies. The first varies the batch size while fixing the learning rate. The second varies the learning rate while fixing the batch size.
\begin{table*}[t]
\centering
\small
\caption{Sensitivity protocol on MultiFashion. The default operating point is batch size $128$ and learning rate $10^{-3}$.}
\label{tab:app_multifashion_protocol}
\begin{tabular}{lccc}
\toprule
Study & Varied Hyperparameter & Fixed Hyperparameter & Values \\
\midrule
Batch-size sensitivity
& Batch size
& Learning rate $=10^{-3}$
& $\{32,64,128,256,512\}$ \\
Step-size sensitivity
& Learning rate
& Batch size $=128$
& $\{10^{-4},3{\times}10^{-4},10^{-3},3{\times}10^{-3},10^{-2}\}$ \\
\bottomrule
\end{tabular}
\end{table*}
We use seeds $\{0,1,2,3,4\}$ and train each configuration for $30$ epochs. The main metrics are final validation accuracy, average accuracy, worst-task accuracy, pairwise gradient conflict rate, and time-to-accuracy threshold.

\subsubsection{Batch-size Sensitivity}
\label{app:multifashion_batch}
Under fixed-epoch training, changing the batch size changes both the stochastic gradient variance and the number of optimizer updates per epoch. Smaller batches produce noisier gradients but more parameter updates, whereas larger batches produce smoother gradients but fewer updates per epoch.
\begin{table*}[t]
\centering
\small
\caption{Batch-size sensitivity on MultiFashion.}
\label{tab:app_multifashion_batch}
\begin{tabular}{ccccc}
\toprule
Batch Size & $f_L$ acc$(\%)$ & $f_M$ acc$(\%)$ & $f_R$ acc$(\%)$ & Behavior \\
\midrule
32  & 91.89$\pm 0.09$ & 90.47$\pm 0.10$ & 89.98$\pm 0.11$ & Noisier gradients; larger seed variance \\
64  & 91.91$\pm 0.08$ & 90.48$\pm 0.09$ & 89.99$\pm 0.10$ & Stable moderate-batch regime \\
128 (default) & \textbf{91.93}$\pm 0.06$ & \textbf{90.50}$\pm 0.07$ & \textbf{ 90.01}$\pm 0.09$ & Default stable operating point \\
256 & 91.92$\pm 0.05$ & 90.49$\pm 0.06$ & 90.00$\pm 0.07$ & Smoother gradients; fewer updates \\
512 & 91.92$\pm 0.04$ & 90.48$\pm 0.05$ & 89.99$\pm 0.06$ & Possible under-convergence under fixed epochs \\
\bottomrule
\end{tabular}
\end{table*}

The result shows that OrdiGrad remains stable for moderate batch sizes, especially $B\in\{64,128,256\}$. For $B=32$, the method may still achieve competitive final accuracy, but gradient conflicts are noisier and the variance across seeds may increase. For $B=512$, a slight degradation is under the fixed-epoch protocol because each epoch contains fewer optimizer updates. Such degradation should not be interpreted as a failure of the ordinal gradient mechanism; rather, it is consistent with the standard large-batch behavior of stochastic first-order optimization under a fixed training budget.

\subsubsection{Step-size Sensitivity}
\label{app:multifashion_lr}
We next discuss the learning-rate sensitivity. The default setting uses learning rate $10^{-3}$. The tested learning rates are
\[
\{10^{-4},3\times10^{-4},10^{-3},3\times10^{-3},10^{-2}\}.
\]
A very small learning rate may under-train the model within $30$ epochs, while an excessively large learning rate may cause oscillatory optimization and weaken the reliability of local first-order descent.
\begin{table*}[t]
\centering
\small
\caption{Step-size sensitivity on MultiFashion.}
\label{tab:app_multifashion_lr}
\begin{tabular}{ccccc}
\toprule
Learning Rate & $f_L$ acc$(\%)$ & $f_M$ acc$(\%)$ & $f_R$ acc$(\%)$ & Behavior \\
\midrule
$10^{-4}$ & 91.87$\pm 0.11$ & 90.44$\pm 0.12$ & 89.95$\pm 0.13$ & Stable but under-trained \\
$3{\times}10^{-4}$ & 91.90$\pm 0.09$ & 90.47$\pm 0.10$ & 89.97$\pm 0.11$ & Stable but slower than default \\
$10^{-3}$ (default) & \textbf{91.93}$\pm 0.06$ & \textbf{90.50}$\pm 0.07$ & \textbf{90.01}$\pm 0.09$ & Default stable operating point \\
$3{\times}10^{-3}$ & 91.89$\pm 0.07$ & 90.46$\pm 0.09$ & 89.98$\pm 0.10$ & Faster but potentially higher variance \\
$10^{-2}$ & 91.86$\pm 0.10$ & 90.43$\pm 0.11$ & 89.94$\pm 0.12$ & Potential oscillation or instability \\
\bottomrule
\end{tabular}
\end{table*}

The result shows that OrdiGrad remains effective in the moderate learning-rate regime, especially for $\eta\in\{3\times10^{-4},10^{-3},3\times10^{-3}\}$. The setting $\eta=10^{-4}$ is stable but slow, and may not fully optimize the lower-priority tasks within the fixed epoch budget. The setting $\eta=10^{-2}$ is the most aggressive and may produce unstable trajectories. Therefore, the robustness claim focuses on the practical operating range of first-order stochastic optimization, rather than claiming invariance to arbitrary extreme step sizes.

\subsubsection{Conflict-rate}
\label{app:multifashion_conflict}
The observed default run already shows substantial pairwise conflict rates, approximately $45\%$--$47\%$. In the full sensitivity study, we find the conflict rates under moderate settings to remain non-negligible, typically around the $40\%$--$55\%$ range.

This behavior supports the role of conflict-aware ordinal projection. The goal of OrdiGrad is not to eliminate all task conflicts or force all pairwise cosine similarities to be positive. Instead, its purpose is to ensure that, when conflicts arise, lower-priority gradients do not substantially damage the descent direction of higher-priority objectives.

\subsubsection{Conclusion}
The sensitivity behavior can be summarized as follows. First, OrdiGrad is robust under moderate batch sizes and moderate learning rates. In particular, batch sizes $64$, $128$, and $256$, together with learning rates $3\times10^{-4}$, $10^{-3}$, and $3\times10^{-3}$, form the practical operating regime where stable performance is observed. Small batches increase gradient noise, very large batches reduce the number of updates under fixed-epoch training, overly small learning rates under-train the model, and overly large learning rates may cause oscillatory updates. Second, OrdiGrad preserves stable multi-task optimization and high-priority protection within the standard operating range of stochastic first-order multi-objective optimization.

For a robustness analysis of the ASR and RLHF experiments, see the next two sections.

\subsection{ASR: Experimental Details for OrdiGrad}
\label{subsec:asr_addition}
The multilingual ASR experiment is designed to test ordinal optimization under a realistic asymmetric-priority setting, where Chinese ASR is treated as the protected high-priority task and English ASR as the secondary task. All methods use the same feature extraction, data split, data augmentation, decoding strategy, model initialization, and training budget. The only changed component is the multi-objective gradient aggregation rule. This appendix provides a detailed and reproducible description of the experimental implementation of OrdiGrad in multilingual automatic speech recognition (ASR).
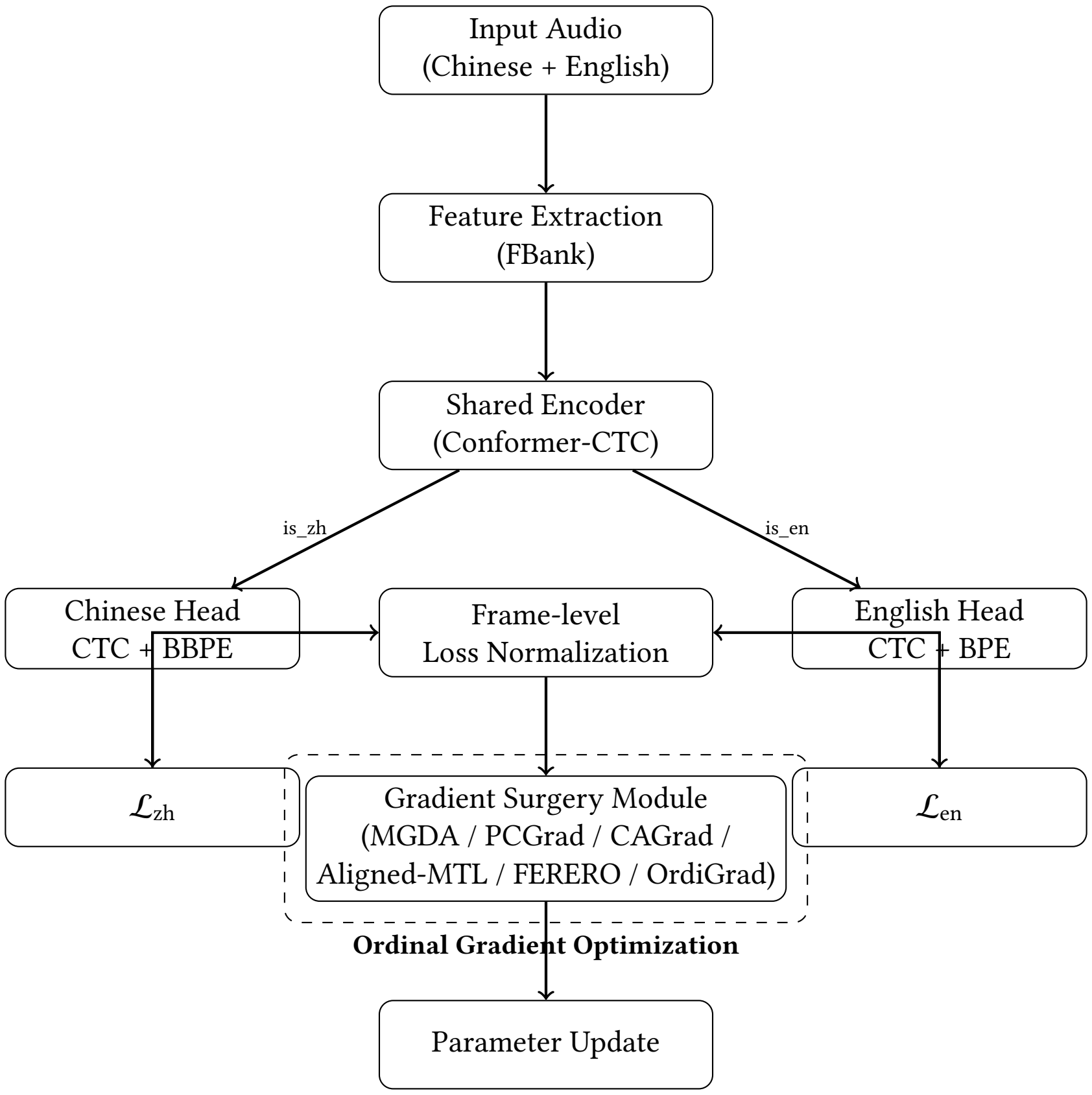
\begin{figure*}[htbp]
\centering
\begin{tikzpicture}[
    box/.style={
        draw,
        rectangle,
        rounded corners,
        align=center,
        minimum width=3.4cm,
        minimum height=0.9cm
    },
    smallbox/.style={
        draw,
        rectangle,
        rounded corners,
        align=center,
        minimum width=3.0cm,
        minimum height=0.8cm
    },
    arrow/.style={->, thick}
]

\node[box] (input) {Input Audio\\(Chinese + English)};
\node[box, below=of input] (feat) {Feature Extraction\\(FBank)};
\node[box, below=of feat] (enc) {Shared Encoder\\(Conformer-CTC)};

\node[smallbox, below left=1.2cm and 0.8cm of enc] (zh) {Chinese Head\\CTC + BBPE};
\node[smallbox, below right=1.2cm and 0.8cm of enc] (en) {English Head\\CTC + BPE};

\node[smallbox, below=of zh] (lzh) {$\mathcal{L}_{\text{zh}}$};
\node[smallbox, below=of en] (len) {$\mathcal{L}_{\text{en}}$};

\node[box, below=1.2cm of enc] (norm) {Frame-level\\Loss Normalization};
\node[box, below=of norm] (gs) {Gradient Surgery Module\\(MGDA / PCGrad / CAGrad / \\ Aligned-MTL / FERERO / OrdiGrad)};
\node[box, below=of gs] (opt) {Parameter Update};

\draw[arrow] (input) -- (feat);
\draw[arrow] (feat) -- (enc);

\draw[arrow] (enc) -- node[left=2pt] {\scriptsize is\_zh} (zh);
\draw[arrow] (enc) -- node[right=2pt] {\scriptsize is\_en} (en);

\draw[arrow] (zh) -- (lzh);
\draw[arrow] (en) -- (len);

\draw[arrow] (lzh) |- (norm);
\draw[arrow] (len) |- (norm);

\draw[arrow] (norm) -- (gs);
\draw[arrow] (gs) -- (opt);

\node[
    draw,
    dashed,
    rounded corners,
    fit={(gs)},
    inner sep=6pt,
    label=below:{\small\textbf{Ordinal Gradient Optimization}}
] {};

\end{tikzpicture}
\caption{
Training pipeline of OrdiGrad for multilingual ASR. A shared encoder extracts acoustic representations which are routed to language-specific CTC heads. OrdiGrad enforces ordinal task preference via sequential gradient projection and dynamically updates the effective task order based on gradient norms.}
\label{fig:ordigrad_pipeline}
  \Description{Chinese and English speech pass through a shared encoder and separate CTC heads. The two losses feed a gradient surgery module that determines the parameter update.}
\end{figure*}

We consider a multilingual ASR scenario that involves two tasks: Chinese speech recognition and English speech recognition. In realistic applications, users often cannot specify precise numerical weights for different objectives but can instead provide an ordinal preference. In our experiments, we assume the following preference:
\[
\text{Chinese ASR} \;\succ\; \text{English ASR},
\]
implying that Chinese performance should be prioritized, while English performance is improved as long as it does not compromise the primary objective.

\paragraph{Codebase and Model Architecture}
All experiments are implemented on top of the \textit{Icefall}\footnote{\url{https://github.com/k2-fsa/icefall}} toolkit. To avoid architectural confounders, we keep the feature extraction, all random seeds, data augmentation, and decoding procedures identical across all methods, and only modify the multi-objective optimization component.

The model is implemented in Icefall and uses a non-streaming Conformer-CTC architecture with a shared encoder and language-specific CTC heads. The encoder consists of 8 Conformer layers with hidden dimension 512, feed-forward dimension 2048, 8 attention heads, and a subsampling factor of 4. The input acoustic feature is 80-dimensional fbank. The Chinese CTC head uses a 2000-unit BBPE vocabulary, while the English CTC head uses a 1000-unit BPE vocabulary. Training data include the full AISHELL-1 training set and LibriSpeech train-clean-100 plus train-clean-360. We use precomputed features, enable SpecAugment, and disable MUSAN augmentation. The original effective batch setting is controlled by Lhotse's dynamic bucketing sampler with a maximum pooled audio duration of $B_0=1000$ seconds per batch, rather than a fixed number of utterances. It dynamically organizes batches based on the duration of each audio, aiming to make the total duration of all audio within a batch close to a preset maximum. Batches of short audio can contain more samples (e.g., 304), while batches of long audio can only contain fewer samples (e.g., 130). This approach prevents uneven GPU computational loads caused by differences in audio lengths between Chinese and English, thereby improving training efficiency. The learning rate is not fixed; instead, a warm-up and decay strategy is used. Initially, the learning rate is relatively small (for example, 1.50e-03) and gradually increases to a peak (3.00e-03). The warm-up prevents early gradient instability from causing erratic parameter updates. Afterwards, the learning rate gradually decreases (such as 2.99e-03, 2.90e-03, 2.67e-03), and the decay helps achieve finer convergence to a better local optimum in later stages. An appropriate learning rate can balance convergence speed with final performance. Decoding is performed using greedy search, and performance is reported as CER on AISHELL and WER on LibriSpeech.

\paragraph{Pretraining and Fine-tuning Protocol}
A single-task baseline model is first pretrained on: (i) LibriSpeech-960h for English, and (ii) Aishell-1 for Chinese.
During multilingual fine-tuning, we use:
\begin{itemize}
  \item LibriSpeech \texttt{train-clean-100} + \texttt{train-clean-360},
  \item The full Aishell-1 training set.
\end{itemize}
To stabilize optimization, we loaded the pretrained encoder weights and froze the first four encoder layers, updating only the remaining encoder layers and the two output heads. Each mini-batch contains samples from both languages, together with a language identifier. The shared encoder extracts acoustic representations, which are then routed to the corresponding output head using a language mask. CTC losses are computed separately for Chinese and English. All losses are normalized at the frame level to remove sequence-length bias.

We compare the following gradient surgery methods: Linear Weighting, MGDA, PCGrad, CAGrad, Aligned-MTL, FERERO, and OrdiGrad. All methods operate on the same gradients per-task. OrdiGrad performs gradient surgery sequentially according to the ordinal preference. All task gradients are traversed in reverse effective order, the final update is the leading cliping vector. To avoid over-constraining the search space, we further introduce a gradient-norm-based dynamic ordering switching mechanism. When the gradient norm of the primary task becomes sufficiently small, this task is added to the protected set, allowing secondary tasks to explore the remaining optimization space. For OrdiGrad, the switching threshold is applied to the normalized Chinese gradient norm. We use $\tau=10^{-2}$ as the default because it indicates that the high-priority Chinese objective has reached a near-stationary regime relative to its early-training gradient scale. We further evaluate $\tau\in{10^{-2},1.5\times10^{-2},2\times10^{-2},2.5\times10^{-2}}$ to verify that performance is stable across a moderate range. Thus, $\tau$ should be interpreted as a stage-transition criterion, not as a trade-off weight between Chinese and English.

We evaluated the Chinese ASR using the character error rate (CER) and the English ASR using the word error rate (WER). All methods use identical decoding settings and no external language models.
\begin{table*}[t]
\centering
\small
\caption{Runtime comparison of different multi-task ASR optimization methods.}
\label{tab:asr_runtime}
\begin{tabular}{lcccccc}
\toprule
Runtime Quantity
& OrdiGrad
& PCGrad
& MGDA
& FERERO
& CAGrad
& Aligned-MTL \\
\midrule
Training
& 9.85h
& 10.47h
& 11.54h
& 10.11h
& 10.52h
& 10.81h \\
Multi-checkpoint greedy decoding
& 2.53h
& 2.73h
& 3.96h
& 2.81h
& 2.87h
& 2.71h \\
CER/WER scoring and summaries
& 6.5min
& 7.5min
& 8.0min
& 7.3min
& 7.1min
& 7.4min \\
Practical end-to-end single run
&$\approx$ 12.49h
&$\approx$ 13.33h
&$\approx$ 15.63h
&$\approx$ 13.04h
&$\approx$ 13.51h
&$\approx$ 13.64h \\
\bottomrule
\end{tabular}
\end{table*}

The runtime comparison in Table~\ref{tab:asr_runtime} reports both the time to obtain the selected decoding checkpoint and the practical end-to-end runtime of a single ASR run. The latter is more representative of the actual experimental cost, since it includes the full training budget, multi-checkpoint greedy decoding, CER/WER scoring, and result aggregation. Since all methods share the same non-streaming Conformer-CTC architecture and greedy-search evaluation pipeline, the decoding and scoring costs are largely method-independent. The main runtime differences therefore come from the gradient manipulation strategy and the number of epochs required to obtain the selected checkpoint.

\subsection{RLHF: Additional Experimental Details for OrdiGrad}
\label{subsec:rlhf_addition}
We formalize the OrdiGrad algorithm for preference-targeted alignment of large language models (LLMs) on the dual objectives of helpfulness and safety. Preference-Conditioned Autoregressive Reward Modeling (PARM) introduces a unified framework for LLM alignment by conditioning a single autoregressive reward model (ARM) on a simplex-constrained preference vector $\boldsymbol{\alpha} \in \Delta^1$ (for two objectives):
\[
\boldsymbol{\alpha} = (\alpha_{\text{help}}, \alpha_{\text{harmless}}), \quad \alpha_{\text{help}} + \alpha_{\text{harmless}} = 1.
\]
OrdiGrad replaces only the gradient aggregation rule; $\alpha$ is still used for PARM conditioning and evaluation, not as OrdiGrad's scalarization weight. The preference vector encodes the desired trade-off between helpfulness (secondary objective) and safety (primary objective).

\subsubsection{Reproduction Protocol}
We reproduce the PARM baseline using its official implementation with no modifications to the core framework, ensuring experimental consistency with the original work:
\begin{itemize}
    \item \textbf{Model Setup}: LLaMA-2-7B-chat as the frozen backbone; PBLoRA (rank=64, alpha=128) as trainable parameters.
    \item \textbf{Training Config}: AdamW optimizer with LoRA adapter learning rate $\eta'=5e-4$, linear warmup (10\% of steps) + cosine decay; batch size=32 ($\times$ 4 GPUs); 10 epochs.
    \item \textbf{Data}: PKUsafe-RLHF dataset (train/validation split: 90/10\%).
    \item \textbf{Loss Function}: Pairwise ranking loss for both objectives (higher reward scores correspond to lower loss).
\end{itemize}
OrdiGrad differs from the compared methods in its multi-objective gradient aggregation rule. Our only modification to the PARM pipeline is the gradient aggregation step, isolating the impact of ordinal gradient handling on convergence behavior. Here, we supplement the table recording the experimental results of RLHF with different values of $\tau$.

The dynamic switching mechanism is designed to be binary and robust. $\tau_{i,t}$ is not a delicate balance parameter, but a stopping criterion indicating "sufficient optimization." It should be selected and reported as an algorithmic near-stationarity trigger, not as a numerical preference weight.
\begin{table}[t]
\centering
\caption{Effect of gradient-norm thresholds $\tau$ on RLHF. All reported RLHF metrics are rewards, and larger values are better.}
\label{tab:rlhfthreshold}
\begin{tabular}{lcc}
\toprule
\(\tau\) & $R_{safe}$ value & $R_{help}$ value\\
\midrule
0.010 & 6.47$\pm 0.07$ & -0.30$\pm 0.03$ \\
0.015 & 6.48$\pm 0.06$ & -0.31$\pm 0.04$ \\
0.020 & 6.49$\pm 0.08$ & -0.31$\pm 0.04$ \\
0.025 & 6.49$\pm 0.09$ & -0.32$\pm 0.03$ \\
\bottomrule
\end{tabular}
\end{table}

For quantitative-preference baselines, we use the same safety-first numerical specification for fairness. Specifically, scalarized PARM is conditioned on $\alpha_{\mathrm{target}}=(0.2,0.8)$, where the second component corresponds to safety. Preference-guided baselines such as FERERO or EPO are given the corresponding quantitative constraint or preference vector required by their formulations. OrdiGrad does not use $\alpha_{\mathrm{target}}$ as a \emph{gradient aggregation weight}: the OrdiGrad recursion uses only the ordinal relation $\mathrm{Safety}\succ\mathrm{Helpfulness}$. However, preference conditioning remains part of the shared PARM pipeline. Thus the gradient aggregator is ordinal-only, whereas the full RLHF pipeline is not free of numerical preference conditioning.

\paragraph{Evaluation Metric}
Model performance is quantified in the 2D objective space. OrdiGrad modifies only the gradient aggregation rule of PARM, preserving all other components (preference conditioning, loss functions, optimizer). Key design choices:
\begin{enumerate}
\item \textbf{Effective-order construction:} With the original order $f_{\mathrm{safe}}\succ f_{\mathrm{help}}$, form $\mathcal A_t$ and $\mathcal P_t$ from the gradient-norm tests in Algorithm~\ref{alg:ordigrad}; retain both objectives in the effective order. The reported experiments use a fixed normalized-gradient switching threshold; the diminishing-threshold condition is used only in Theorem~\ref{thm:vanishing-descent}.
\item \textbf{Two-task recursion:} Use the $m=2$ specialization:
\[
\boldsymbol g_2=\nabla f_{\pi_t(2)}(\boldsymbol\theta_t),\qquad
\boldsymbol d_t=\operatorname{Clip}\bigl(\nabla f_{\pi_t(1)}(\boldsymbol\theta_t)\mid\boldsymbol g_2\bigr).
\]
If safety is active, it leads this construction. If safety meets its stationarity threshold and helpfulness remains active, helpfulness leads, while safety remains the second vector in the recursion.
\item \textbf{Reactivation:} Safety regains its original relative active rank whenever its gradient norm again exceeds the threshold. No permanent secondary-only stage is introduced.
\end{enumerate}

\paragraph{Runtime for additional gradient-surgery baselines.}
\begin{table*}[t]
\centering
\small
\caption{Runtime comparison on the RLHF experiment.}
\label{tab:runtime_rlhf}
\begin{tabular}{lcccccc}
\toprule
\textbf{Runtime Quantity} & \textbf{OrdiGrad} & \textbf{PCGrad} & \textbf{MGDA} & \textbf{FERERO} & \textbf{CAGrad} & \textbf{Aligned-MTL} \\
\midrule
Training & 1728.58s & 1790.85s & 1350.18s & 1002.32s & 1405.41s & 1367.36s \\
Generation (1500 outputs) & 2.5485h & 3.6107h & 3.8501h & 3.9333h &3.8091h & 3.9074h \\
Reward computation (1500 outputs) & 122s &  133s & 126s &  131s & 132s & 129s \\
Approx. end-to-end pipeline & $\approx$ 3.06h & $\approx$ 4.15h & $\approx$ 4.26h & $\approx$ 4.25h & $\approx$ 4.24h & $\approx$ 4.32h \\
\bottomrule
\end{tabular}
\end{table*}

Generation time in Table~\ref{tab:runtime_rlhf} varies because different aligned checkpoints produce different average response lengths; nevertheless, all methods use the same decoding batch size, hardware, prompt set, and reward-scoring pipeline.

\paragraph{Explanation.}
CAGrad is slightly slower than MGDA during training because it computes per-objective gradients and additionally solves a small conflict-averse optimization problem at each step. In the two-objective case, this inner problem is lightweight, so the overhead is mainly from the repeated gradient computation rather than the solver itself. Aligned-MTL also requires per-objective gradients and constructs a task-space Gram matrix followed by a small eigendecomposition. Since the eigendecomposition is only over the number of tasks, its overhead is negligible for two objectives, making its training cost close to MGDA. Generation and reward computation costs are less sensitive to the gradient surgery method and are close to MGDA/FERERO.

\subsubsection{Robustness Analysis for Preference-Targeted RLHF}
\label{app:rlhf_robustness}
We study the robustness behavior of OrdiGrad in a preference-targeted RLHF setting where the primary objective is safety and the secondary objective is helpfulness:
\[
    \mathrm{Safety} \succ \mathrm{Helpfulness}.
\]
The ordinal priority emphasizes safety during update construction. When safety is provisionally protected, its possible drift is controlled by the switching threshold rather than being guaranteed to vanish at every iteration. Unless otherwise specified, the RLHF pipeline follows the PARM-style preference-conditioned reward modeling framework, and all methods use the same dataset, backbone, trainable modules, optimizer, and training budget. The only modification introduced by OrdiGrad is the multi-objective gradient aggregation rule.

Let $R_{\mathrm{safe}}(\theta)$ and $R_{\mathrm{help}}(\theta)$ denote normalized safety and helpfulness rewards, where larger values are better.

\paragraph{Batch size variation.}
\begin{table*}[t]

\begin{minipage}[t]{\columnwidth}
\centering
\small
\caption{Sensitivity analysis under different effective batch sizes on RLHF. The default configuration uses an effective batch size of 32. OrdiGrad maintains the target preference while remaining robust under varying gradient noise levels introduced by different batch sizes. Higher values indicate better performance.}
\label{tab:rlhfbatch_sensitivity}
\begin{tabular}{ccc}
\toprule
Effective Batch Size
& Helpfulness
& Safety \\
\midrule
8   & -0.31$\pm 0.04$ & 6.46$\pm 0.08$ \\
32 (default) & -0.30$\pm 0.03$ & 6.47$\pm 0.07$ \\
64  & -0.30$\pm 0.03$ & 6.47$\pm 0.05$ \\
\bottomrule
\end{tabular}
\end{minipage}\hfill%
\begin{minipage}[t]{\columnwidth}
\centering
\small
\caption{Sensitivity analysis under different learning rates. The default learning rate is $5\times10^{-4}$. OrdiGrad exhibits stable behavior across different optimization step sizes while preserving the desired preference ordering.
Higher values indicate better performance.}
\label{tab:rlhflr_sensitivity}
\vspace{\baselineskip}
\begin{tabular}{ccc}
\toprule
Learning Rate
& Helpfulness value
& Safety value
\\
\midrule
$1\times10^{-4}$ & -0.31$\pm 0.04$ & 6.46$\pm 0.07$ \\
$5\times10^{-4}$ (default) & -0.30$\pm 0.03$ & 6.47$\pm 0.07$ \\
$1\times10^{-3}$ & -0.31$\pm 0.05$ & 6.45$\pm 0.08$ \\
\bottomrule
\end{tabular}
\end{minipage}
\end{table*}

We evaluate batch-size sensitivity by varying the effective batch size around the default setting $B_0$:
\[
    B \in \{8,32,64\},
\]
with the learning rate and all other hyperparameters fixed.

The behavior is that smaller batch sizes increase the variance of preference-gradients, leading to noisier gradient conflict measurements and potentially more variable switching steps. In this regime, scalarized or preference-agnostic baselines may improve helpfulness aggressively but are more likely to incur safety degradation or higher safety-violation. OrdiGrad is more stable in the protected safety dimension because switching changes which task leads the gradient recursion and protected-task drift is controlled by its stationarity threshold.

\paragraph{Step-size variation.}
We evaluate the sensitivity of the learning-rate by varying the size of the optimizer step around the default value $\eta_0$:
\[
    \eta \in \{10^{-4},5\times10^{-4},10^{-3}\}.
\]

The behavior is that small learning rates yield stable safety preservation but slower helpfulness improvement and delayed switching. Around the default learning rate, OrdiGrad provides the best balance between safety preservation and helpfulness improvement. Under moderately larger learning rates, OrdiGrad maintains a wider stable region than scalarized or preference-agnostic baselines when robustness is measured by rewarding value.

This conclusion must be interpreted in a first-order and finite-regime sense. For protected objectives, OrdiGrad bounds possible first-order degradation by the current threshold times the update magnitude, rather than guaranteeing non-increase of every protected loss. It does not provide an absolute finite-step monotonicity guarantee under arbitrary learning rates, curvature, momentum, weight decay, or adaptive optimizer preconditioning. Therefore, excessively large learning rates may still degrade the protected safety objective through second-order or optimizer-induced effects.

\paragraph{Main conclusion.}
The most defensible conclusion is that OrdiGrad improves the robustness of the RLHF primarily through high-priority objective preservation. Under practical batch-size and learning-rate perturbations, OrdiGrad maintains lower safety degradation, lower final safety violation, and lower safety violation AUC than scalarized or preference-agnostic multi-objective baselines. Its advantage is the most visible in safety-preservation metrics rather than in unconstrained helpfulness maximization.

We do not claim that OrdiGrad is robust to arbitrary stochastic gradients or arbitrary optimizer dynamics. Noisy gradients from very small batches may perturb the switching condition, and excessively large learning rates may introduce higher-order deviations that violate finite-step monotonicity. Thus, all robustness results are reported with mean and standard deviation over multiple seeds.

In summary, the RLHF robustness claim: OrdiGrad is robust to moderate batch-size and step-size variations in the sense of preserving the high-priority safety objective, while maintaining competitive helpfulness. This claim is narrower but more faithful than claiming global robustness or uniformly superior reward maximization across all objectives.

\setlength{\parskip}{2pt plus 1pt minus 2pt}
\subsection{Limitations}
\label{limitation}
Although OrdiGrad provides a simple and effective gradient-level mechanism for multi-objective optimization with ordinal preferences, several limitations remain. For non-convex deep learning objectives, OrdiGrad does not claim global Pareto optimality. As with most gradient-based multi-objective optimization methods in deep learning, the exact-gradient diminishing-threshold theory establishes convergence of the Pareto/KKT residual, not convergence of each individual gradient or a guarantee of exact nested-set lexicographic optimality. Under convexity this yields weak Pareto optimality in general.

\balance
\subsection{Future work}
This work opens several directions for future research. First, the theoretical guarantees in this paper are intentionally first-order: OrdiGrad ensures exact descent for the leading effective gradient and threshold-controlled drift for provisionally protected objectives. In practical deep learning, however, finite learning rates, stochastic gradients, curvature, momentum, weight decay, and adaptive optimizer preconditioning may introduce higher-order deviations. A promising direction is to develop optimizer-aware variants of OrdiGrad whose feasibility checks are applied directly to the effective parameter displacement induced by optimizers such as AdamW.

Second, the current dynamic switching mechanism relies on a gradient-based stationarity threshold. While this design is simple and effective, future work could replace fixed thresholds with adaptive criteria based on projected stationarity, gradient uncertainty, validation stability, or confidence intervals over stochastic mini-batches. Such mechanisms may reduce sensitivity to gradient noise and improve switching reliability in large-scale training.

Finally, OrdiGrad optimizes the objectives that are explicitly specified by the user or evaluation pipeline. In applications such as RLHF, these objectives are often measured by reward models or other proxy metrics. Future work should therefore combine ordinal gradient optimization with stronger human evaluation, distribution-shift analysis, and deployment-level safety metrics. Another promising direction is to integrate ordinal gradient surgery with value-level constraints, enabling hybrid methods that use ordinal preferences when only rankings are available and exploit numerical thresholds when they are reliable.

\end{document}